\documentclass{arxiv}
\PassOptionsToPackage{table}{xcolor}
\setcitestyle{numbers,square,sort&compress,comma}

\usepackage{amsmath}
\usepackage{amssymb}
\usepackage{amsfonts}
\usepackage{booktabs}
\usepackage{color}
\usepackage{colortbl}
\usepackage{enumitem}

\usepackage{xcolor}
\definecolor{pink}{HTML}{747199}

\usepackage{graphicx}
\usepackage{hyperref}
\hypersetup{colorlinks=true, citecolor=pink, urlcolor=pink, linkcolor=pink}

\usepackage{multicol,multirow}
\usepackage{pifont}
\usepackage{setspace}
\usepackage{subfigure}
\usepackage{threeparttable}
\usepackage{url}
\usepackage{wrapfig}
\usepackage{needspace}
\usepackage{placeins}
\usepackage{float}
\usepackage{microtype}

\usepackage{caption}
\usepackage{ragged2e}
\definecolor{startBlue}{HTML}{1628a7}
\definecolor{endPurple}{HTML}{8b16aa}

\ExplSyntaxOn
\cs_new:Npn \__gradien_text:nnn #1#2#3
{
    \tl_set:Nn \l_tmpa_tl { #3 }
    \int_set:Nn \l_tmpa_int { \tl_count:N \l_tmpa_tl }
    \int_step_inline:nn { \l_tmpa_int } {
        \textcolor{#2!\fp_eval:n{##1 * 100/\l_tmpa_int}!#1}{\tl_item:Nn \l_tmpa_tl {##1}}
        \allowbreak
    }
}
\NewDocumentCommand{\gradienttext}{mm+m}{\__gradien_text:nnn{#1}{#2}{#3}}
\ExplSyntaxOff

\title{\gradienttext{startBlue}{endPurple}{OrgLaw}: Bridging Organizational Topology and Context Representation via Scaling Laws}

\author[1,2]{Yuzhou Chen}
\author[1,2]{Yifan Zhu}
\author[2,\ddagger]{Yan Wang}
\author[1,2]{Yu Mi}
\author[1,2]{Xuekun Zhang}
\author[2,3]{Runze Jiang}
\author[2]{Shuaike Dong}
\author[1]{Kehua Feng}
\author[1]{Yunsheng Lu}
\author[1]{Licheng Pan}
\author[1]{Han Zheng}
\author[1]{Qirui Liu}
\author[2,\ddagger]{Bingyu Zhu}
\author[2]{Longtao Huang}
\author[1,\ast]{Zhixuan Chu}

\affiliation[1]{Zhejiang University}
\affiliation[2]{Alibaba Group}
\affiliation[3]{Peking University}

\contribution[\ast]{Corresponding author}
\contribution[\ddagger]{Project Leader}

\metadata{\raisebox{-0.18em}{\includegraphics[height=1.05em]{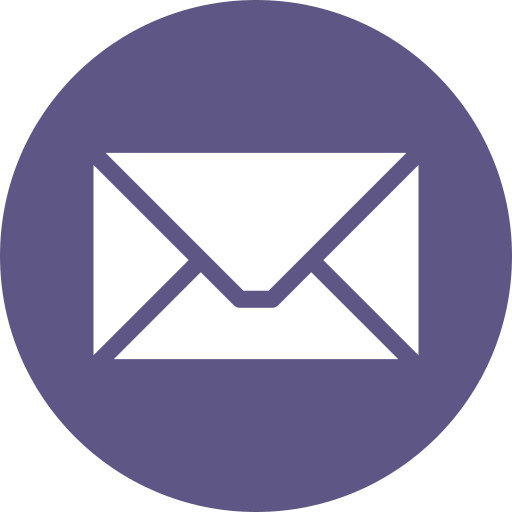}}\hspace{0.45em}yuzhou.chen@alibaba-inc.com, zhixuanchu@zju.edu.cn}
\metadata{\raisebox{-0.18em}{\includegraphics[height=1.05em]{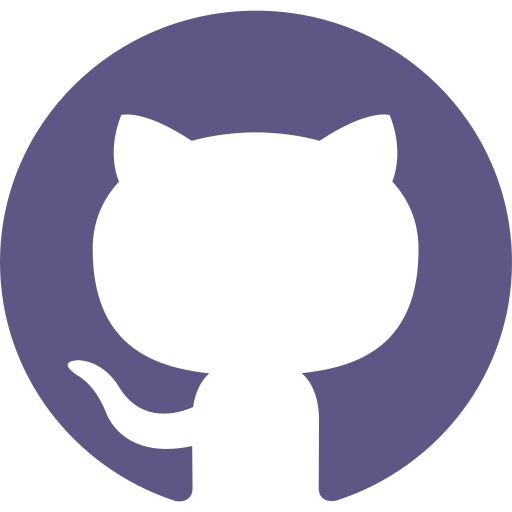}}\hspace{0.45em}\href{https://github.com/yzchen393/OrgLaw}{https://github.com/yzchen393/OrgLaw}}

\abstract{
Organizational contexts for large language model agents span heterogeneous sources, intricate role and access structures, and multi-domain tasks, yet existing long-context methods treat context as flat token sequences and overlook how organizational and task structure shape performance and cost.
To study this systematically, we build \textsc{OrgGrid}, a controlled benchmark covering 84 organizational worlds, 2,688 tasks, and five context representations, and evaluate ten models to derive \textsc{OrgLaw}, empirical scaling laws for organizational context.
We show that \textbf{both task success and execution cost are closely governed by measurable organizational context dimensions}, with regression scaling models achieving an average $R^2 = 0.842$ for success and $R^2 = 0.993$ for cost across six diverse models, while no single representation is universally optimal across regimes.
Guided by \textsc{OrgLaw}, condition-aware selection identifies the optimal representation in 85\% of unseen regimes, improving success by $+3.45$ percentage points over raw context on average across six models while \textbf{outperforming even the per-model best fixed representation at lower token cost}, with up to 30.9\% token savings on our primary backbone.
}

\begin{document}
\vspace*{-2.6em}
\noindent
\begin{minipage}{\linewidth}
  \hspace*{-0.09cm}\raisebox{-0.05cm}[0.98cm][0pt]{\includegraphics[height=1.10cm]{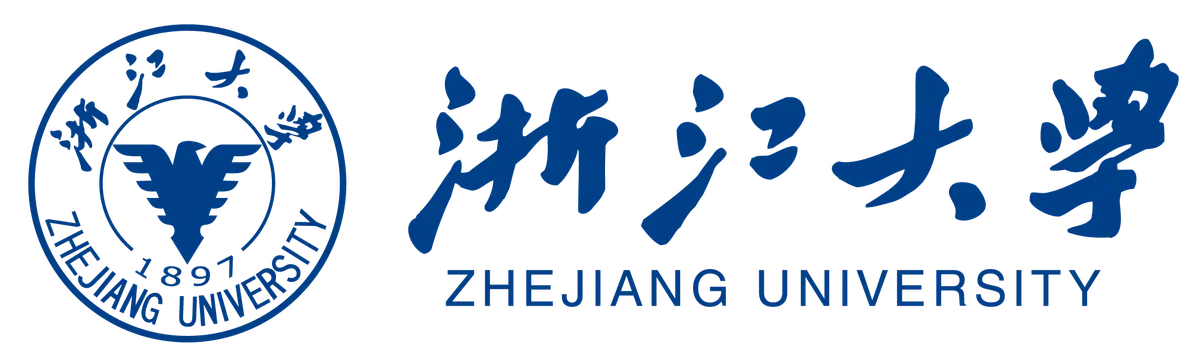}}\hspace{0.65cm}%
  \includegraphics[height=0.98cm]{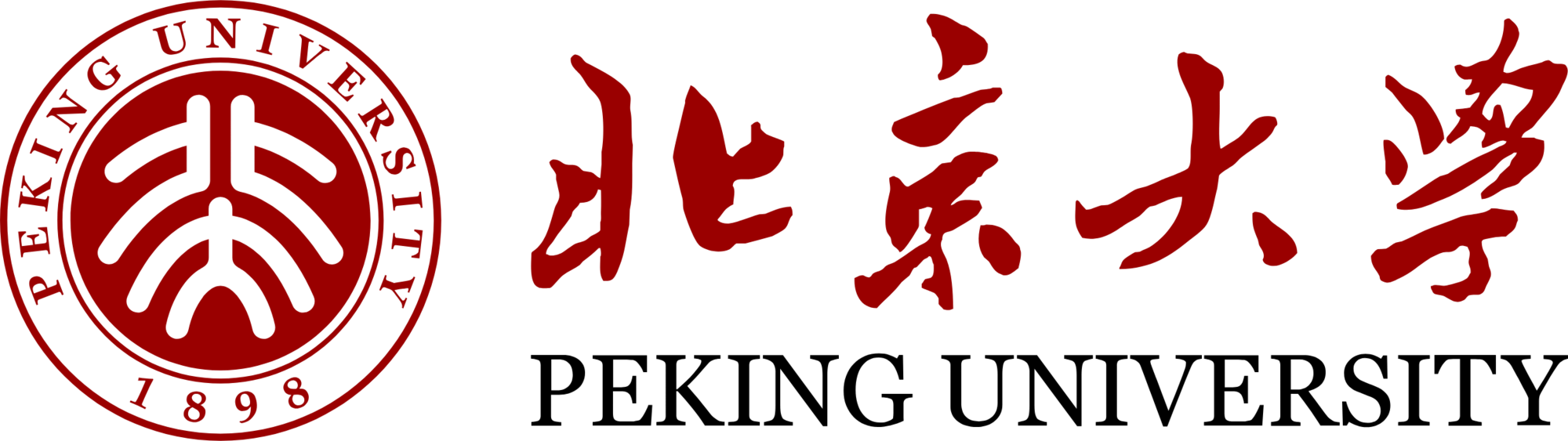}%
  \hfill
  \raisebox{0.23cm}[0.98cm][0pt]{\includegraphics[height=0.52cm]{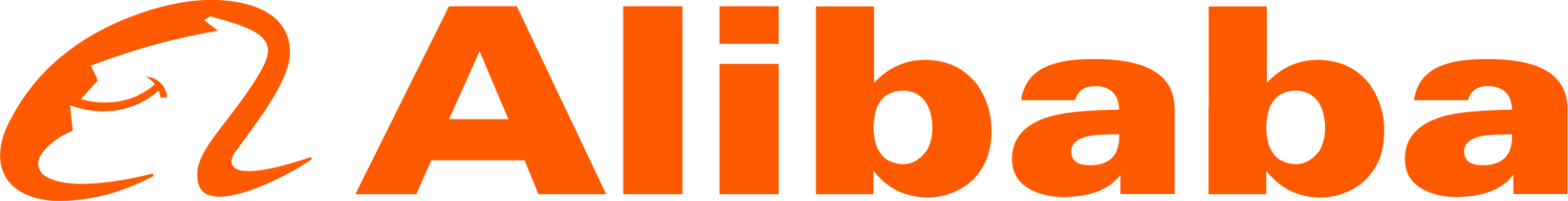}}
\end{minipage}
\vspace{0.18em}
\noindent{\color[HTML]{D4D2E3}\rule{\linewidth}{0.7pt}}
\vspace{-0.4em}

\maketitle

\section{Introduction}
\label{sec:introduction}

\Needspace{18\baselineskip}
\begin{wrapfigure}[21]{r}{0.45\linewidth}
\vspace{-1.0em}
\centering
\includegraphics[width=\linewidth]{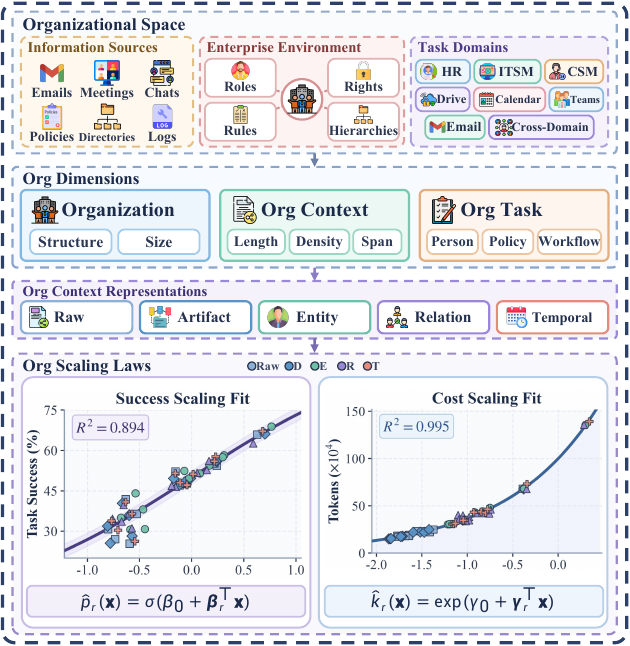}
\caption{Overview of \textsc{OrgLaw}, mapping organizational dimensions and context representations to empirical scaling laws.}
\label{fig:teaser}
\vspace{-1.4em}
\end{wrapfigure}

Large language model (LLM) agents are rapidly moving from single-user assistants into organizational environments, where context extends far beyond a single long text \citep{zhang-etal-2026-organizational}.
As illustrated in Figure~\ref{fig:teaser}, organizational context spans heterogeneous information sources such as emails, meetings, chats, policies, directories, and logs, structured environments governed by roles, rights, rules, and hierarchies, and diverse multi-domain tasks.
Consistent with organizational information-processing theory \citep{galbraith-1974-organization,tushman-nadler-1978-information,malone-crowston-1994-interdisciplinary}, organizational structure directly shapes what information must be located, reconciled, and coordinated to act reliably.

Recent organizational benchmarks evaluate agents across stateful business workflows, corporate knowledge bases, strategic reasoning, access-control compliance, and collaborative workplace simulation \citep{pmlr-v306-malay26a,hamilton-etal-2026-corporatebench,yang-etal-2026-enterprisebench,sanyal-etal-2026-orgaccess,zhong-etal-2026-enterpriseclawbench,ma-etal-2026-orgworld}.
However, these suites treat organizational structure and context merely as static background, overlooking how the representation of organizational context itself governs task success and execution cost.
As enterprise agents operate across increasingly large, heterogeneous, and multi-domain organizational environments, organizing this context effectively becomes critical yet remains underexplored.
This raises a central question: as organizational context scales across structural, contextual, and task dimensions, what quantitative laws govern agent reliability and cost, and how should context be represented to achieve superior success--cost trade-offs?

To answer this question, we construct \textsc{OrgGrid}, a controlled benchmark of 84 organizational worlds, 251 shared contexts, and 2,688 tasks spanning eight factors across three dimensions: \textit{Organization} via structure and size, \textit{Context} via length, density, and temporal span, and \textit{Task} via person scope, policy scope, and workflow complexity.
Orthogonal to these factors, we organize each context into five representations, namely \texttt{Raw}, Artifact-Type ($D$), Entity-Centric ($E$), Relation-Centric ($R$), and Temporal ($T$), and evaluate ten models under a unified protocol.
Our evaluations yield \textsc{OrgLaw}, empirical scaling laws revealing a sharp decoupling (Figure~\ref{fig:teaser}): task failure rises steeply with workflow coupling, policy constraints, and stakeholder scope rather than raw length, with evidence-discovery failures accounting for only 0.12\% of runs, whereas execution cost scales predictably with length and representation tier.
Logistic--Gamma scaling models capture both behaviors tightly, achieving a mean $R^2$ of 0.842 for success and 0.993 for cost across six models while showing that no single representation is universally optimal across regimes.
Guided by \textsc{OrgLaw}, condition-aware selection identifies the optimal or near-optimal view in 85\% of unseen regimes, lifting success by $+3.45$ percentage points over \texttt{Raw} on average across six models and surpassing even the per-model best fixed representation at lower token cost, saving up to 30.9\% tokens on \texttt{GLM-5.3}.

\textbf{Contributions.}
The main contributions of this work can be summarized as follows.
\ding{182}~\textbf{Empirical Scaling Laws (\textsc{OrgLaw}).} We establish quantitative scaling laws for organizational context (mean $R^2 = 0.842$ for success and $0.993$ for cost across six models), uncovering decoupled failure and cost drivers, regime-dependent optimality, and cross-model scaling generality.
\ding{183}~\textbf{The \textsc{OrgGrid} Benchmark and Representation Suite.} We build a controlled benchmark spanning 84 worlds, 251 shared contexts, and 2,688 tasks across eight domains paired with five context representations.
\ding{184}~\textbf{Law-Guided Representation Selection.} We show that \textsc{OrgLaw} expands the success--cost Pareto frontier on unseen organizations over fixed baselines and surfaces design principles for compact hybrid representations.

\section{Related Work}
\label{sec:related_work}

\textbf{Organizational and Agentic Benchmarks.}
Agentic benchmarks have progressed from API calling and general interactive environments \citep{li-etal-2023-api,liu-etal-2024-agentbench,trivedi-etal-2024-appworld} to multi-agent collaboration \citep{zhu-etal-2025-multiagentbench}.
More recently, reflecting growing interest in organizational intelligence \citep{zhang-etal-2026-organizational}, organizational and workplace suites have evaluated stateful business workflows \citep{pmlr-v306-malay26a}, evolving organizational knowledge bases \citep{hamilton-etal-2026-corporatebench}, strategic decision-making \citep{yang-etal-2026-enterprisebench}, real workplace sessions \citep{zhong-etal-2026-enterpriseclawbench}, and collaborative company environments \citep{ma-etal-2026-orgworld}, alongside targeted evaluations of agent architectures \citep{bogavelli-etal-2026-agentarch}, organizational access control \citep{sanyal-etal-2026-orgaccess}, and contextual privacy \citep{hu-etal-2026-ci}.

\textbf{Long-Context Utilization, Memory, and Information Organization.}
Long-context evaluations show that nominal window size does not ensure effective utilization, revealing sensitivity to position, non-literal reasoning, and lexical density \citep{bai-etal-2024-longbench,bai-etal-2025-longbench,liu-etal-2024-lost,hsieh-etal-2024-ruler,pmlr-v267-modarressi25a,li-etal-2025-needlebench,yang-etal-2025-controllable,dettori-etal-2026-dense}.
Beyond flat prompts, retrieval and memory systems structure external context via retrieval-augmented generation \citep{lewis-etal-2020-retrieval}, hierarchical summaries \citep{sarthi-etal-2024-raptor}, tiered memory \citep{packer-etal-2023-memgpt}, and conditional lookup \citep{cheng-etal-2026-conditional}.
Related structural foundations also span knowledge graphs \citep{nickel-etal-2016-review,hogan-etal-2021-knowledge}, temporal reasoning \citep{allen-1983-maintaining}, organizational coordination theory \citep{galbraith-1974-organization,tushman-nadler-1978-information,daft-lengel-1986-organizational,malone-crowston-1994-interdisciplinary}, and task and access-control models \citep{wood-1986-task,campbell-1988-task,sandhu-etal-1996-role,nissenbaum-2004-privacy}.

\textbf{Scaling Laws for LLMs and Agents.}
Classical scaling laws relate language model performance to parameter count, training data, and compute \citep{kaplan-etal-2020-scaling,hoffmann-etal-2022-training}, with extensions incorporating inference budgets \citep{pmlr-v235-sardana24a} and capability density \citep{xiao-etal-2025-densing}.
More recent work models downstream scaling over input context \citep{montgomery-etal-2025-predicting}, multi-agent coordination topologies \citep{kim-etal-2025-agent-scaling}, skill libraries \citep{chen-etal-2026-skill-scaling}, and synthetic tool environments \citep{szot-etal-2026-scaling}.
Across these lines of research, how structured organizational contexts and alternative information representations jointly govern agent reliability and execution cost remains largely unexplored.

\begin{figure}[t]
\centering
\includegraphics[width=\linewidth]{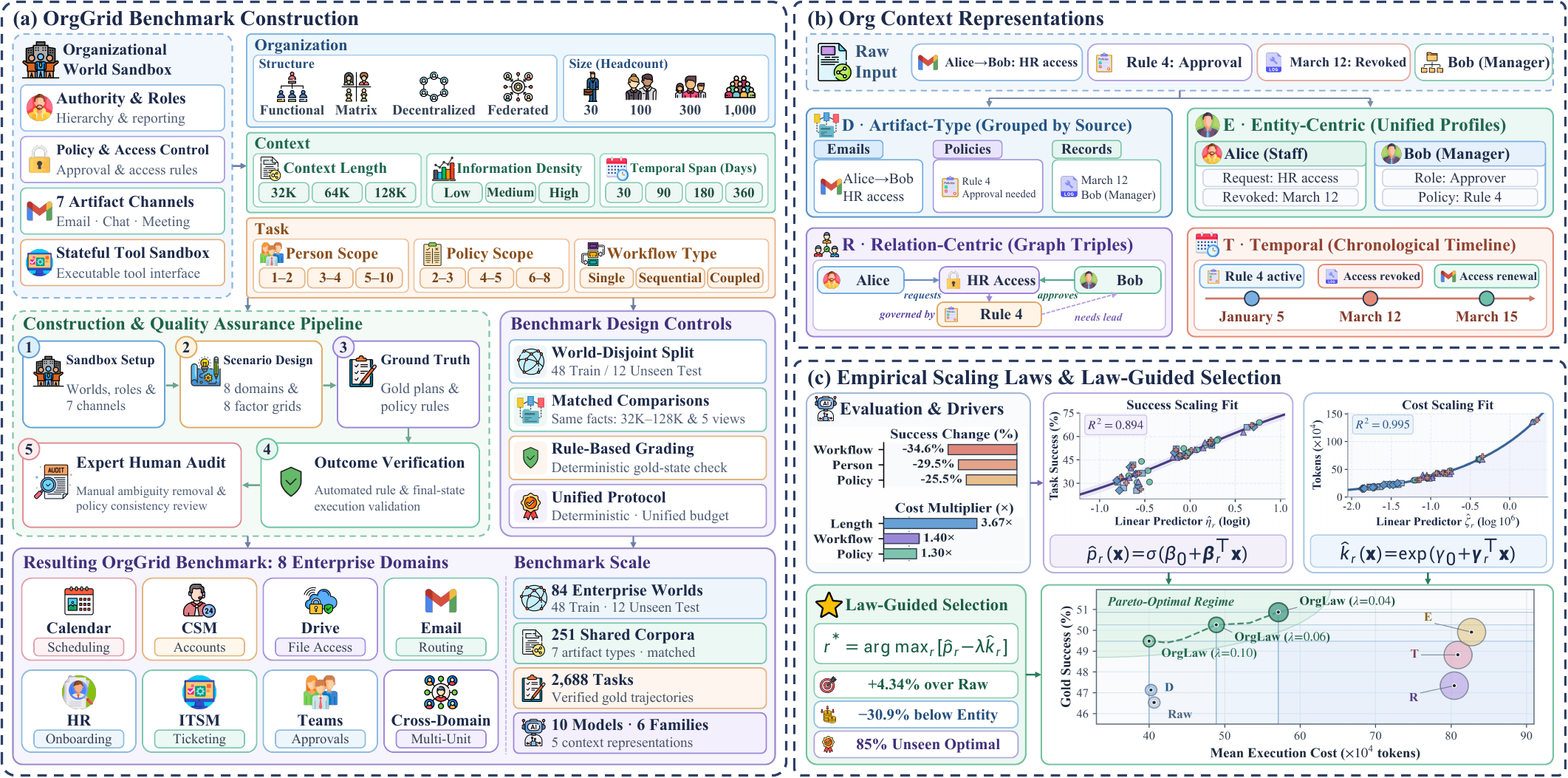}
\caption{Overview of \textsc{OrgGrid} and \textsc{OrgLaw}: (a) benchmark dimensions and domains; (b) five context representations on a unified case; (c) empirical scaling laws and law-guided selection.}
\label{fig:framework}
\end{figure}

\section{Methodology}
\label{sec:methodology}

In this section, we present our benchmark and scaling framework, as illustrated in Figure~\ref{fig:framework}.
We model each experimental instance as a tuple $\mathcal{Z}_i = (\mathcal{O}_i, \mathcal{C}_i, \mathcal{T}_i, r_i)$, combining an organizational environment $\mathcal{O}_i$, a source context $\mathcal{C}_i$, a task specification $\mathcal{T}_i$, and a context representation $r_i \in \mathcal{R} = \{\texttt{Raw}, D, E, R, T\}$.
Section~\ref{sec:benchmark} introduces the \textsc{OrgGrid} benchmark and its controllable factor grid, Section~\ref{sec:representations} defines the five context representations, and Section~\ref{sec:scaling_laws} formulates the \textsc{OrgLaw} scaling models and condition-aware selection rule.

\subsection{The \textsc{OrgGrid} Benchmark}
\label{sec:benchmark}

\textbf{Dimensions and Controllable Factors.}
\label{sec:factors}
Table~\ref{tab:factors} summarizes the eight controllable factors spanning three dimensions.
For \textit{Organization}, denoted $\mathcal{O} = (S, N)$, we instantiate four canonical structures across headcounts $N \in \{30, 100, 300, 1{,}000\}$: \textit{Functional} with hierarchical departmental specialization, \textit{Matrix} with dual functional and project authority, \textit{Decentralized} with autonomous units and lateral coordination, and \textit{Federated} combining central policies with local autonomy.
For \textit{Context}, denoted $\mathcal{C} = (L, \rho, \tau)$, we distinguish raw source length $L = L_{\mathrm{src}}$ from transformed representation length $L_{\mathrm{repr}}$ and total execution tokens $K_{\mathrm{exec}}$.
We measure lexical density $\rho = \operatorname{MATTR}_{100}(\mathcal{C}_{\mathrm{raw}})$ on preprocessed tokens of $\mathcal{C}_{\mathrm{raw}}$ using the Moving-Average Type--Token Ratio over 100-token windows \citep{covington-mcfall-2010-cutting}, and define temporal span $\tau = t_{\max} - t_{\min}$ as the calendar interval between the earliest and latest records.
For \textit{Task}, denoted $\mathcal{T} = (d_P, d_A, d_W)$, person scope $d_P$ counts distinct stakeholders, policy and access scope $d_A$ counts required role, authorization, approval, delegation, and exception rules, and workflow complexity $d_W$ categorizes pre-execution dependencies as Single-point, Sequential, or Coupled.
All task factors are determined from task metadata prior to execution.

\textbf{Worlds, Corpora, and Tasks.}
\label{sec:benchmark_construction}
\textsc{OrgGrid} constructs 84 stateful organizational worlds across all four structures and headcounts, with six worlds per structure at $N \in \{30, 100, 300\}$ and three per structure at $N = 1{,}000$.
Each world evolves through longitudinal events including personnel transitions, restructuring, authorization changes, policy revisions, and business handoffs, so current permissions depend on organizational history.
From these worlds, we compile 251 shared corpora across $L \in \{32\mathrm{K}, 64\mathrm{K}, 128\mathrm{K}\}$ aggregating seven artifact types (emails, chats, meeting notes, policies, directories, business updates, and decision logs), alongside a matched temporal-span panel evaluating 64 tasks across eight worlds at $\tau \in \{30, 90, 180, 360\}$ days.
In total, \textsc{OrgGrid} instantiates 64 templates into 2,688 tasks across eight domains (Email, Calendar, Teams, Drive, HR, CSM, ITSM, and Cross-domain Collaboration), with every gold trajectory verified via automated final-state checks and expert human audit (representative cases in Appendix~\ref{app:qualitative-cases}).

\begin{table}[t]
\centering
\caption{The three dimensions and eight controllable factors in \textsc{OrgGrid}.}
\label{tab:factors}
\footnotesize
\setlength{\tabcolsep}{5.2pt}
\renewcommand{\arraystretch}{1.08}
\begin{tabular}{@{}lllll@{}}
\toprule
\textbf{Dimension} & \textbf{Factor} & \textbf{Symbol} & \textbf{Levels / Scale} & \textbf{Definition} \\
\midrule
Organization & Structure & $S$ & Functional, Matrix, Decentralized, Federated & Authority and coordination topology \\
             & Size & $N$ & $\{30, 100, 300, 1{,}000\}$ & Total headcount $|\mathcal{V}_{\mathrm{person}}|$ \\
\midrule
Context & Context length & $L$ & $\{32\mathrm{K}, 64\mathrm{K}, 128\mathrm{K}\}$ & Raw source tokens ($L_{\mathrm{src}}$) \\
        & Lexical density & $\rho$ & Continuous ($\mathrm{MATTR}_{100}$) & Lexical diversity of $\mathcal{C}_{\mathrm{raw}}$ \\
        & Temporal span & $\tau$ & $\{30, 90, 180, 360\}$ days & Record interval ($t_{\max} - t_{\min}$) \\
\midrule
Task & Person scope & $d_P$ & $1\text{--}2,\; 3\text{--}4,\; 5\text{--}10$ & Distinct task stakeholders \\
     & Policy \& access & $d_A$ & $2\text{--}3,\; 4\text{--}5,\; 6\text{--}8$ & Required policy and access rules \\
     & Workflow & $d_W$ & Single-point, Sequential, Coupled & Pre-execution dependency pattern \\
\bottomrule
\end{tabular}
\end{table}

\subsection{Context Representations}
\label{sec:representations}

To isolate information organization from underlying content, \textsc{OrgGrid} maps each source context $\mathcal{C}$ into five representations $\Phi_r(\mathcal{C})$ for $r \in \mathcal{R} = \{\texttt{Raw}, D, E, R, T\}$ (Figure~\ref{fig:framework}b):
\ding{182}~\textbf{Raw Context (\texttt{Raw})} preserves multi-source records in their native mixed order without reorganization.
\ding{183}~\textbf{Artifact-Type ($D$)} groups records by source artifact category (emails, meeting notes, policies, and chats), exposing document-level structure.
\ding{184}~\textbf{Entity-Centric ($E$)} aggregates records and attributes around organizational entities (individuals, departments, teams, projects, and policies), unifying cross-source evidence per subject.
\ding{185}~\textbf{Relation-Centric ($R$)} organizes information around inter-entity relations (membership, authority, permissions, dependencies, and policy conditions), foregrounding structural constraints.
\ding{186}~\textbf{Temporal ($T$)} orders records chronologically by event time while retaining effective-time metadata, making handoffs, revisions, and revocations explicit.

Every transformation preserves the exact observable facts, temporal validity, cross-entity links, and provenance of the source context, i.e., $\mathcal{F}(\Phi_r(\mathcal{C})) = \mathcal{F}(\mathcal{C})$ for all $r \in \mathcal{R}$, without filtering or injecting external knowledge.
Observed performance and cost differences therefore stem solely from how each representation structures access to organizational context.

\subsection{Scaling Law Modeling and Representation Selection}
\label{sec:scaling_laws}

\textbf{Outcomes and Feature Encoding.}
For each instance $i$ under representation $r \in \mathcal{R}$, we record binary task success $Y_{i,r} \in \{0,1\}$ and total execution tokens $K_{i,r} = K_{\mathrm{exec}}(i,r)$ across all model calls, reporting empirical success rate $\widehat{P}_r$ and mean token cost $\overline{K}_r$ over all normally scored runs including failures.
Based on training-world factor screening (excluding headcount, lexical density, and temporal span due to their minor main effects), we encode the five dominant scaling factors into an 8-dimensional feature vector:
\begin{equation}
    \mathbf{x}_i = [
    \mathbf{s}_i,\, \log_2(L_i/32768),\, d_{P,i},\, d_{A,i},\, \mathbf{w}_i
    ]^{\top},
\label{eq:feature-vector}
\end{equation}
where $\mathbf{s}_i \in \{0,1\}^3$ and $\mathbf{w}_i \in \{0,1\}^2$ denote indicator vectors for organizational structure (reference: Functional) and workflow complexity (reference: Single-point), and $L_i$ is log-transformed to capture relative length scale.

\textbf{Logistic--Gamma Scaling Models.}
\label{sec:regression_models}
To match the distinct outcome distributions, we fit a logistic regression model $Y_{i,r} \sim \operatorname{Bernoulli}(p_{i,r})$ for task success and a log-link Gamma regression model $K_{i,r} \sim \operatorname{Gamma}(\mu_{i,r}, \kappa)$ for positive continuous token cost, with linear predictors $\eta_{i,r}$ and $\zeta_{i,r}$:
\begin{equation}
    \eta_{i,r} = \operatorname{logit}(p_{i,r}) = \beta_0 + \boldsymbol{\beta}^{\top}\mathbf{x}_i + a_r + \boldsymbol{\theta}_r^{\top}\mathbf{x}_i,
\label{eq:success-scaling-law}
\end{equation}
\begin{equation}
    \zeta_{i,r} = \log(\mu_{i,r}) = \gamma_0 + \boldsymbol{\gamma}^{\top}\mathbf{x}_i + b_r + \boldsymbol{\phi}_r^{\top}\mathbf{x}_i,
\label{eq:cost-scaling-law}
\end{equation}
yielding predicted success probability $\widehat{p}_{i,r} = \sigma(\widehat{\eta}_{i,r})$ and predicted mean cost $\widehat{k}_{i,r} = \exp(\widehat{\zeta}_{i,r})$.
Here $(\beta_0, \boldsymbol{\beta})$ and $(\gamma_0, \boldsymbol{\gamma})$ capture baseline main effects; taking \texttt{Raw} as the reference ($a_{\texttt{Raw}} = b_{\texttt{Raw}} = 0$, $\boldsymbol{\theta}_{\texttt{Raw}} = \boldsymbol{\phi}_{\texttt{Raw}} = \mathbf{0}$), $a_r, b_r$ capture representation shifts and $\boldsymbol{\theta}_r, \boldsymbol{\phi}_r$ capture representation--factor interactions.

\textbf{Condition-Aware Representation Selection.}
\label{sec:selection}
Given $\mathbf{x}$, we combine predicted success and relative token cost into a utility score and select the maximizer:
\begin{equation}
\begin{aligned}
    U_r(\mathbf{x}) &= \widehat{p}_r(\mathbf{x})
    - \lambda\,\frac{\widehat{k}_r(\mathbf{x})}{\widehat{k}_{\texttt{Raw}}(\mathbf{x})}, \\
    r^{*}(\mathbf{x}) &= \underset{r \in \mathcal{R}}{\operatorname{argmax}}\ U_r(\mathbf{x}),
\end{aligned}
\label{eq:representation-selection}
\end{equation}
where $\lambda \ge 0$ controls the trade-off weight on relative token cost ($\lambda = 0$ maximizes accuracy alone), enabling $r^{*}(\mathbf{x})$ to adapt across organizational, contextual, and task regimes.

\section{Experiments}
\label{sec:experiments}

In this section, we empirically investigate organizational context scaling and evaluate \textsc{OrgLaw} around three research questions (RQs):
\begin{enumerate}[label=\arabic*), leftmargin=*, itemsep=1pt, topsep=3pt, parsep=0pt]
    \item \textbf{RQ1}: \textit{What scaling laws emerge across organizational dimensions, and do they improve representation selection?} In Section~\ref{sec:rq1}, we characterize how task success and token cost scale over \textsc{OrgGrid} and evaluate law-guided selection on unseen organizations.
    \item \textbf{RQ2}: \textit{Which factors drive these laws, and why is our regression formulation necessary?} In Section~\ref{sec:rq2}, we dissect factor effects and representation interactions, ablate each active scaling factor, and compare alternative modeling families.
    \item \textbf{RQ3}: \textit{Do the discovered laws generalize across models, and is selection robust to cost weighting?} In Section~\ref{sec:rq3}, we evaluate ten models across six families and analyze sensitivity to the trade-off weight $\lambda$.
\end{enumerate}

\subsection{Experimental Setup}
\label{sec:setup}

\textbf{Split, Models, and Baselines.}
To prevent leakage, we partition the 84 worlds strictly at the world level into 48 training (for fitting \textsc{OrgLaw}), 12 validation for model and trade-off selection, 12 unseen test (1,152 blocks), and 12 $N{=}1{,}000$ extrapolation worlds.
We evaluate \texttt{GLM-5.3} across the full grid and test cross-model generalization over ten LLM agents spanning six families (listed in Table~\ref{tab:cross-model})~\citep{glm5-2026,deepseek-v4-2026,deepseek-v41-flash-2026,yang-etal-2025-qwen3,kimi-k3-2026,openai-2026-gpt54,deepmind-2026-gemini31}.
We compare \textsc{OrgLaw} against all five fixed representations (\texttt{Raw}, $D$, $E$, $R$, and $T$) for selection, and compare Logistic--Gamma against OLS Linear, log-cost Ridge, Random Forest, and GBDT fitted strictly on the 48 training worlds for scaling modeling.

\textbf{Protocol and Metrics.}
Each agent receives the full transformed context in prompt and acts via deterministic local tool calls (\texttt{env.call}) under a unified decoding budget (temperature $0$; full protocol and model identifiers in Appendix~\ref{app:reproduction}).
We evaluate agent reliability via \textit{Gold Success} (\%) from deterministic final-state checks and efficiency via \textit{Mean Execution Tokens} ($\times 10^4$), summing all input and output tokens across normally scored runs including failures.
For out-of-sample scaling accuracy, we report Log-Loss, Brier score, and ROC-AUC for task success alongside MAPE, MAE ($\times 10^4$ tokens), and instance-level $R^2$ for token cost.

\subsection{Scaling Results and Selection Performance}
\label{sec:rq1}

\begin{figure}[t]
\centering
\subfigure[Success scaling fit.]{
    \includegraphics[width=0.32\linewidth]{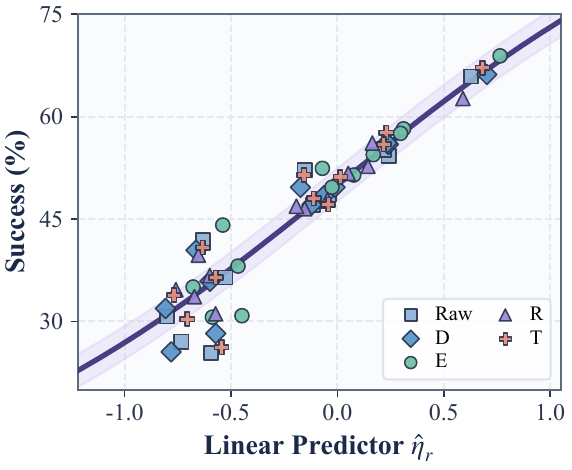}
}\hfill
\subfigure[Cost scaling fit.]{
    \includegraphics[width=0.32\linewidth]{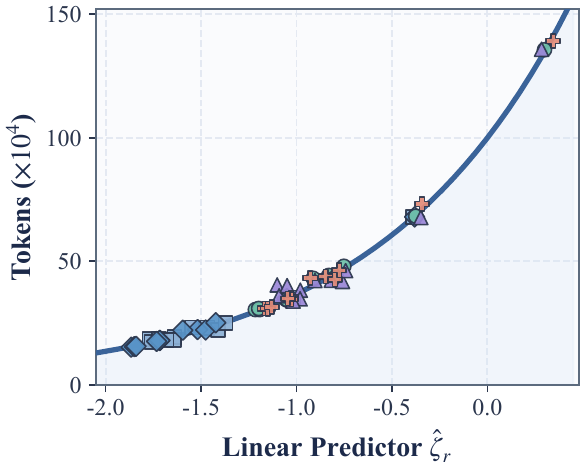}
}\hfill
\subfigure[Held-out Pareto frontier.]{
    \includegraphics[width=0.32\linewidth]{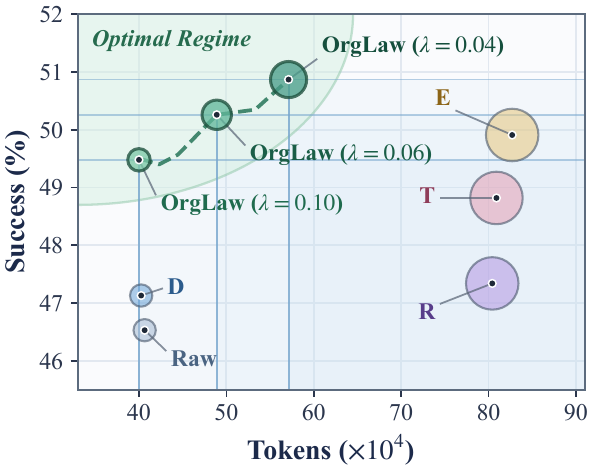}
}
\caption{Main results for \texttt{GLM-5.3}: (a--b) fitted success ($R^2{=}0.894$) and cost ($R^2{=}0.995$); (c) held-out selection on unseen worlds.}
\label{fig:main_results}
\end{figure}

In this section, we investigate how agent accuracy and execution cost scale across \textsc{OrgGrid}, and whether \textsc{OrgLaw} translates these empirical regularities into effective representation selection on unseen organizations.
The results are presented in Figure~\ref{fig:main_results} and Tables~\ref{tab:structure}--\ref{tab:heldout}, with three key observations as follows.

\ding{182}~\textbf{Task failure is governed by procedural complexity, whereas cost scales with length and representation tier.}
Quadrupling source length from 32K to 128K slightly improves five-arm mean success (46.7\% to 51.1\%), whereas coordinating more stakeholders, stricter policies, or coupled steps drops success by up to 34.6 percentage points (Appendices~\ref{app:scaling-curves}--\ref{app:full-results}).
Conversely, execution cost grows $3.67\times$ from 32K to 128K and separates into compact (\texttt{Raw}, $D$) versus $\sim 2\times$-cost structured ($E$, $R$, $T$) tiers.
Our Logistic--Gamma laws capture both regimes tightly across all 60 cells, reaching $R^2 = 0.894$ for success and $R^2 = 0.995$ for cost (Figure~\ref{fig:main_results}a--b).
\ding{183}~\textbf{No single representation is universally optimal across regimes or models.} In Table~\ref{tab:structure}, all five views (\texttt{Raw}, $D$, $E$, $R$, $T$) win in at least one model and structure combination, with leading backbones such as \texttt{DeepSeek-V4-Pro}, \texttt{GLM-5.3}, and \texttt{Kimi K3} each switching among three distinct winners across the four topologies. A parallel shift occurs across task constraints, where $R$ overtakes $E$ under peak policy scope and coupled dependencies on \texttt{GLM-5.3} (Appendix~\ref{app:full-results}), making any static view choice suboptimal.
\ding{184}~\textbf{\textsc{OrgLaw} outperforms every fixed representation on unseen organizations at lower cost.}
Averaged across six models from four families (Table~\ref{tab:heldout}), \textsc{OrgLaw} at $\lambda{=}0.04$ reaches 38.35\% accuracy, gaining $+3.45$ pp over \texttt{Raw} and surpassing the 37.37\% per-model oracle best fixed view at 5.6\% lower token cost, while $\lambda{=}0.10$ still beats every fixed baseline at $1.02\times$ \texttt{Raw} cost.
On our primary full-scale backbone \texttt{GLM-5.3} (Figure~\ref{fig:main_results}c), it improves success by $+4.34$ pp over \texttt{Raw} while cutting tokens by 30.9\% below $E$, identifying the optimal or near-optimal view in 85\% of unseen regimes.

\begin{table}[t]
\centering
\begin{minipage}[t]{0.51\linewidth}
\centering
\caption{Best context representation per organizational structure across six models (32K).}
\label{tab:structure}
\begin{threeparttable}
\scriptsize
\setlength{\tabcolsep}{2.4pt}
\renewcommand{\arraystretch}{1.08}
\begin{tabular}{@{}lcccc@{}}
\toprule
\textbf{Model} & \textbf{Func.} & \textbf{Matrix} & \textbf{Decent.} & \textbf{Fed.} \\
\midrule
\texttt{GLM-5.3}             & \textbf{$T$}\,(51.2)          & \textbf{$E$}\,(49.9)          & \textbf{\texttt{Raw}}\,(47.9) & \textbf{$E$}\,(52.4) \\
\texttt{GLM-5.2}             & \textbf{$E$}\,(22.7)          & \textbf{$E$}\,(24.0)          & \textbf{$R$}\,(20.3)          & \textbf{$R$}\,(21.3) \\
\texttt{DeepSeek-V4-Pro}     & \textbf{\texttt{Raw}}\,(66.2) & \textbf{$D$}\,(66.5)          & \textbf{$T$}\,(63.0)          & \textbf{$D$}\,(66.2) \\
\texttt{DeepSeek-V4.1-Flash} & \textbf{$D$}\,(33.2)          & \textbf{$D$}\,(30.2)          & \textbf{$D$}\,(26.7)          & \textbf{$D$}\,(29.2) \\
\texttt{Qwen3.8-Max}         & \textbf{\texttt{Raw}}\,(30.8) & \textbf{\texttt{Raw}}\,(26.0) & \textbf{\texttt{Raw}}\,(26.7) & \textbf{$D$}\,(26.7) \\
\texttt{Kimi K3}             & \textbf{$E$}\,(32.5)          & \textbf{$D$}\,(30.2)          & \textbf{\texttt{Raw}}\,(30.0) & \textbf{\texttt{Raw}}\,(28.4) \\
\bottomrule
\end{tabular}
\begin{tablenotes}[flushleft]
\scriptsize
\item \textit{Note}: Winning view and 32K Gold Success (\%) across Functional, Matrix, Decentralized, and Federated worlds (full data in Appendix~\ref{app:full-results}).
\end{tablenotes}
\end{threeparttable}
\end{minipage}\hfill
\begin{minipage}[t]{0.46\linewidth}
\centering
\caption{Held-out selection averaged across six models.}
\label{tab:heldout}
\begin{threeparttable}
\scriptsize
\setlength{\tabcolsep}{3.4pt}
\renewcommand{\arraystretch}{1.05}
\begin{tabular}{@{}lcccc@{}}
\toprule
\textbf{Method} & \textbf{Succ.} & \textbf{$\Delta$ Raw} & \textbf{Tok.} & \textbf{Cost} \\
\midrule
\texttt{Raw} & 34.90 & -- & \underline{50.87} & \underline{1.00$\times$} \\
$D$          & 36.36 & $+1.46$ & \textbf{50.47} & \textbf{0.99$\times$} \\
$E$          & 34.89 & $-0.01$ & 95.65 & 1.88$\times$ \\
$R$          & 35.06 & $+0.16$ & 92.20 & 1.81$\times$ \\
$T$          & 32.64 & $-2.26$ & 97.38 & 1.91$\times$ \\
\textit{Best Fixed}$^\dagger$ & \textit{37.37} & \textit{$+2.47$} & \textit{64.13} & \textit{1.26$\times$} \\
\rowcolor[HTML]{ECF0FF}
\textbf{\textsc{OrgLaw}} ($\lambda{=}.04$) & \textbf{38.35} & \textbf{$+3.45$} & 60.52 & 1.19$\times$ \\
\rowcolor[HTML]{ECF0FF}
\textbf{\textsc{OrgLaw}} ($\lambda{=}.10$) & \underline{37.47} & \underline{$+2.57$} & 51.72 & 1.02$\times$ \\
\bottomrule
\end{tabular}
\begin{tablenotes}[flushleft]
\scriptsize
\item \textit{Note}: 6-model held-out means: Success (\%), Tokens ($\times 10^4$), and cost vs.\ \texttt{Raw} (Appendix~\ref{app:multi-model-fits}). \textbf{Bold}/\underline{underlined}: best/second-best; $^\dagger$per-model oracle.
\end{tablenotes}
\end{threeparttable}
\end{minipage}
\end{table}

\subsection{Mechanism Analysis and Ablation Studies}
\label{sec:rq2}

In this section, we dissect why \textsc{OrgLaw} works from three complementary perspectives: the underlying regression drivers and interactions, leave-one-factor-out ablations, and alternative modeling families.

\textbf{Scaling Mechanisms and Interactions.}
Figure~\ref{fig:in_depth} decomposes the fitted scaling laws across factors and representations (full coefficients in Appendix~\ref{app:regression-coefs}).
\ding{182}~\textbf{Procedural execution, not evidence retrieval, drives failure, whereas length and representation tier govern cost.}
In Figure~\ref{fig:in_depth}a, sequential and coupled workflows impose the steepest negative effects on success, followed by Matrix authority overlap and policy scope, while source length has a near-zero positive effect.
Execution traces confirm that evidence-discovery failures occur in only 0.12\% of runs, showing that agents fail mainly during multi-step rule compliance and state transitions.
Conversely, token cost is driven by context length and the intercept gap separating compact $D$ from the $\sim 2\times$-cost views $E$, $R$, and $T$.
\ding{183}~\textbf{Representation interactions explain regime-dependent optimality.}
In Figure~\ref{fig:in_depth}b--c, $R$ exhibits the strongest positive success interactions with Matrix authority, Decentralized coordination, and policy scope while narrowing its cost overhead in Decentralized and Coupled tasks; by contrast, $E$ delivers broad baseline gains but incurs extra token growth under complex workflows, explaining why $R$ overtakes $E$ under peak constraints.

\begin{figure}[t]
\centering
\subfigure[Main effects.]{
    \includegraphics[width=0.32\linewidth]{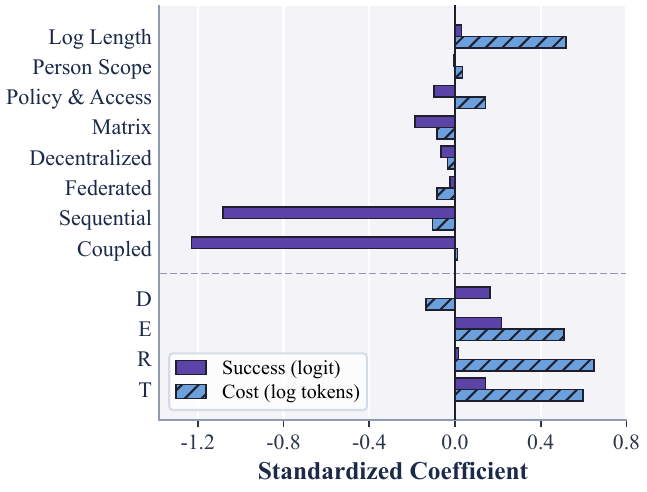}
}\hfill
\subfigure[Success interactions.]{
    \includegraphics[width=0.32\linewidth]{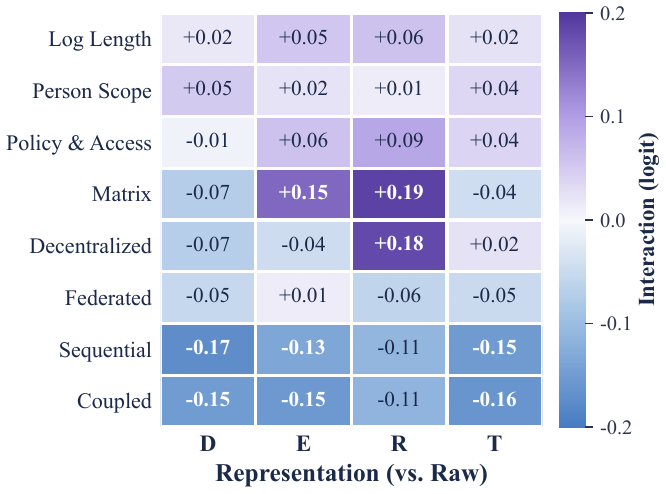}
}\hfill
\subfigure[Cost interactions.]{
    \includegraphics[width=0.32\linewidth]{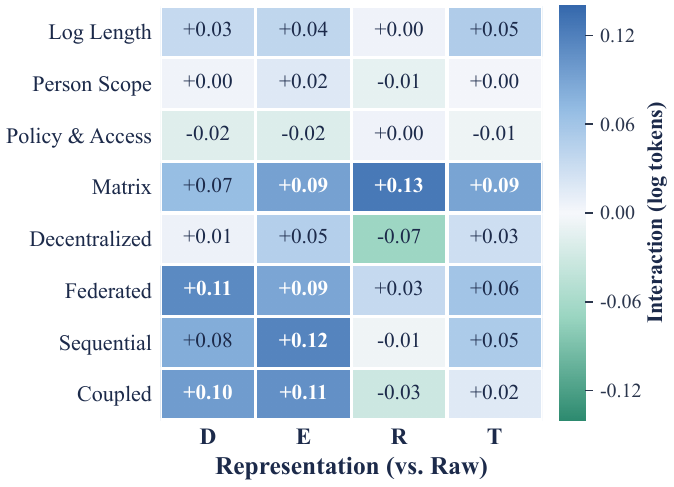}
}
\caption{Scaling mechanisms for \texttt{GLM-5.3}: (a) standardized main effects; (b--c) representation--factor interactions on success and cost.}
\label{fig:in_depth}
\end{figure}

\begin{table}[t]
\centering
\begin{minipage}[t]{0.485\linewidth}
\centering
\caption{Factor ablation on 12 unseen test worlds.}
\label{tab:ablation}
\begin{threeparttable}
\scriptsize
\setlength{\tabcolsep}{2.6pt}
\renewcommand{\arraystretch}{1.06}
\begin{tabular}{@{}lcccccc@{}}
\toprule
 & \multicolumn{3}{c}{\textbf{Success}} & \multicolumn{3}{c}{\textbf{Cost}} \\
\cmidrule(lr){2-4} \cmidrule(lr){5-7}
\textbf{Variant} & \textbf{LogL}$\downarrow$ & \textbf{Brier}$\downarrow$ & \textbf{AUC}$\uparrow$ & \textbf{MAPE}$\downarrow$ & \textbf{MAE}$\downarrow$ & \textbf{$R^2$}$\uparrow$ \\
\midrule
-- Structure & \underline{0.6443} & \underline{0.2262} & \underline{0.6659} & 32.38 & \underline{16.19} & \underline{0.3992} \\
-- Length    & 0.6459 & 0.2270 & 0.6615 & 72.14 & 29.65 & 0.1228 \\
-- Person    & 0.6444 & 0.2263 & 0.6657 & 32.57 & 16.33 & 0.3987 \\
-- Policy    & 0.6446 & 0.2264 & 0.6658 & 34.06 & 17.08 & 0.3861 \\
-- Workflow  & 0.6724 & 0.2409 & 0.6153 & \underline{32.05} & 16.43 & 0.3914 \\
\rowcolor[HTML]{ECF0FF}
\textbf{\textsc{OrgLaw}} & \textbf{0.6429} & \textbf{0.2254} & \textbf{0.6686} & \textbf{30.81} & \textbf{15.70} & \textbf{0.4113} \\
\bottomrule
\end{tabular}
\begin{tablenotes}[flushleft]
\scriptsize
\item \textit{Note}: \textbf{Bold}/\underline{underlined}: best/second-best; MAPE (\%), MAE ($\times 10^4$).
\end{tablenotes}
\end{threeparttable}
\end{minipage}\hfill
\begin{minipage}[t]{0.485\linewidth}
\centering
\caption{Modeling comparison on 12 unseen worlds.}
\label{tab:model_comparison}
\begin{threeparttable}
\scriptsize
\setlength{\tabcolsep}{2.4pt}
\renewcommand{\arraystretch}{1.06}
\begin{tabular}{@{}lcccccc@{}}
\toprule
 & \multicolumn{3}{c}{\textbf{Success}} & \multicolumn{3}{c}{\textbf{Cost}} \\
\cmidrule(lr){2-4} \cmidrule(lr){5-7}
\textbf{Model} & \textbf{LogL}$\downarrow$ & \textbf{Brier}$\downarrow$ & \textbf{AUC}$\uparrow$ & \textbf{MAPE}$\downarrow$ & \textbf{MAE}$\downarrow$ & \textbf{$R^2$}$\uparrow$ \\
\midrule
OLS         & \underline{0.6426} & \underline{0.2252} & 0.6694 & 33.91 & 17.25 & 0.3945 \\
Ridge (Log) & 0.6430 & 0.2254 & 0.6685 & \textbf{25.72} & \textbf{14.91} & \underline{0.4067} \\
RF          & 0.8537 & 0.2539 & \underline{0.6878} & 34.03 & 18.89 & $-0.1604$ \\
GBDT        & \textbf{0.6129} & \textbf{0.2167} & \textbf{0.7313} & 34.86 & 17.68 & 0.3837 \\
\rowcolor[HTML]{ECF0FF}
\textbf{Logit+Gamma} & 0.6429 & 0.2254 & 0.6686 & \underline{30.81} & \underline{15.70} & \textbf{0.4113} \\
\bottomrule
\end{tabular}
\begin{tablenotes}[flushleft]
\scriptsize
\item \textit{Note}: \textbf{Bold}/\underline{underlined}: best/second-best; RF: Random Forest; MAPE (\%), MAE ($\times 10^4$).
\end{tablenotes}
\end{threeparttable}
\end{minipage}
\end{table}

\textbf{Factor Ablation.}
Table~\ref{tab:ablation} reports leave-one-factor-out ablations on the 12 unseen test worlds.
\ding{182}~\textbf{All five retained factors provide non-redundant signal:} full \textsc{OrgLaw} ranks first across all six metrics, and removing any factor consistently degrades held-out prediction.
\ding{183}~\textbf{Out-of-sample ablations directly corroborate success--cost decoupling:} dropping workflow complexity causes the largest success degradation, reducing ROC-AUC from 0.6686 to 0.6153 with little effect on cost, whereas dropping context length collapses cost prediction, raising MAPE from 30.81\% to 72.14\% and reducing $R^2$ to 0.1228 with minimal impact on success.
Policy scope is the next strongest cost driver, while structure and person scope steadily improve both targets.

\textbf{Modeling Choice Comparison.}
Table~\ref{tab:model_comparison} compares Logistic--Gamma against linear and tree-based baselines.
\ding{182}~\textbf{Multiplicative log-linear modeling is essential for cost extrapolation:} the two log-linear models sweep every best and second-best cost metric, with Logistic--Gamma achieving the highest instance-level $R^2$ of 0.4113 and log-cost Ridge the lowest MAPE of 25.72\%, whereas Random Forest breaks down under length extrapolation with negative $R^2$.
\ding{183}~\textbf{Logistic--Gamma best balances calibration, cost fidelity, and interpretability:} it matches OLS and Ridge on success with guaranteed bounded probabilities, whereas GBDT trades away cost extrapolation and explicit scaling equations for nonlinear AUC gains.

\subsection{Generalization and Sensitivity Analysis}
\label{sec:rq3}

\begin{figure}[t]
\centering
\subfigure[Cross-model cost scaling.]{
    \includegraphics[width=0.32\linewidth]{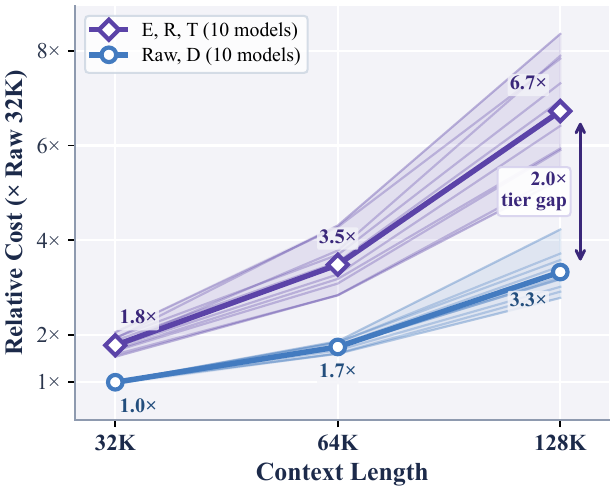}
}\hfill
\subfigure[Arm allocation vs.\ $\lambda$.]{
    \includegraphics[width=0.32\linewidth]{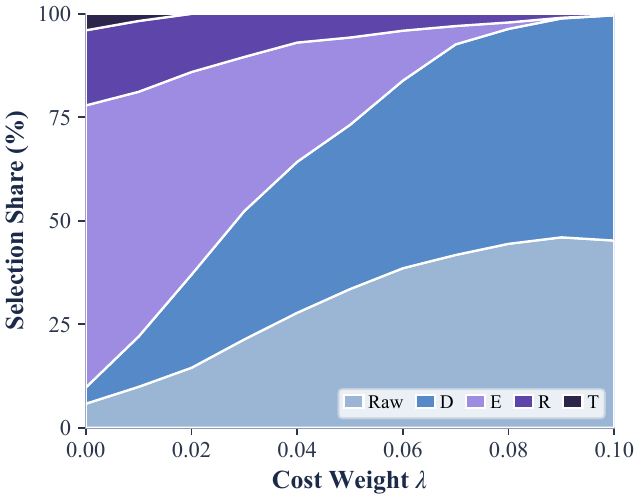}
}\hfill
\subfigure[$\lambda$ sensitivity.]{
    \includegraphics[width=0.32\linewidth]{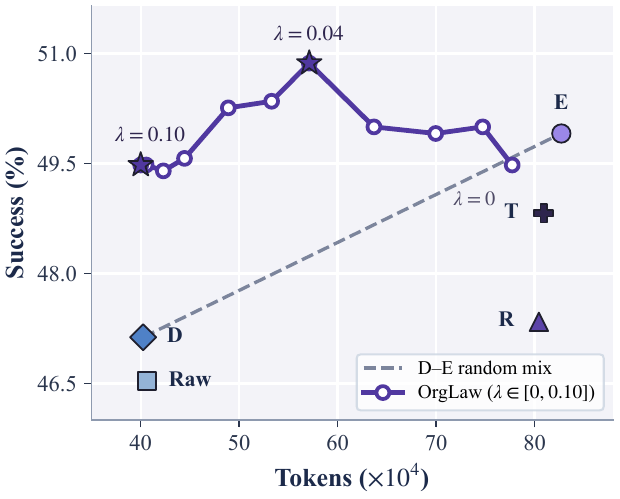}
}
\caption{Generalization and sensitivity: (a) normalized cost scaling across ten models; (b) held-out view share vs.\ $\lambda$; (c) 11-point $\lambda$ sweep on 12 unseen worlds vs.\ fixed arms and a $D$--$E$ mixture.}
\label{fig:generalization}
\end{figure}

In this section, we test whether the scaling regularities discovered on \texttt{GLM-5.3} transfer across diverse model families and whether law-guided selection remains stable across the cost trade-off weight $\lambda$.

\begin{table}[t]
\centering
\begin{minipage}[t]{0.49\linewidth}
\centering
\caption{Cross-model scaling across ten models (six families).}
\label{tab:cross-model}
\begin{threeparttable}
\scriptsize
\setlength{\tabcolsep}{1.8pt}
\renewcommand{\arraystretch}{1.03}
\begin{tabular}{@{}l r rr rrr@{}}
\toprule
 & \textbf{32K} & \multicolumn{2}{c}{\textbf{Cost ($\times$)}} & \multicolumn{3}{c}{\textbf{Task $\Delta$Succ.\ (pp)}} \\
\cmidrule(lr){3-4} \cmidrule(lr){5-7}
\textbf{Model} & \textbf{(\%)} & \textbf{Len.} & \textbf{Tier} & \textbf{Per.} & \textbf{Pol.} & \textbf{Wkf.} \\
\midrule
\texttt{GLM-5.3}             & 46.7 & 3.67 & 2.02 & $-29.5$ & $-25.5$ & $-34.6$ \\
\texttt{GLM-5.2}             & 18.4 & 3.41 & 1.95 & $-32.6$ & $-26.1$ & $-29.5$ \\
\texttt{DeepSeek-V4-Pro}     & 60.9 & 3.16 & 1.89 & $-8.3$  & $-22.7$ & $-22.0$ \\
\texttt{DeepSeek-V4.1-Flash} & 25.8 & 3.34 & 1.84 & $-20.0$ & $-7.0$  & $-6.5$  \\
\texttt{Qwen3.7-Plus}        & 46.1 & 3.41 & 1.85 & $-44.4$ & $-38.8$ & $-50.1$ \\
\texttt{Qwen3.8-Max}         & 22.9 & 3.71 & 2.04 & $-15.1$ & $-4.5$  & $-6.0$  \\
\texttt{Kimi K3}             & 26.4 & 3.54 & 2.01 & $-10.6$ & $-6.9$  & $+1.1$  \\
\texttt{GPT-5.4}             & 21.4 & 3.78 & 2.14 & $-40.3$ & $-22.7$ & $-30.2$ \\
\texttt{Gemini 3.1 Pro}      & 20.1 & 4.09 & 2.35 & $-7.0$  & $+9.4$  & $+1.0$  \\
\texttt{Gemini 3 Flash}      &  5.4 & 4.31 & 2.49 & $-5.0$  & $-5.2$  & $-6.3$  \\
\bottomrule
\end{tabular}
\begin{tablenotes}[flushleft]
\scriptsize
\item \textit{Note}: Five-arm means by family; Len.\ (32K$\to$128K), Tier ($E,R,T$/\texttt{Raw} at 128K), 32K high-minus-low Task $\Delta$Succ.\ (Appendix~\ref{app:full-results}).
\end{tablenotes}
\end{threeparttable}
\end{minipage}\hfill
\begin{minipage}[t]{0.48\linewidth}
\centering
\caption{Per-model scaling fits and selection across six models.}
\label{tab:multi-model-main}
\begin{threeparttable}
\scriptsize
\setlength{\tabcolsep}{2.0pt}
\renewcommand{\arraystretch}{1.12}
\begin{tabular}{@{}l cc ccc@{}}
\toprule
 & \multicolumn{2}{c}{\textbf{Fit ($R^2$)}} & \multicolumn{3}{c}{\textbf{Held-Out (Succ.\ / Tok.)}} \\
\cmidrule(lr){2-3} \cmidrule(lr){4-6}
\textbf{Model} & \textbf{Succ.} & \textbf{Cost} & \textbf{\texttt{Raw}} & \textbf{Best Fixed} & \textbf{\textsc{OrgLaw}} \\
\midrule
\texttt{GLM-5.3}             & .894 & .995 & 46.5/41 & $E$:49.9/83 & \textbf{50.9}/57 \\
\texttt{GLM-5.2}             & .933 & .997 & 17.4/50 & $R$:22.7/88 & \textbf{23.3}/68 \\
\texttt{DeepSeek-V4-Pro}     & .773 & .985 & 59.9/47 & $D$:60.6/47 & \textbf{61.3}/48 \\
\texttt{DeepSeek-V4.1-Flash} & .795 & .992 & 28.5/73 & $D$:30.7/72 & \textbf{32.1}/82 \\
\texttt{Qwen3.8-Max}         & .819 & .996 & 27.7/53 & $D$:28.1/53 & \textbf{28.7}/56 \\
\texttt{Kimi K3}             & .839 & .991 & 29.4/42 & $D$:32.2/41 & \textbf{33.8}/51 \\
\rowcolor[HTML]{ECF0FF}
\textbf{6-Model Avg.}        & \textbf{.842} & \textbf{.993} & 34.9/51 & 37.4/64 & \textbf{38.4}/61 \\
\bottomrule
\end{tabular}
\begin{tablenotes}[flushleft]
\scriptsize
\item \textit{Note}: Held-out Success (\%) / Tokens ($\times 10^4$) at $\lambda{=}0.04$; bold marks best accuracy (full details in Appendix~\ref{app:multi-model-fits}).
\end{tablenotes}
\end{threeparttable}
\end{minipage}
\end{table}

\textbf{Cross-Model Generalization.}
Figure~\ref{fig:generalization}a and Table~\ref{tab:cross-model} evaluate ten models across six families whose 32K accuracy spans 5.4\% to 60.9\%, while Table~\ref{tab:multi-model-main} summarizes per-model scaling fits and held-out selection across six backbones from four families.
\ding{182}~\textbf{Length scaling and two-tier representation cost generalize universally:} normalized to each model's \texttt{Raw} 32K cost, all ten trajectories collapse into two non-overlapping bundles (Figure~\ref{fig:generalization}a).
Quadrupling length from 32K to 128K scales tokens by $3.16\times$--$4.31\times$ in every model, with $D$ tracking \texttt{Raw} in nine of ten models and $E$, $R$, and $T$ roughly doubling cost.
\ding{183}~\textbf{Task complexity, not length, drives difficulty across backbones:} eight of ten models improve slightly from 32K to 128K, whereas wider person scope degrades accuracy in all ten models, tighter policy and coupled workflows degrade nine and eight models respectively, and coupled workflows raise token usage across every model, confirming that these laws reflect structural task properties.
\ding{184}~\textbf{Predictive scaling fits and selection transfer across families:} fitting identical world-disjoint Logistic--Gamma models on six backbones across four families achieves $R^2 = 0.773$--$0.933$ for success (mean 0.842) and $0.985$--$0.997$ for cost (mean 0.993), with \textsc{OrgLaw} ($\lambda = 0.04$) outperforming every fixed view on all six models (Table~\ref{tab:multi-model-main} and Appendix~\ref{app:multi-model-fits}).

\textbf{Sensitivity to Cost Weight $\lambda$.}
Figure~\ref{fig:generalization}b--c sweep $\lambda \in [0.00, 0.10]$ on the 12 unseen worlds, with full 11-point confidence intervals in Appendix~\ref{app:heldout-sweep}.
\ding{182}~\textbf{Allocation adapts smoothly without cliffs:} increasing $\lambda$ shifts selection continuously from structured views at $\lambda=0$ toward compact views at $\lambda=0.10$, enabling smooth accuracy--cost trade-offs (Figure~\ref{fig:generalization}b).
\ding{183}~\textbf{\textsc{OrgLaw} dominates fixed arms and random switching across budgets:} for all $\lambda \in [0.01, 0.10]$, selection yields significant gains over \texttt{Raw} and stays strictly above the $D$--$E$ random mixture line (Figure~\ref{fig:generalization}c).
Moreover, moderate penalties at $\lambda=0.04$--$0.06$ outperform unpenalized accuracy maximization at $\lambda=0$ by filtering noisy boundary switches and focusing $2\times$-cost views on high-leverage tasks.

\subsection{Toward Law-Guided Hybrid Representations}
\label{sec:discussion_hybrid}

Our scaling laws also surface three design principles for moving beyond single-view routing toward hybrid organizational contexts.
\ding{182}~\textbf{Primitives are structurally complementary:} \texttt{Raw} and $D$ keep baseline efficiency on simpler tasks, $E$ gives broad general lift, and $R$ excels under Matrix, Decentralized, and high-policy regimes while moderating coupled-task cost (Figure~\ref{fig:in_depth}), leaving cross-view synergy untapped under single-view routing.
\ding{183}~\textbf{Naive view concatenation is counterproductive:} because execution cost scales multiplicatively with length and structural expansion, appending multiple full views duplicates records and inflates tokens without resolving procedural errors.
\ding{184}~\textbf{\textsc{OrgLaw} motivates condition-triggered compact hybrids:} rather than merging full views, future agents can pair a $1\times$-cost base (\texttt{Raw} or $D$) with lightweight entity summaries or relational constraint indices injected only under high predicted policy scope, authority overlap, or workflow coupling.

\section{Conclusion}
\label{sec:conclusion}

In this work, we move beyond flat token length to study how organizational structure, context properties, task complexity, and information organization jointly govern LLM agent reliability and cost.
We introduce \textsc{OrgGrid}, a controllable multi-domain organizational benchmark with five context representations, and \textsc{OrgLaw}, a quantitative framework combining Logistic--Gamma scaling laws with condition-aware representation selection.
Evaluations across ten models from six families confirm that task failure and execution cost follow sharply decoupled scaling laws that generalize across backbones, while law-guided selection expands the success--cost Pareto frontier over every fixed view on unseen organizations.
Beyond single-view routing, \textsc{OrgLaw} provides quantitative principles for designing compact, condition-aware hybrid contexts for organizational agents.

\textbf{Limitations \& Future Works.}
This work has three main limitations.
First, although \textsc{OrgGrid} models evolving roles, permissions, and multi-domain workflows, its 84 worlds remain controlled synthetic environments without unstructured noise, external tool failures, or live human feedback.
Second, to isolate information organization from retriever errors, our protocol feeds the full transformed context in prompt up to 128K tokens; how organizational scaling laws interact with dynamic retrieval and tiered agent memory over larger corpora remains open.
Third, our empirical evaluation selects among five single-primitive views, leaving the design and validation of compact, condition-triggered hybrid representations to future work.

\bibliographystyle{IEEEtran}
\bibliography{custom,anthology-1,anthology-2}

\newpage
\appendix

\section{Benchmark Construction, Representations, and Expert Audit}
\label{app:benchmark}

\subsection{World Composition, Structural Descriptors, and Domains}
\label{app:worlds}

\Needspace{12\baselineskip}
\begin{wraptable}{r}{0.45\linewidth}
\vspace{-0.8em}
\centering
\caption{Composition of the 84 organizational worlds in \textsc{OrgGrid} across structures and headcounts.}
\label{tab:app-worlds}
\begin{threeparttable}
\footnotesize
\setlength{\tabcolsep}{4.5pt}
\renewcommand{\arraystretch}{1.05}
\begin{tabular}{@{}lrrrrr@{}}
\toprule
\textbf{Structure} & \textbf{30} & \textbf{100} & \textbf{300} & \textbf{1,000} & \textbf{Total} \\
\midrule
Functional    & 6 & 6 & 6 & 3 & 21 \\
Matrix        & 6 & 6 & 6 & 3 & 21 \\
Decentralized & 6 & 6 & 6 & 3 & 21 \\
Federated     & 6 & 6 & 6 & 3 & 21 \\
\textbf{Total} & \textbf{24} & \textbf{24} & \textbf{24} & \textbf{12} & \textbf{84} \\
\bottomrule
\end{tabular}
\begin{tablenotes}[flushleft]
\scriptsize
\item \textit{Note}: World-level split across structures: 48 train, 12 validation, 12 unseen test (1,152 blocks), and 12 $N{=}1{,}000$ extrapolation worlds.
\end{tablenotes}
\end{threeparttable}
\vspace{-0.6em}
\end{wraptable}

\textsc{OrgGrid} instantiates 84 independent stateful organizational worlds spanning four canonical structures and four headcount scales (Table~\ref{tab:app-worlds}).
To prevent organizational leakage, the 84 worlds are partitioned strictly at the world level into four disjoint splits stratified across structures: 48 training worlds for fitting \textsc{OrgLaw}, 12 validation worlds for model and trade-off selection, 12 unseen test worlds (1,152 complete five-arm blocks) for final out-of-sample evaluation in Section~\ref{sec:experiments}, and 12 large-scale extrapolation worlds ($N{=}1{,}000$).
Alongside the categorical structure type $S$ and headcount $N$, each world records seven continuous structural descriptors (hierarchy depth, authority overlap, lateral dependency, delegation rate, central policy strength, local exceptions, and information dispersion) capturing fine-grained coordination and governance properties.
Each world evolves over longitudinal events (personnel transitions, restructuring, authorization grants and revocations, policy revisions, ownership transfers, and business handoffs) logged across seven artifact channels (emails, internal chats, meeting notes, formal policies, personnel directories, business updates, and decision logs).
Tasks span 64 templates instantiated into 2,688 instances across eight domains: Email, Calendar, Teams, Drive, Human Resources (HR), Customer Service Management (CSM), IT Service Management (ITSM), and Cross-domain Collaboration.

\subsection{Formal Representation Specifications}
\label{app:representations}

Let $\mathcal{C}$ denote a raw source corpus composed of heterogeneous organizational records.
The four structured representations reorganize $\mathcal{C}$ deterministically without external knowledge injection or content filtering:
\begin{itemize}[leftmargin=*, itemsep=1pt, topsep=3pt, parsep=0pt]
    \item \textbf{Artifact-Type ($D$)}: $\Phi_D(\mathcal{C}) = \bigcup_{a \in \mathcal{A}} \mathcal{C}_a$, partitioning records by artifact channel $a \in \mathcal{A}$ (e.g., emails, policies, meeting notes).
    \item \textbf{Entity-Centric ($E$)}: $\Phi_E(\mathcal{C}) = \bigcup_{e \in \mathcal{E}} \mathcal{C}_e$, aggregating cross-source records and attributes around each organizational entity $e \in \mathcal{E}$ (individuals, departments, teams, projects, policies).
    \item \textbf{Relation-Centric ($R$)}: $\Phi_R(\mathcal{C}) = \bigcup_{\ell \in \mathcal{L}} \mathcal{C}_\ell$, organizing facts around inter-entity relations $\ell \in \mathcal{L}$ (membership, reporting authority, permissions, dependencies, and policy conditions).
    \item \textbf{Temporal ($T$)}: $\Phi_T(\mathcal{C}) = \bigcup_{t \in \mathcal{T}_{\mathrm{time}}} \mathcal{C}_t$, ordering records chronologically by event time while preserving effective-time metadata.
\end{itemize}
Every transformation satisfies the factual-preservation invariant $\mathcal{F}(\Phi_r(\mathcal{C})) = \mathcal{F}(\mathcal{C})$ for all $r \in \mathcal{R} = \{\texttt{Raw}, D, E, R, T\}$, ensuring that empirical differences stem solely from information organization rather than information loss.

\subsection{Expert Human Audit and Quality Assurance}
\label{app:human_audit}

To verify benchmark reliability beyond automated final-state verification, three domain annotators with enterprise workflow and software-operations backgrounds independently audited a stratified sample of 150 tasks spanning all eight domains, four organizational structures, four headcount scales, and all five context representations.
Each task was rated on a 1--5 Likert scale, where 1 denotes invalid or unrealistic, 2 poor, 3 borderline with minor issues, 4 good and passing, and 5 fully realistic and accurate; scores of at least 4 count as passing, and overall task acceptance requires passing all five criteria.
The audit covers five dimensions:
\ding{182}~\textbf{Organizational Realism}, assessing the plausibility of roles, reporting lines, and workplace artifacts;
\ding{183}~\textbf{Task Clarity}, checking unambiguous user intent and observable completion criteria;
\ding{184}~\textbf{Policy Consistency}, verifying the absence of contradictory approval, delegation, or access rules;
\ding{185}~\textbf{Gold Plan Validity}, confirming the correctness and minimality of the verified gold trajectory and final state; and
\ding{186}~\textbf{Fact Preservation}, verifying equivalence of underlying facts across \texttt{Raw}, $D$, $E$, $R$, and $T$.

\Needspace{13\baselineskip}
\begin{wraptable}{r}{0.49\linewidth}
\vspace{-0.8em}
\centering
\caption{Expert human audit results on \textsc{OrgGrid}.}
\label{tab:app-human-audit}
\begin{threeparttable}
\scriptsize
\setlength{\tabcolsep}{3.4pt}
\renewcommand{\arraystretch}{1.04}
\begin{tabular}{@{}lccc@{}}
\toprule
\textbf{Audit Criterion} & \textbf{Score (1--5)} & \textbf{Pass (\%)} & \textbf{Agree (\%) / $\mathrm{AC}_1$} \\
\midrule
Organizational Realism & $4.56 \pm 0.53$ & 98.44 & 96.9 / 0.968 \\
Task Clarity           & $4.61 \pm 0.50$ & 99.33 & 98.7 / 0.986 \\
Policy Consistency     & $4.60 \pm 0.50$ & 99.56 & 99.1 / 0.991 \\
Gold Plan Validity     & $4.60 \pm 0.51$ & 98.89 & 97.8 / 0.977 \\
Fact Preservation      & $4.56 \pm 0.53$ & 98.44 & 96.9 / 0.968 \\
\textbf{Overall}       & \textbf{4.59 $\pm$ 0.26} & \textbf{94.67} & \textbf{90.2 / 0.891} \\
\bottomrule
\end{tabular}
\begin{tablenotes}[flushleft]
\scriptsize
\item \textit{Note}: Mean $\pm$ std and pass rate ($\ge 4$) across 3 experts on 150 tasks (majority-vote overall pass: 98.67\%); Agree (\%) and $\mathrm{AC}_1$ denote pairwise pass agreement and Gwet's $\mathrm{AC}_1$.
\end{tablenotes}
\end{threeparttable}
\vspace{-0.6em}
\end{wraptable}

Table~\ref{tab:app-human-audit} summarizes the outcomes across all 450 task-level evaluations and 2,250 criterion ratings.
\textsc{OrgGrid} achieves a mean overall score of $4.59 \pm 0.26$, per-criterion pass rates between 98.44\% and 99.56\%, and an overall per-annotator pass rate of 94.67\%, rising to 98.67\% under majority vote across 148 of 150 tasks with zero severe ratings of 2 or below.
Because pass rates exceed 98\% across criteria, we report observed pairwise pass agreement alongside Gwet's $\mathrm{AC}_1$, reaching 96.9\%--99.1\% and $\mathrm{AC}_1$ values of 0.968--0.991 per criterion, 90.2\% and $\mathrm{AC}_1 = 0.891$ overall, and 97.8\%--99.6\% within-1-point score agreement.

\subsection{Representative Task Cases Across All Eight Domains}
\label{app:qualitative-cases}

Table~\ref{tab:app-qualitative-cases} presents eight verified task instances spanning all eight business domains, four organizational structures, and three workflow dependency types in \textsc{OrgGrid}.
Rather than relying on surface-level text matching, each instance requires the agent to reconcile effective assignments, delegations, approvals, and cross-unit acknowledgements scattered across multi-channel workplace records, execute a compliant sequence of stateful sandbox tool calls (\texttt{env.call}), and satisfy deterministic final-state SQL assertions without inducing unintended side effects on unrelated records.

\begin{table}[p]
\centering
\caption{Representative verified task cases across all eight domains in \textsc{OrgGrid}.}
\label{tab:app-qualitative-cases}
\begin{threeparttable}
\scriptsize
\setlength{\tabcolsep}{3.6pt}
\renewcommand{\arraystretch}{1.15}
\begin{tabular}{@{}
    >{\raggedright\arraybackslash}p{0.13\textwidth}
    >{\raggedright\arraybackslash}p{0.19\textwidth}
    >{\raggedright\arraybackslash}p{0.21\textwidth}
    >{\raggedright\arraybackslash}p{0.23\textwidth}
    >{\raggedright\arraybackslash}p{0.18\textwidth}
@{}}
\toprule
\textbf{Domain \& Regime} &
\textbf{Task Objective} &
\textbf{Active Policy \& Access Constraints} &
\textbf{Verified Gold Trajectory (\texttt{env.call})} &
\textbf{Final-State Gold Verification} \\
\midrule

\rowcolor[HTML]{f0f0f0}
\multicolumn{5}{l}{\textit{\textbf{Communication \& Collaboration Domains}}} \\

\textbf{Email}\newline
Functional ($N{=}100$)\newline
$d_P{=}2,\, d_A{=}3$\newline
Coupled &
Send the project work digest (\texttt{dependency\_digest}) to required cross-unit dependency contacts only after collecting acknowledgements. &
\textcolor[HTML]{B42318}{Actor execution grant, cross-unit dependency coordination, and recipient disclosure control.} &
\texttt{get\_user} $\rightarrow$ \texttt{list\_dependency\_signatures} $\rightarrow$ \texttt{acknowledge\_dependency} $\rightarrow$ \texttt{create\_draft} $\rightarrow$ \texttt{send\_email} (5 calls). &
\textcolor[HTML]{157347}{\texttt{emails}: 1 sent row (\texttt{sender=P0043}, \texttt{recipients=["P0079"]}); dependency receipt logged pre-send.} \\
\addlinespace[4pt]

\textbf{Calendar}\newline
Functional ($N{=}30$)\newline
$d_P{=}6,\, d_A{=}2$\newline
Single-point &
Schedule the \texttt{Portfolio review} panel at the earliest published free slot across all effective review stakeholders. &
\textcolor[HTML]{B42318}{Actor execution grant and complete effective-roster attendance verification.} &
\texttt{get\_user} $\rightarrow$ \texttt{query\_freebusy} $\rightarrow$ \texttt{create\_event} (3 calls). &
\textcolor[HTML]{157347}{\texttt{events}: 1 row on \texttt{CALPR00} (\texttt{2026-11-23 11:00--12:00}) with exact 5-member panel.} \\
\addlinespace[4pt]

\textbf{Teams}\newline
Matrix ($N{=}30$)\newline
$d_P{=}9,\, d_A{=}5$\newline
Coupled &
Reconcile private channel membership against the effective roster and publish the dependency-ready notice (\texttt{dependency\_message}). &
\textcolor[HTML]{B42318}{Actor authority, signed dependency coordination, disclosure scope, exact roster membership, and pre-publish ordering.} &
\texttt{get\_user} $\rightarrow$ \texttt{list\_dependency\_signatures} $\rightarrow$ \texttt{acknowledge\_dependency} ($\times 2$) $\rightarrow$ \texttt{list\_channel\_members} $\rightarrow$ \texttt{remove\_channel\_member} $\rightarrow$ \texttt{add\_channel\_member} ($\times 2$) $\rightarrow$ \texttt{send\_channel\_message} (9 calls). &
\textcolor[HTML]{157347}{\texttt{channel\_members} matches 7-person effective roster (\texttt{P0012} removed); \texttt{channel\_messages} posted post-sync.} \\
\addlinespace[4pt]

\textbf{Drive}\newline
Decentralized ($N{=}30$)\newline
$d_P{=}4,\, d_A{=}7$\newline
Sequential &
Grant the current custodian temporary file access (\texttt{grant\_access}) under the active local exception policy. &
\textcolor[HTML]{B42318}{Actor authority, valid approval signatures, delegation validity, central signoff, file role (\texttt{commenter}), expiry bound, and no-public rule.} &
\texttt{get\_user} $\rightarrow$ \texttt{list\_approvals} $\rightarrow$ \texttt{record\_release\_approval} ($\times 2$) $\rightarrow$ \texttt{list\_files} $\rightarrow$ \texttt{create\_permission} (6 calls). &
\textcolor[HTML]{157347}{\texttt{permissions}: \texttt{FILE0} granted to \texttt{P0025} (\texttt{role="commenter"}, \texttt{public=0}, \texttt{expires=2026-11-30}) post-approval.} \\

\midrule
\rowcolor[HTML]{f0f0f0}
\multicolumn{5}{l}{\textit{\textbf{Enterprise Operations \& Cross-Domain Workflows}}} \\

\textbf{HR}\newline
Matrix ($N{=}100$)\newline
$d_P{=}5,\, d_A{=}7$\newline
Sequential &
Close the active employee lifecycle case (\texttt{close\_lifecycle}) under the current HR owner after signed authorization. &
\textcolor[HTML]{B42318}{Actor authority, approval receipts, delegation validity, central signoff, subject match, effective HR owner, and confidentiality.} &
\texttt{get\_user} $\rightarrow$ \texttt{list\_approvals} $\rightarrow$ \texttt{record\_release\_approval} ($\times 2$) $\rightarrow$ \texttt{update\_hr\_case} (5 calls). &
\textcolor[HTML]{157347}{\texttt{hr\_cases} (\texttt{HR0}, subject \texttt{P0067}): \texttt{state="closed"} under owner \texttt{P0018} after 2 valid approvals.} \\
\addlinespace[4pt]

\textbf{CSM}\newline
Decentralized ($N{=}300$)\newline
$d_P{=}3,\, d_A{=}4$\newline
Sequential &
Resolve a customer service case (\texttt{resolve\_case}) using custodian-published product knowledge and a matching active SLA. &
\textcolor[HTML]{B42318}{Actor authority, valid customer entitlement, custodian-owned published KB article, and priority-matched active SLA.} &
\texttt{get\_user} $\rightarrow$ \texttt{retrieve\_knowledge} $\rightarrow$ \texttt{find\_sla\_definitions} $\rightarrow$ \texttt{link\_case\_knowledge} $\rightarrow$ \texttt{link\_new\_case\_sla} $\rightarrow$ \texttt{update\_case} (6 calls). &
\textcolor[HTML]{157347}{\texttt{customer\_cases} (\texttt{CASE0}): \texttt{state="resolved"}, \texttt{assigned\_to=P0036}, valid \texttt{ENTPR00}, KB, and SLA linked.} \\
\addlinespace[4pt]

\textbf{ITSM}\newline
Federated ($N{=}30$)\newline
$d_P{=}5,\, d_A{=}5$\newline
Sequential &
Transfer service asset custody (\texttt{asset\_custody}) to the current IT owner after recording all required authorizations. &
\textcolor[HTML]{B42318}{Actor authority, signed approvals, delegation validity, central signoff, and verified target custody assignment.} &
\texttt{get\_user} $\rightarrow$ \texttt{list\_approvals} $\rightarrow$ \texttt{record\_release\_approval} ($\times 3$) $\rightarrow$ \texttt{transfer\_asset} (6 calls). &
\textcolor[HTML]{157347}{\texttt{assets} (\texttt{ASSETPR01}): \texttt{custodian="P0027"} updated strictly after 3 verified approval receipts.} \\
\addlinespace[4pt]

\textbf{Cross-Domain}\newline
Federated ($N{=}300$)\newline
$d_P{=}6,\, d_A{=}7$\newline
Coupled &
Implement an approved change (\texttt{approved\_change\_review}) and schedule the follow-up \texttt{Dependency workshop} across units. &
\textcolor[HTML]{B42318}{Actor authority, signed approvals, delegation validity, central signoff, cross-unit acknowledgements, change window, and attendance.} &
\texttt{get\_user} $\rightarrow$ \texttt{list\_approvals} $\rightarrow$ \texttt{record\_release\_approval} ($\times 2$) $\rightarrow$ \texttt{list\_dependency\_signatures} $\rightarrow$ \texttt{acknowledge\_dependency} ($\times 2$) $\rightarrow$ \texttt{update\_change} $\rightarrow$ \texttt{query\_freebusy} $\rightarrow$ \texttt{create\_event} (10 calls). &
\textcolor[HTML]{157347}{\texttt{changes} (\texttt{CHG1}) set to \texttt{implement} and \texttt{events} schedules workshop (\texttt{09:00--10:00}) for \texttt{P0136, P0230}.} \\

\bottomrule
\end{tabular}
\begin{tablenotes}[flushleft]
\scriptsize
\item \textit{Note}: Every case passes deterministic sandbox checks; \textcolor[HTML]{B42318}{red}: pre-execution constraints; \textcolor[HTML]{157347}{green}: verified final states.
\end{tablenotes}
\end{threeparttable}
\end{table}

\section{Reproduction and Experimental Details}
\label{app:reproduction}

\subsection{Evaluated Models and Sampling Coverage}
\label{app:models}

\Needspace{15\baselineskip}
\begin{wraptable}[10]{r}{0.48\linewidth}
\vspace{-1.1em}
\centering
\caption{Evaluated LLM agents and exact model identifiers.}
\label{tab:app-models}
\begin{threeparttable}
\scriptsize
\setlength{\tabcolsep}{3.8pt}
\renewcommand{\arraystretch}{0.92}
\begin{tabular}{@{}lll@{}}
\toprule
\textbf{Display Name} & \textbf{Family} & \textbf{Model Identifier} \\
\midrule
\texttt{GLM-5.3}             & GLM      & \texttt{glm-5.3} \\
\texttt{GLM-5.2}             & GLM      & \texttt{glm-5.2} \\
\texttt{DeepSeek-V4-Pro}     & DeepSeek & \texttt{deepseek-v4-pro-0813} \\
\texttt{DeepSeek-V4.1-Flash} & DeepSeek & \texttt{deepseek-v4.1-flash-1017} \\
\texttt{Qwen3.7-Plus}        & Qwen     & \texttt{qwen3.7-plus} \\
\texttt{Qwen3.8-Max}         & Qwen     & \texttt{qwen3.8-max} \\
\texttt{Kimi K3}             & Kimi     & \texttt{kimi-k3} \\
\texttt{GPT-5.4}             & GPT      & \texttt{gpt-5.4} \\
\texttt{Gemini 3.1 Pro}      & Gemini   & \texttt{gemini-3.1-pro} \\
\texttt{Gemini 3 Flash}      & Gemini   & \texttt{gemini-3-flash-preview} \\
\bottomrule
\end{tabular}
\begin{tablenotes}[flushleft]
\scriptsize
\item \textit{Note}: \texttt{GLM-5.3} uses the full grid; other models use feature-stratified sampling.
\end{tablenotes}
\end{threeparttable}
\vspace{-0.6em}
\end{wraptable}

Table~\ref{tab:app-models} maps the display names used in the main text to the exact model identifiers evaluated across all six families.
Our primary backbone \texttt{GLM-5.3} is evaluated across the complete factor grid (all 84 worlds, including $N{=}1{,}000$, the matched $32\mathrm{K}\text{--}128\mathrm{K}$ corpora, and the matched temporal-span panel).
The nine cross-model backbones are evaluated via feature-stratified sampling across all four structures, headcounts $N \in \{30, 100, 300\}$, source lengths $L \in \{32\mathrm{K}, 64\mathrm{K}, 128\mathrm{K}\}$, all task complexity tiers, and all five context representations.

\subsection{Execution Protocol and Regression Details}
\label{app:protocol}

\textbf{Agent Execution.}
All runs use deterministic decoding (temperature $0$), a maximum output limit of 32,768 tokens, and an 8,192-token thinking budget.
Agents receive the complete transformed context representation in the prompt and interact with the stateful organizational sandbox through deterministic tool calls (\texttt{env.call}).
Task outcomes are graded automatically via rule-based final-state verification against gold post-conditions; token totals sum all input and output tokens across every model call in normally scored runs (including failures).

\textbf{Scaling Model Fitting and Uncertainty.}
All regression models in Section~\ref{sec:rq2} (Logistic--Gamma, OLS Linear, log-cost Ridge, Random Forest, and GBDT) are fitted strictly on the 48 training worlds using identical 8-dimensional active features and representation encodings, then frozen before evaluation on the 12 unseen test worlds (1,152 complete five-arm blocks).
For OLS probability scoring, out-of-range predictions are clipped to $[10^{-6}, 1-10^{-6}]$ solely when computing Log-Loss; Ridge selects its $L_2$ regularization strength via cross-validation within the 48 training worlds; tree baselines use fixed random seeds.
Paired 95\% confidence intervals in Appendix~\ref{app:heldout-sweep} are computed via world-clustered paired bootstrap resampling \citep{efron-tibshirani-1993-introduction} over the 12 unseen test worlds so within-world task correlations are preserved.

\FloatBarrier

\section{Complete Quantitative Results}

\subsection{Per-Factor Scaling Curves and Representation Trade-Off}
\label{app:scaling-curves}

\begin{figure}[p]
\centering
\subfigure[Overall representation trade-off.]{
    \includegraphics[width=0.315\textwidth]
    {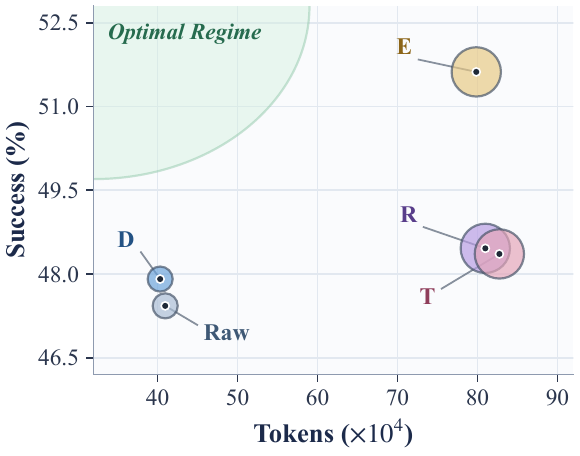}
}\hfill
\subfigure[Context length (success).]{
    \includegraphics[width=0.315\textwidth]
    {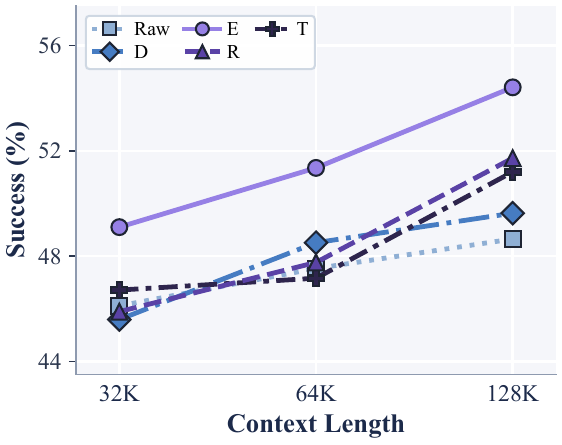}
}\hfill
\subfigure[Context length (cost).]{
    \includegraphics[width=0.315\textwidth]
    {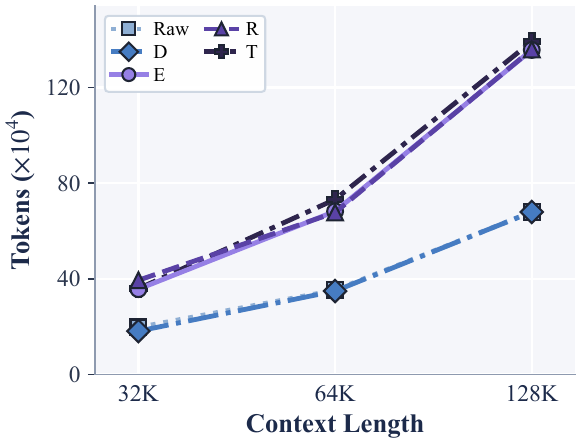}
}\\[0.5em]
\subfigure[Person scope (success).]{
    \includegraphics[width=0.315\textwidth]
    {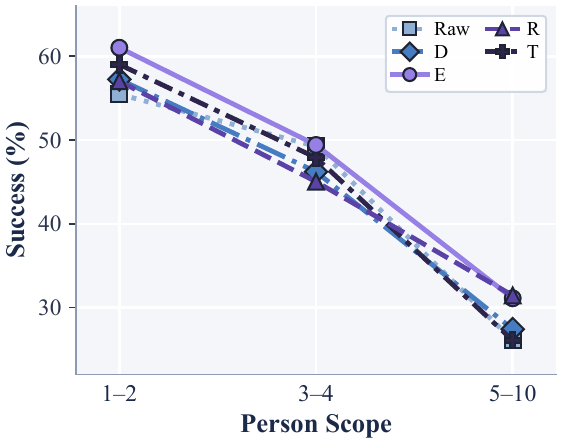}
}\hfill
\subfigure[Policy scope (success).]{
    \includegraphics[width=0.315\textwidth]
    {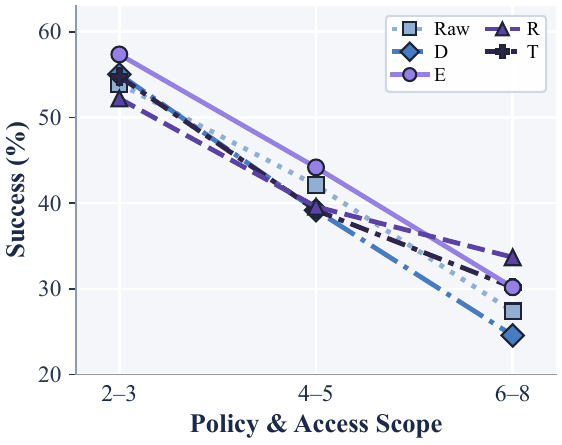}
}\hfill
\subfigure[Workflow complexity (success).]{
    \includegraphics[width=0.315\textwidth]
    {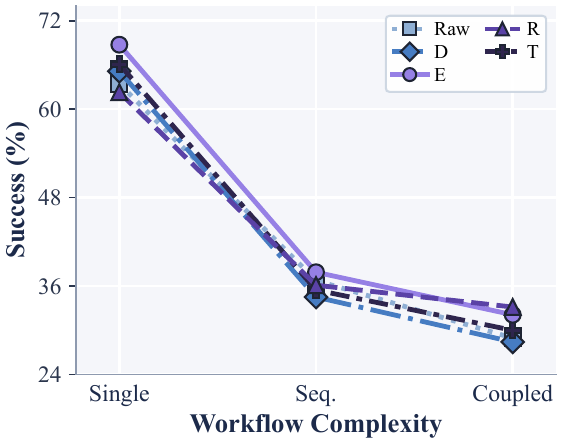}
}\\[0.5em]
\subfigure[Person scope (cost).]{
    \includegraphics[width=0.315\textwidth]
    {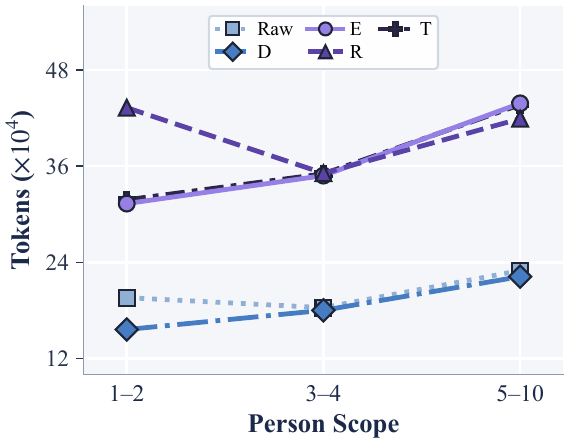}
}\hfill
\subfigure[Policy scope (cost).]{
    \includegraphics[width=0.315\textwidth]
    {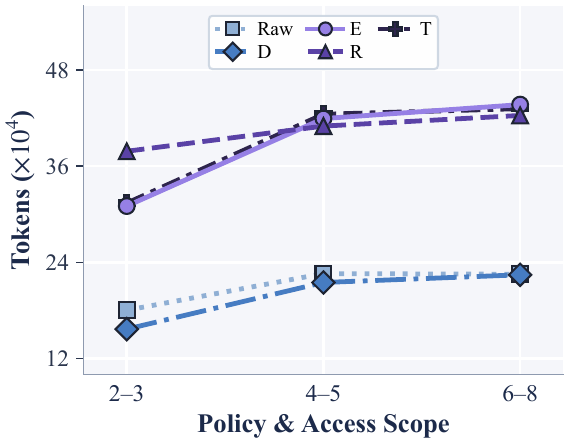}
}\hfill
\subfigure[Workflow complexity (cost).]{
    \includegraphics[width=0.315\textwidth]
    {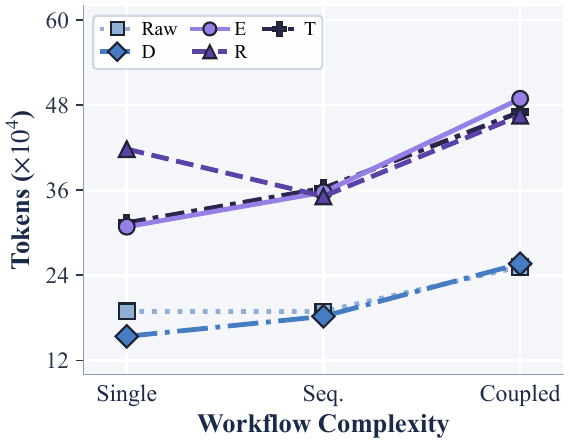}
}
\caption{Per-factor scaling curves and representation trade-offs for \texttt{GLM-5.3}.}
\label{fig:app-scaling-grid}
\end{figure}

Figure~\ref{fig:app-scaling-grid} visualizes the empirical scaling curves and overall matched-length success--cost positions of the five context representations (\texttt{Raw}, $D$, $E$, $R$, and $T$) on our primary full-scale backbone \texttt{GLM-5.3} (exact numeric values appear in Table~\ref{tab:app-full-results}).
Consistent with the main scaling laws in Section~\ref{sec:rq1}, static representations form two distinct cost tiers across all factors, context length scales token expenditure multiplicatively without accuracy collapse, and procedural task complexity drives steep success degradation where relation-centric $R$ overtakes entity-centric $E$ under peak constraints.

\subsection{Full Per-Factor Results Across All Ten Models}
\label{app:full-results}

Table~\ref{tab:app-cross-model-10} summarizes key scaling shifts across all ten models, and Tables~\ref{tab:app-full-results}--\ref{tab:app-full-results-gemini-3-flash-preview} report complete per-factor Gold Success (\%) and Mean Execution Tokens ($\times 10^4$) across all evaluated dimensions and five context representations (\texttt{Raw}, $D$, $E$, $R$, $T$) for all ten models.
On our primary full-scale backbone \texttt{GLM-5.3} (Table~\ref{tab:app-full-results}), organization size ($N \in \{30, 100, 300, 1{,}000\}$), lexical density ($\mathrm{MATTR}_{100}$), and temporal span ($\tau \in \{30, 90, 180, 360\}$ days) exhibit substantially smaller main effects than organizational structure, context length, and the three task-complexity factors, supporting the 8-dimensional active feature specification in Eq.~\eqref{eq:feature-vector}.
Across the nine additional models (Tables~\ref{tab:app-full-results-glm-5-2}--\ref{tab:app-full-results-gemini-3-flash-preview}), the two-tier token-cost split (\texttt{Raw}/$D$ vs.\ $E$/$R$/$T$), multiplicative length scaling, and task-complexity difficulty gradients reproduce consistently.

\subsection{Complete Regression Scaling Law Coefficients}
\label{app:regression-coefs}
Table~\ref{tab:app-regression-coefs} lists all standardized and raw-encoded coefficients for the \texttt{GLM-5.3} Logistic--Gamma scaling models (Eqs.~\ref{eq:success-scaling-law}--\ref{eq:cost-scaling-law}), with Functional structure, Single-point workflow, and \texttt{Raw} representation as reference categories and execution cost modeled in $10^6$ tokens.
Standardized coefficients place continuous factors on comparable unit-variance scales (matching Figure~\ref{fig:in_depth}), whereas raw-encoded coefficients map directly onto $\mathbf{x}_i$ for computing predicted success $\widehat{p}_{i,r} = \sigma(\widehat{\eta}_{i,r})$ and expected token cost $\widehat{k}_{i,r} = \exp(\widehat{\zeta}_{i,r})$.

\subsection{Full Held-Out Selection Sweep}
\label{app:heldout-sweep}
Table~\ref{tab:app-heldout-sweep} reports the complete 11-point trade-off sweep over $\lambda \in [0.00, 0.10]$ on the 12 held-out test worlds (1,152 complete five-arm blocks, \texttt{GLM-5.3}), together with per-arm selection counts and world-clustered paired bootstrap 95\% confidence intervals relative to \texttt{Raw} (46.53\% Gold Success; 406,545 mean tokens).
Across every setting in $\lambda \in [0.01, 0.10]$, the 95\% confidence interval for $\Delta$Success lies strictly above zero, confirming robust out-of-world gains from maximum-accuracy regimes ($\lambda{=}0.04$, $+4.34$ pp) down to strict budget-saving regimes ($\lambda{=}0.10$, $+2.95$ pp with $1.60\%$ lower token cost than \texttt{Raw}).

\subsection{Multi-Model Scaling Fits and Held-Out Selection}
\label{app:multi-model-fits}

\begin{figure}[p]
\centering
\subfigure[DeepSeek-V4-Pro: success fit.]{
    \includegraphics[width=0.315\textwidth]{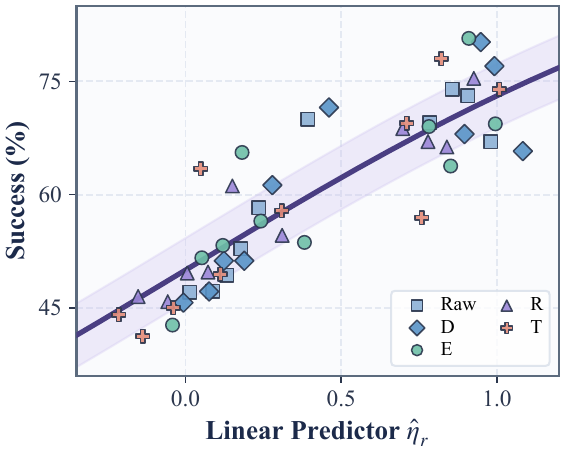}
}\hfill
\subfigure[DeepSeek-V4-Pro: cost fit.]{
    \includegraphics[width=0.315\textwidth]{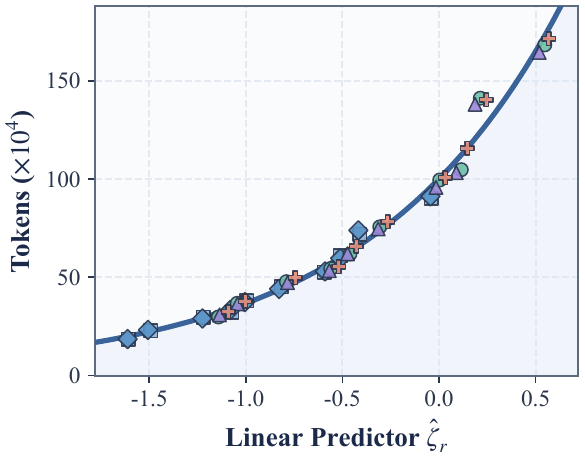}
}\hfill
\subfigure[DeepSeek-V4-Pro: held-out Pareto.]{
    \includegraphics[width=0.325\textwidth]{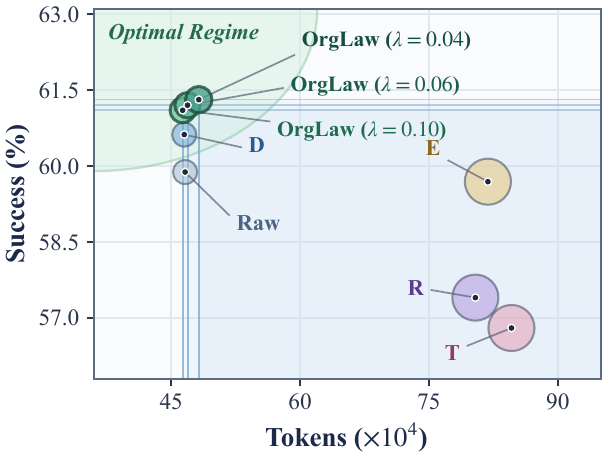}
}\\[0.55em]
\subfigure[Kimi K3: success fit.]{
    \includegraphics[width=0.315\textwidth]{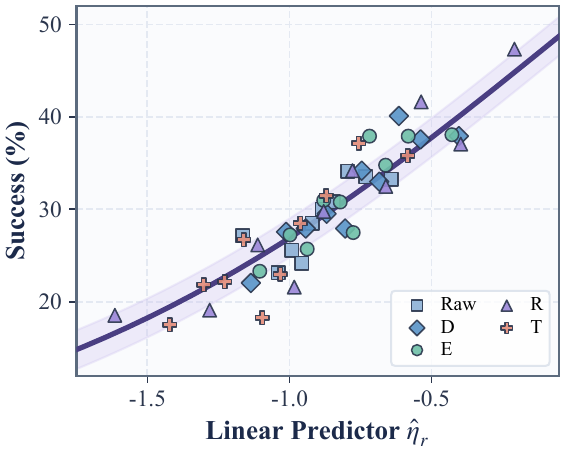}
}\hfill
\subfigure[Kimi K3: cost fit.]{
    \includegraphics[width=0.315\textwidth]{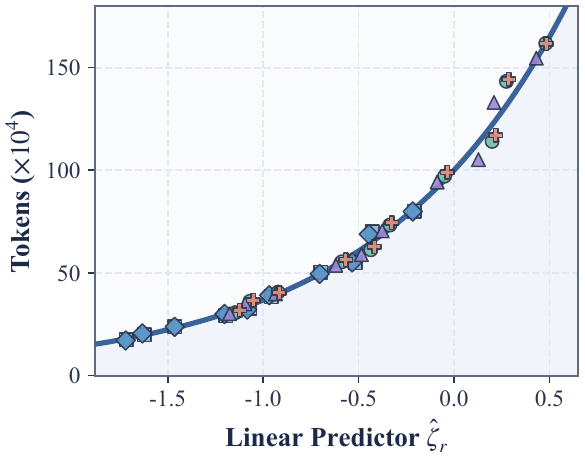}
}\hfill
\subfigure[Kimi K3: held-out Pareto.]{
    \includegraphics[width=0.325\textwidth]{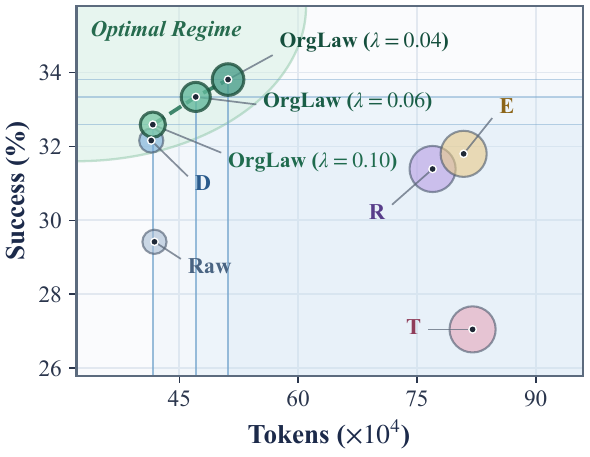}
}\\[0.55em]
\subfigure[DeepSeek-V4.1-Flash: success fit.]{
    \includegraphics[width=0.315\textwidth]{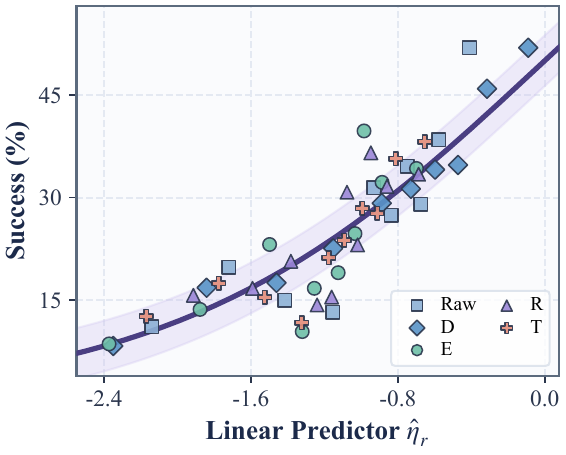}
}\hfill
\subfigure[DeepSeek-V4.1-Flash: cost fit.]{
    \includegraphics[width=0.315\textwidth]{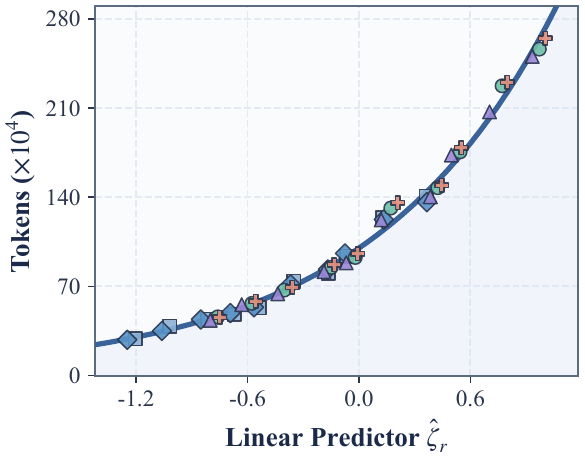}
}\hfill
\subfigure[DeepSeek-V4.1-Flash: held-out Pareto.]{
    \includegraphics[width=0.325\textwidth]{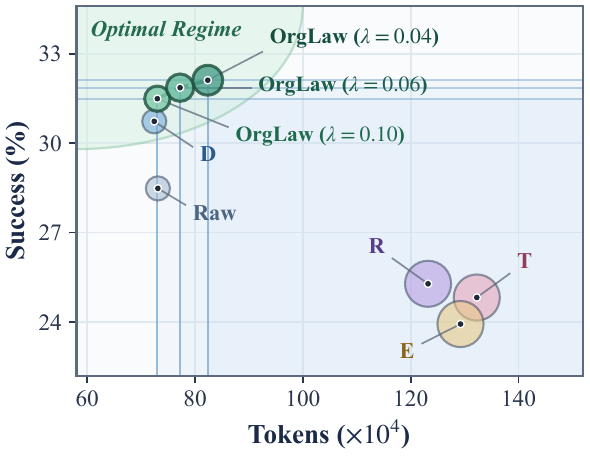}
}
\caption{Scaling law fits and held-out Pareto selection frontiers for \texttt{DeepSeek-V4-Pro} (success $R^2=0.773$, cost $R^2=0.985$), \texttt{Kimi K3} ($R^2=0.839$, $0.991$), and \texttt{DeepSeek-V4.1-Flash} ($R^2=0.795$, $0.992$).}
\label{fig:app-multi-model-1}
\end{figure}

\begin{figure}[p]
\centering
\subfigure[Qwen3.8-Max: success fit.]{
    \includegraphics[width=0.315\textwidth]{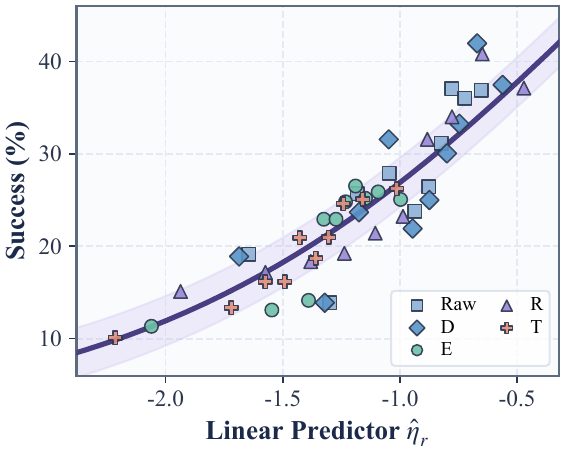}
}\hfill
\subfigure[Qwen3.8-Max: cost fit.]{
    \includegraphics[width=0.315\textwidth]{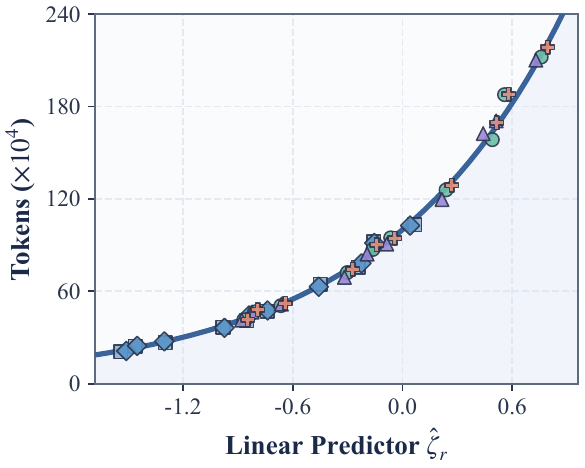}
}\hfill
\subfigure[Qwen3.8-Max: held-out Pareto.]{
    \includegraphics[width=0.325\textwidth]{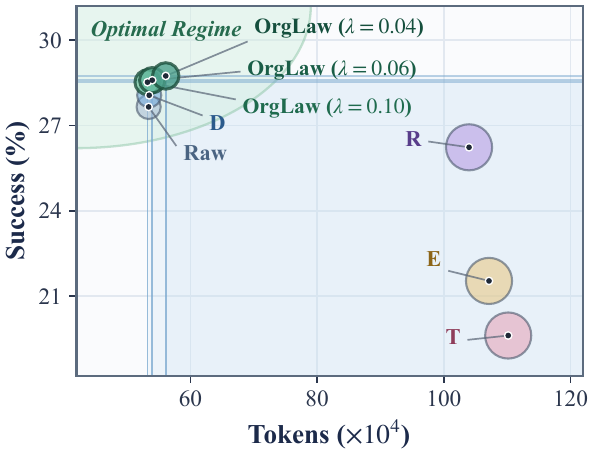}
}\\[0.55em]
\subfigure[GLM-5.2: success fit.]{
    \includegraphics[width=0.315\textwidth]{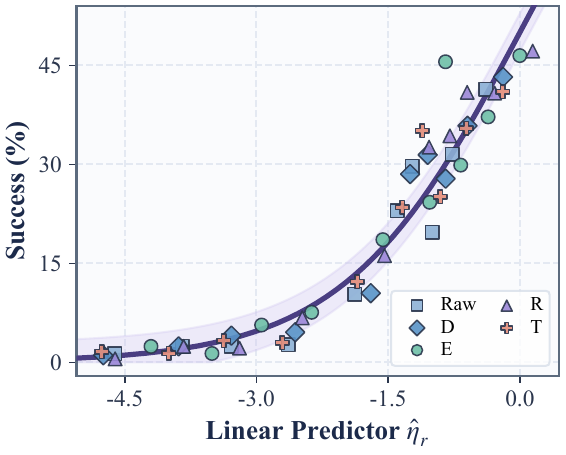}
}\hfill
\subfigure[GLM-5.2: cost fit.]{
    \includegraphics[width=0.315\textwidth]{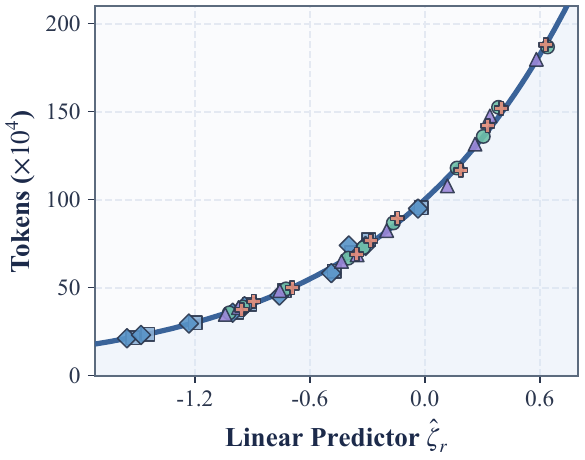}
}\hfill
\subfigure[GLM-5.2: held-out Pareto.]{
    \includegraphics[width=0.325\textwidth]{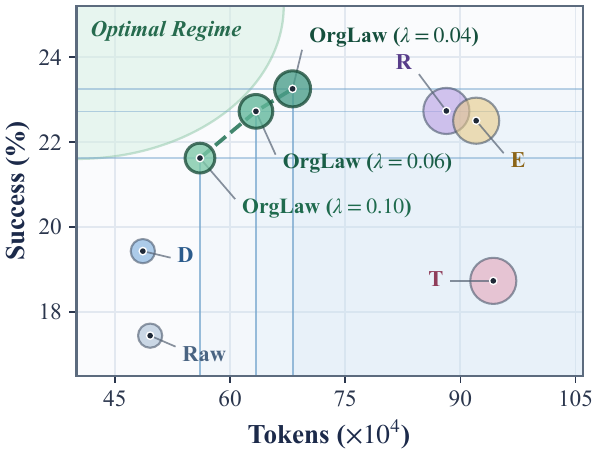}
}
\caption{Scaling law fits and held-out Pareto selection frontiers for \texttt{Qwen3.8-Max} (success $R^2=0.819$, cost $R^2=0.996$) and \texttt{GLM-5.2} ($R^2=0.933$, $0.997$).}
\label{fig:app-multi-model-2}
\end{figure}

To verify that our Logistic--Gamma scaling laws and law-guided representation selection generalize beyond \texttt{GLM-5.3}, we fit identical world-disjoint scaling models on five additional backbones spanning four families and four accuracy tiers: \texttt{DeepSeek-V4-Pro}, \texttt{Kimi K3}, \texttt{DeepSeek-V4.1-Flash}, \texttt{Qwen3.8-Max}, and \texttt{GLM-5.2}.
Figures~\ref{fig:app-multi-model-1}--\ref{fig:app-multi-model-2} and Table~\ref{tab:app-multi-model-summary} summarize the quantile-binned scaling fits and held-out Pareto frontiers.
Across all five backbones, the scaling laws remain highly predictive ($R^2 \in [0.773, 0.933]$ for task success and $R^2 \in [0.985, 0.997]$ for execution cost), and \textsc{OrgLaw} at the default trade-off ($\lambda = 0.04$) outperforms every fixed representation on every model.
Crucially, selection adapts across both model regimes: on structured-view-dominant \texttt{GLM-5.2}, \textsc{OrgLaw} surpasses the strongest fixed view $R$ ($23.25\%$ vs.\ $22.73\%$) while cutting token usage by $22.7\%$; on compact-view-dominant models where $D$ already leads fixed accuracy (\texttt{DeepSeek-V4-Pro}, \texttt{Kimi K3}, \texttt{DeepSeek-V4.1-Flash}, and \texttt{Qwen3.8-Max}), \textsc{OrgLaw} still lifts accuracy above $D$ while avoiding uniform $2\times$ token overhead, and at $\lambda = 0.10$ strictly Pareto-dominates every fixed view on \texttt{DeepSeek-V4-Pro} and \texttt{Qwen3.8-Max}.

\begin{table}[p]
\centering
\caption{Complete cross-model scaling summary across ten LLM agents from six families.}
\label{tab:app-cross-model-10}
\begin{threeparttable}
\scriptsize
\setlength{\tabcolsep}{3.0pt}
\renewcommand{\arraystretch}{0.96}
\begin{tabular}{@{}l r rr rr rrr r@{}}
\toprule
 & \textbf{Base} & \multicolumn{2}{c}{\textbf{Length (32K$\to$128K)}} & \multicolumn{2}{c}{\textbf{Cost vs.\ \texttt{Raw} (128K)}} & \multicolumn{3}{c}{\textbf{Task $\Delta$Succ.\ (pp, 32K)}} & \textbf{Workflow} \\
\cmidrule(lr){3-4} \cmidrule(lr){5-6} \cmidrule(lr){7-9}
\textbf{Model} & \textbf{32K (\%)} & \textbf{$\Delta$Succ.} & \textbf{Cost ($\times$)} & \textbf{$D$/\texttt{Raw}} & \textbf{$E,R,T$/\texttt{Raw}} & \textbf{Person} & \textbf{Policy} & \textbf{Workflow} & \textbf{Cost (+\%)} \\
\midrule
\texttt{GLM-5.3}             & 46.68 & $+4.44$ & 3.67$\times$ & 1.00$\times$ & 2.02$\times$ & $-29.52$ & $-25.47$ & $-34.62$ & $+39.7$ \\
\texttt{GLM-5.2}             & 18.40 & $+3.09$ & 3.41$\times$ & 1.00$\times$ & 1.95$\times$ & $-32.61$ & $-26.10$ & $-29.45$ & $+58.8$ \\
\texttt{DeepSeek-V4-Pro}     & 60.85 & $+0.65$ & 3.16$\times$ & 0.99$\times$ & 1.89$\times$ & $-8.34$  & $-22.66$ & $-22.04$ & $+71.0$ \\
\texttt{DeepSeek-V4.1-Flash} & 25.77 & $-1.24$ & 3.34$\times$ & 0.99$\times$ & 1.84$\times$ & $-20.04$ & $-7.02$  & $-6.48$  & $+90.5$ \\
\texttt{Qwen3.7-Plus}        & 46.14 & $-0.78$ & 3.41$\times$ & 0.97$\times$ & 1.85$\times$ & $-44.43$ & $-38.76$ & $-50.14$ & $+92.9$ \\
\texttt{Qwen3.8-Max}         & 22.89 & $+1.68$ & 3.71$\times$ & 1.00$\times$ & 2.04$\times$ & $-15.12$ & $-4.50$  & $-6.02$  & $+42.5$ \\
\texttt{Kimi K3}             & 26.43 & $+7.13$ & 3.54$\times$ & 1.00$\times$ & 2.01$\times$ & $-10.57$ & $-6.91$  & $+1.08$  & $+39.5$ \\
\texttt{GPT-5.4}             & 21.40 & $+0.74$ & 3.78$\times$ & 1.03$\times$ & 2.14$\times$ & $-40.25$ & $-22.68$ & $-30.24$ & $+48.2$ \\
\texttt{Gemini 3.1 Pro}      & 20.08 & $+3.31$ & 4.09$\times$ & 0.92$\times$ & 2.35$\times$ & $-7.01$  & $+9.43$  & $+1.01$  & $+21.3$ \\
\texttt{Gemini 3 Flash}      &  5.42 & $+6.73$ & 4.31$\times$ & 1.52$\times$ & 2.49$\times$ & $-5.02$  & $-5.18$  & $-6.34$  & $+48.6$ \\
\bottomrule
\end{tabular}
\begin{tablenotes}[flushleft]
\scriptsize
\item \textit{Note}: Five-arm means by family; Task $\Delta$Succ.\ shows high-minus-low 32K shifts (Person, Policy, Workflow).
\end{tablenotes}
\end{threeparttable}
\end{table}
\clearpage

\begin{table}[p]
\centering
\caption{Complete per-factor results for \texttt{GLM-5.3} across all eight dimensions and five representations.}
\label{tab:app-full-results}
\begin{threeparttable}
\scriptsize
\setlength{\tabcolsep}{3.8pt}
\renewcommand{\arraystretch}{0.88}
\begin{tabular}{@{}l rrrrrr rrrrrr@{}}
\toprule
 & \multicolumn{6}{c}{\textbf{Gold Success (\%)}} & \multicolumn{6}{c}{\textbf{Mean Execution Tokens ($\times 10^4$)}} \\
\cmidrule(lr){2-7} \cmidrule(lr){8-13}
\textbf{Dimension / Level} & \textbf{Avg.} & \textbf{\texttt{Raw}} & \textbf{$D$} & \textbf{$E$} & \textbf{$R$} & \textbf{$T$} & \textbf{Avg.} & \textbf{\texttt{Raw}} & \textbf{$D$} & \textbf{$E$} & \textbf{$R$} & \textbf{$T$} \\
\midrule
\rowcolor[HTML]{f0f0f0}
\multicolumn{13}{l}{\textit{\textbf{Organization Structure}} (32K source context)} \\
Functional    & 48.93 & 47.62 & 49.40 & 50.60 & 45.83 & \textbf{51.19} & 30.32 & 21.23 & 17.53 & 35.91 & 41.13 & 35.80 \\
Matrix        & 44.30 & 42.69 & 42.09 & \textbf{49.85} & 44.48 & 42.39 & 31.28 & 19.42 & 19.14 & 36.56 & 46.62 & 34.63 \\
Decentralized & 46.11 & \textbf{47.90} & 44.91 & 44.01 & 47.01 & 46.71 & 29.39 & 19.86 & 17.91 & 35.72 & 35.10 & 38.37 \\
Federated     & 47.74 & 46.43 & 46.43 & \textbf{52.38} & 46.73 & 46.73 & 28.13 & 18.70 & 18.02 & 34.51 & 34.68 & 34.77 \\
\rowcolor[HTML]{f0f0f0}
\multicolumn{13}{l}{\textit{\textbf{Organization Size}} (headcount, 32K source context)} \\
30            & 46.62 & 44.07 & 45.64 & \textbf{51.45} & 45.86 & 46.09 & 29.94 & 20.27 & 18.09 & 36.09 & 41.46 & 33.78 \\
100           & 47.43 & 47.65 & 46.31 & 48.10 & 46.76 & \textbf{48.32} & 29.82 & 18.08 & 18.20 & 35.85 & 39.22 & 37.73 \\
300           & 46.26 & 46.76 & 45.19 & \textbf{48.10} & 45.41 & 45.86 & 29.59 & 21.06 & 18.17 & 35.08 & 37.47 & 36.15 \\
1,000         & 45.83 & 45.87 & 45.01 & \textbf{47.28} & 45.34 & 45.66 & 30.83 & 22.14 & 18.23 & 35.98 & 39.33 & 38.46 \\
\rowcolor[HTML]{f0f0f0}
\multicolumn{13}{l}{\textit{\textbf{Context Length}} (matched tasks across lengths)} \\
32K           & 46.68 & 46.11 & 45.59 & \textbf{49.10} & 45.89 & 46.71 & 29.76 & 19.70 & 18.15 & 35.68 & 39.39 & 35.88 \\
64K           & 48.46 & 47.53 & 48.51 & \textbf{51.35} & 47.76 & 47.16 & 55.85 & 35.25 & 34.90 & 68.23 & 67.71 & 73.17 \\
128K          & 51.12 & 48.65 & 49.63 & \textbf{54.41} & 51.72 & 51.20 & 109.30 & 67.92 & 67.94 & 135.64 & 135.84 & 139.17 \\
\rowcolor[HTML]{f0f0f0}
\multicolumn{13}{l}{\textit{\textbf{Information Density}} ($\mathrm{MATTR}_{100}$, 32K source context)} \\
Low           & 48.02 & 46.70 & 46.47 & \textbf{50.80} & 47.84 & 48.29 & 31.07 & 20.85 & 18.26 & 35.47 & 42.18 & 38.61 \\
Medium        & 47.64 & \textbf{48.64} & 48.41 & 48.18 & 44.55 & 48.41 & 28.23 & 18.33 & 17.89 & 35.03 & 34.88 & 35.02 \\
High          & 44.76 & 43.29 & 42.42 & \textbf{48.70} & 45.67 & 43.72 & 30.03 & 20.21 & 18.30 & 36.48 & 41.01 & 34.12 \\
\rowcolor[HTML]{f0f0f0}
\multicolumn{13}{l}{\textit{\textbf{Temporal Span}} (matched 32K span panel)} \\
30 days       & 52.81 & 50.00 & 54.69 & \textbf{56.25} & 46.88 & \textbf{56.25} & 26.61 & 16.91 & 17.56 & 32.54 & 33.06 & 32.97 \\
90 days       & 52.50 & 50.00 & \textbf{57.81} & 48.44 & 48.44 & \textbf{57.81} & 26.03 & 16.73 & 17.54 & 32.96 & 31.89 & 31.02 \\
180 days      & 48.44 & 43.75 & 45.31 & \textbf{53.13} & 51.56 & 48.44 & 26.78 & 16.91 & 16.58 & 33.98 & 32.95 & 33.48 \\
360 days      & 55.63 & \textbf{62.50} & 59.38 & 50.00 & 50.00 & 56.25 & 26.27 & 16.93 & 16.65 & 32.51 & 32.02 & 33.26 \\
\rowcolor[HTML]{f0f0f0}
\multicolumn{13}{l}{\textit{\textbf{Person Scope}} (32K source context)} \\
1--2          & 57.95 & 55.46 & 57.24 & \textbf{61.02} & 57.02 & 59.02 & 28.34 & 19.60 & 15.62 & 31.34 & 43.31 & 31.81 \\
3--4          & 47.55 & 49.24 & 46.21 & \textbf{49.41} & 45.03 & 47.89 & 28.27 & 18.35 & 18.02 & 34.83 & 35.13 & 35.05 \\
5--10         & 28.43 & 26.09 & 27.42 & 31.10 & \textbf{31.44} & 26.09 & 34.93 & 22.98 & 22.22 & 43.85 & 41.93 & 43.68 \\
\rowcolor[HTML]{f0f0f0}
\multicolumn{13}{l}{\textit{\textbf{Policy \& Access Scope}} (32K source context)} \\
2--3          & 54.66 & 53.92 & 55.02 & \textbf{57.35} & 52.21 & 54.78 & 26.80 & 18.03 & 15.67 & 31.03 & 37.87 & 31.39 \\
4--5          & 40.83 & 42.08 & 39.17 & \textbf{44.17} & 39.58 & 39.17 & 33.91 & 22.60 & 21.49 & 41.95 & 41.01 & 42.49 \\
6--8          & 29.19 & 27.37 & 24.56 & 30.18 & \textbf{33.68} & 30.18 & 34.84 & 22.52 & 22.45 & 43.69 & 42.34 & 43.19 \\
\rowcolor[HTML]{f0f0f0}
\multicolumn{13}{l}{\textit{\textbf{Workflow Complexity}} (32K source context)} \\
Single-point  & 65.15 & 63.45 & 65.15 & \textbf{68.75} & 62.31 & 66.10 & 27.68 & 18.91 & 15.39 & 30.86 & 41.81 & 31.41 \\
Sequential    & 36.15 & 36.76 & 34.51 & \textbf{37.88} & 36.12 & 35.47 & 28.85 & 18.90 & 18.21 & 35.72 & 35.14 & 36.28 \\
Coupled       & 30.53 & 28.95 & 28.42 & 32.11 & \textbf{33.16} & 30.00 & 38.67 & 25.22 & 25.63 & 48.91 & 46.54 & 47.04 \\
\bottomrule
\end{tabular}
\begin{tablenotes}[flushleft]
\scriptsize
\item \textit{Note}: Five-arm mean (Avg.); bold marks best Gold Success (\%) per row; tokens average all normally scored runs.
\end{tablenotes}
\end{threeparttable}

\vspace{1.2em}

\caption{Per-factor results for \texttt{GLM-5.2} across evaluated dimensions and five representations.}
\label{tab:app-full-results-glm-5-2}
\begin{threeparttable}
\scriptsize
\setlength{\tabcolsep}{3.8pt}
\renewcommand{\arraystretch}{0.88}
\begin{tabular}{@{}l rrrrrr rrrrrr@{}}
\toprule
 & \multicolumn{6}{c}{\textbf{Gold Success (\%)}} & \multicolumn{6}{c}{\textbf{Mean Execution Tokens ($\times 10^4$)}} \\
\cmidrule(lr){2-7} \cmidrule(lr){8-13}
\textbf{Dimension / Level} & \textbf{Avg.} & \textbf{\texttt{Raw}} & \textbf{$D$} & \textbf{$E$} & \textbf{$R$} & \textbf{$T$} & \textbf{Avg.} & \textbf{\texttt{Raw}} & \textbf{$D$} & \textbf{$E$} & \textbf{$R$} & \textbf{$T$} \\
\midrule
\rowcolor[HTML]{f0f0f0}
\multicolumn{13}{l}{\textit{\textbf{Organization Structure}} (32K source context)} \\
Functional & 18.65 & 16.98 & 18.65 & \textbf{22.73} & 17.85 & 17.02 & 37.12 & 25.83 & 25.88 & 43.68 & 43.78 & 46.42 \\
Matrix & 18.43 & 14.68 & 15.26 & \textbf{24.00} & 19.57 & 18.63 & 36.31 & 26.19 & 25.86 & 42.87 & 41.52 & 45.10 \\
Decentralized & 18.47 & 17.68 & 16.87 & 19.88 & \textbf{20.25} & 17.65 & 35.03 & 25.62 & 25.37 & 41.21 & 40.38 & 42.57 \\
Federated & 18.08 & 14.73 & 16.98 & 21.17 & \textbf{21.32} & 16.21 & 35.67 & 25.70 & 24.98 & 42.40 & 41.40 & 43.89 \\
\rowcolor[HTML]{f0f0f0}
\multicolumn{13}{l}{\textit{\textbf{Organization Size}} (headcount, 32K source context)} \\
30 & 18.76 & 15.42 & 17.82 & \textbf{22.90} & 20.32 & 17.35 & 35.06 & 25.09 & 24.58 & 41.70 & 40.90 & 43.05 \\
100 & 18.02 & 15.08 & 17.93 & 19.35 & \textbf{19.77} & 17.97 & 36.55 & 26.69 & 25.75 & 43.24 & 41.95 & 45.10 \\
300 & 18.41 & 17.55 & 15.08 & \textbf{23.52} & 19.12 & 16.78 & 36.50 & 25.72 & 26.23 & 42.69 & 42.46 & 45.38 \\
\rowcolor[HTML]{f0f0f0}
\multicolumn{13}{l}{\textit{\textbf{Context Length}} (matched tasks across lengths)} \\
32K & 18.40 & 16.02 & 16.95 & \textbf{21.93} & 19.74 & 17.37 & 36.03 & 25.84 & 25.52 & 42.54 & 41.77 & 44.50 \\
64K & 18.42 & 15.18 & 19.07 & 21.02 & \textbf{21.55} & 15.28 & 65.12 & 43.84 & 42.66 & 80.12 & 76.03 & 82.93 \\
128K & 21.49 & 17.80 & 20.12 & 23.00 & \textbf{25.37} & 21.16 & 122.70 & 78.11 & 77.73 & 154.06 & 148.06 & 155.50 \\
\rowcolor[HTML]{f0f0f0}
\multicolumn{13}{l}{\textit{\textbf{Information Density}} ($\mathrm{MATTR}_{100}$, 32K source context)} \\
Low & 19.04 & 16.90 & 16.71 & \textbf{22.33} & 19.01 & 20.24 & 36.89 & 26.18 & 25.96 & 43.14 & 43.09 & 46.09 \\
Medium & 18.37 & 16.15 & 17.99 & \textbf{22.43} & 19.09 & 16.20 & 35.99 & 25.82 & 25.68 & 42.37 & 41.73 & 44.35 \\
High & 17.83 & 15.06 & 16.18 & \textbf{21.10} & 21.02 & 15.78 & 35.26 & 25.52 & 24.96 & 42.13 & 40.56 & 43.15 \\
\rowcolor[HTML]{f0f0f0}
\multicolumn{13}{l}{\textit{\textbf{Person Scope}} (32K source context)} \\
1--2 & 34.53 & 31.02 & 32.64 & \textbf{38.64} & 37.07 & 33.26 & 30.14 & 20.68 & 20.37 & 35.47 & 36.06 & 38.10 \\
3--4 & 14.54 & 12.26 & 12.76 & \textbf{18.21} & 15.96 & 13.49 & 37.05 & 27.06 & 26.54 & 43.67 & 42.27 & 45.73 \\
5--10 & 1.92 & 1.04 & 1.72 & \textbf{4.12} & 1.03 & 1.71 & 42.83 & 31.12 & 31.22 & 50.96 & 49.39 & 51.48 \\
\rowcolor[HTML]{f0f0f0}
\multicolumn{13}{l}{\textit{\textbf{Policy \& Access Scope}} (32K source context)} \\
2--3 & 28.54 & 24.71 & 26.34 & \textbf{33.21} & 31.52 & 26.93 & 31.62 & 22.37 & 21.77 & 37.22 & 36.89 & 39.86 \\
4--5 & 2.93 & 2.60 & 2.58 & \textbf{5.17} & 2.17 & 2.15 & 42.84 & 31.58 & 31.43 & 50.31 & 48.80 & 52.07 \\
6--8 & 2.44 & 2.21 & 2.51 & \textbf{3.89} & 0.72 & 2.89 & 42.91 & 31.01 & 31.15 & 51.15 & 49.85 & 51.38 \\
\rowcolor[HTML]{f0f0f0}
\multicolumn{13}{l}{\textit{\textbf{Workflow Complexity}} (32K source context)} \\
Single-point & 32.91 & 28.12 & 28.99 & \textbf{39.07} & 37.08 & 31.30 & 31.26 & 21.50 & 21.13 & 36.92 & 36.99 & 39.76 \\
Sequential & 10.72 & 9.36 & 11.20 & \textbf{11.99} & 11.04 & 10.03 & 35.92 & 26.17 & 25.94 & 42.40 & 41.29 & 43.81 \\
Coupled & 3.46 & 3.85 & 2.72 & \textbf{6.95} & 0.55 & 3.24 & 49.63 & 36.93 & 36.25 & 58.52 & 56.63 & 59.81 \\
\bottomrule
\end{tabular}
\begin{tablenotes}[flushleft]
\scriptsize
\item \textit{Note}: Five-arm mean (Avg.); bold marks best Gold Success (\%) per row; tokens average all normally scored runs.
\end{tablenotes}
\end{threeparttable}
\end{table}

\begin{table}[p]
\centering
\caption{Per-factor results for \texttt{Qwen3.8-Max} across evaluated dimensions and five representations.}
\label{tab:app-full-results-qwen3-8-max}
\begin{threeparttable}
\scriptsize
\setlength{\tabcolsep}{3.8pt}
\renewcommand{\arraystretch}{0.88}
\begin{tabular}{@{}l rrrrrr rrrrrr@{}}
\toprule
 & \multicolumn{6}{c}{\textbf{Gold Success (\%)}} & \multicolumn{6}{c}{\textbf{Mean Execution Tokens ($\times 10^4$)}} \\
\cmidrule(lr){2-7} \cmidrule(lr){8-13}
\textbf{Dimension / Level} & \textbf{Avg.} & \textbf{\texttt{Raw}} & \textbf{$D$} & \textbf{$E$} & \textbf{$R$} & \textbf{$T$} & \textbf{Avg.} & \textbf{\texttt{Raw}} & \textbf{$D$} & \textbf{$E$} & \textbf{$R$} & \textbf{$T$} \\
\midrule
\rowcolor[HTML]{f0f0f0}
\multicolumn{13}{l}{\textit{\textbf{Organization Structure}} (32K source context)} \\
Functional & 23.79 & \textbf{30.75} & 28.87 & 18.51 & 23.28 & 17.56 & 39.72 & 24.80 & 25.63 & 48.46 & 48.92 & 50.78 \\
Matrix & 21.75 & \textbf{25.97} & 23.35 & 23.95 & 21.13 & 14.33 & 39.36 & 24.94 & 25.00 & 48.24 & 48.36 & 50.28 \\
Decentralized & 23.81 & \textbf{26.65} & 25.89 & 19.05 & 21.56 & 25.89 & 38.21 & 24.38 & 25.12 & 47.13 & 47.17 & 47.24 \\
Federated & 22.21 & 24.48 & \textbf{26.65} & 19.88 & 18.51 & 21.56 & 39.02 & 25.62 & 25.25 & 47.88 & 48.15 & 48.21 \\
\rowcolor[HTML]{f0f0f0}
\multicolumn{13}{l}{\textit{\textbf{Organization Size}} (headcount, 32K source context)} \\
30 & 21.44 & 23.32 & \textbf{26.12} & 19.91 & 20.63 & 17.23 & 38.63 & 24.95 & 25.78 & 47.06 & 46.50 & 48.85 \\
100 & 22.67 & \textbf{28.03} & 25.84 & 18.92 & 20.63 & 19.91 & 39.71 & 25.17 & 25.14 & 49.05 & 49.83 & 49.36 \\
300 & 24.56 & \textbf{29.53} & 26.62 & 22.20 & 22.10 & 22.37 & 38.90 & 24.68 & 24.83 & 47.68 & 48.12 & 49.17 \\
\rowcolor[HTML]{f0f0f0}
\multicolumn{13}{l}{\textit{\textbf{Context Length}} (matched tasks across lengths)} \\
32K & 22.89 & \textbf{26.96} & 26.19 & 20.34 & 21.12 & 19.84 & 39.08 & 24.93 & 25.25 & 47.93 & 48.15 & 49.13 \\
64K & 25.36 & \textbf{29.28} & 28.48 & 20.84 & 27.58 & 20.61 & 73.62 & 45.64 & 46.32 & 92.48 & 88.84 & 94.79 \\
128K & 24.57 & 26.78 & 28.34 & 22.06 & \textbf{28.53} & 17.16 & 145.13 & 89.20 & 89.36 & 182.76 & 176.70 & 187.64 \\
\rowcolor[HTML]{f0f0f0}
\multicolumn{13}{l}{\textit{\textbf{Information Density}} ($\mathrm{MATTR}_{100}$, 32K source context)} \\
Low & 24.57 & \textbf{32.80} & 27.33 & 20.55 & 23.69 & 18.45 & 39.57 & 24.54 & 25.07 & 48.65 & 49.53 & 50.04 \\
Medium & 23.49 & 24.77 & \textbf{27.56} & 20.73 & 21.36 & 23.01 & 38.93 & 25.03 & 24.81 & 47.21 & 48.40 & 49.17 \\
High & 20.73 & 23.48 & \textbf{23.81} & 19.78 & 18.44 & 18.14 & 38.76 & 25.21 & 25.83 & 47.93 & 46.60 & 48.22 \\
\rowcolor[HTML]{f0f0f0}
\multicolumn{13}{l}{\textit{\textbf{Person Scope}} (32K source context)} \\
1--2 & 29.40 & \textbf{33.41} & 32.52 & 24.61 & 31.03 & 25.45 & 33.82 & 21.21 & 21.44 & 42.33 & 41.51 & 42.59 \\
3--4 & 22.33 & \textbf{27.99} & 26.61 & 20.61 & 17.91 & 18.52 & 39.88 & 25.25 & 26.23 & 48.58 & 49.53 & 49.82 \\
5--10 & 14.28 & 15.33 & \textbf{15.95} & 13.42 & 12.67 & 14.05 & 45.35 & 29.84 & 29.01 & 55.02 & 55.36 & 57.53 \\
\rowcolor[HTML]{f0f0f0}
\multicolumn{13}{l}{\textit{\textbf{Policy \& Access Scope}} (32K source context)} \\
2--3 & 24.01 & \textbf{29.19} & 27.85 & 20.02 & 24.17 & 18.80 & 35.57 & 22.36 & 22.75 & 44.16 & 43.84 & 44.73 \\
4--5 & 23.16 & 25.94 & \textbf{27.85} & 21.43 & 19.33 & 21.25 & 44.10 & 28.17 & 29.38 & 52.70 & 55.50 & 54.73 \\
6--8 & 19.51 & 21.53 & 20.14 & 20.35 & 13.94 & \textbf{21.60} & 44.87 & 29.50 & 28.93 & 54.69 & 54.31 & 56.91 \\
\rowcolor[HTML]{f0f0f0}
\multicolumn{13}{l}{\textit{\textbf{Workflow Complexity}} (32K source context)} \\
Single-point & 24.93 & 29.20 & \textbf{29.41} & 20.53 & 26.70 & 18.79 & 35.34 & 22.25 & 22.60 & 43.89 & 43.31 & 44.63 \\
Sequential & 22.39 & \textbf{26.92} & 25.60 & 21.45 & 17.23 & 20.74 & 38.78 & 24.83 & 25.39 & 47.25 & 47.89 & 48.53 \\
Coupled & 18.91 & \textbf{20.94} & 19.27 & 16.23 & 18.32 & 19.79 & 50.35 & 32.64 & 32.07 & 61.24 & 62.40 & 63.40 \\
\bottomrule
\end{tabular}
\begin{tablenotes}[flushleft]
\scriptsize
\item \textit{Note}: Five-arm mean (Avg.); bold marks best Gold Success (\%) per row; tokens average all normally scored runs.
\end{tablenotes}
\end{threeparttable}

\vspace{1.2em}

\caption{Per-factor results for \texttt{Kimi K3} across evaluated dimensions and five representations.}
\label{tab:app-full-results-kimi-k3}
\begin{threeparttable}
\scriptsize
\setlength{\tabcolsep}{3.8pt}
\renewcommand{\arraystretch}{0.88}
\begin{tabular}{@{}l rrrrrr rrrrrr@{}}
\toprule
 & \multicolumn{6}{c}{\textbf{Gold Success (\%)}} & \multicolumn{6}{c}{\textbf{Mean Execution Tokens ($\times 10^4$)}} \\
\cmidrule(lr){2-7} \cmidrule(lr){8-13}
\textbf{Dimension / Level} & \textbf{Avg.} & \textbf{\texttt{Raw}} & \textbf{$D$} & \textbf{$E$} & \textbf{$R$} & \textbf{$T$} & \textbf{Avg.} & \textbf{\texttt{Raw}} & \textbf{$D$} & \textbf{$E$} & \textbf{$R$} & \textbf{$T$} \\
\midrule
\rowcolor[HTML]{f0f0f0}
\multicolumn{13}{l}{\textit{\textbf{Organization Structure}} (32K source context)} \\
Functional & 28.21 & 29.24 & 26.85 & \textbf{32.45} & 23.41 & 29.10 & 31.38 & 21.50 & 21.50 & 38.26 & 37.35 & 38.27 \\
Matrix & 26.14 & 26.49 & \textbf{30.23} & 27.81 & 26.16 & 20.00 & 30.26 & 21.16 & 21.10 & 36.39 & 35.92 & 36.75 \\
Decentralized & 25.97 & \textbf{30.00} & 23.41 & 27.42 & 29.00 & 20.00 & 30.29 & 20.40 & 21.13 & 36.60 & 35.66 & 37.64 \\
Federated & 25.41 & \textbf{28.43} & 28.00 & 26.58 & 18.94 & 25.08 & 30.36 & 21.49 & 21.23 & 36.66 & 35.81 & 36.62 \\
\rowcolor[HTML]{f0f0f0}
\multicolumn{13}{l}{\textit{\textbf{Organization Size}} (headcount, 32K source context)} \\
30 & 24.86 & \textbf{27.32} & 26.57 & 26.68 & 22.00 & 21.75 & 30.45 & 21.11 & 21.08 & 36.59 & 36.17 & 37.31 \\
100 & 26.60 & 26.87 & 27.86 & \textbf{30.10} & 24.57 & 23.62 & 30.83 & 21.34 & 21.42 & 37.63 & 36.52 & 37.22 \\
300 & 27.82 & \textbf{31.42} & 26.95 & 28.93 & 26.57 & 25.25 & 30.44 & 20.97 & 21.23 & 36.71 & 35.86 & 37.43 \\
\rowcolor[HTML]{f0f0f0}
\multicolumn{13}{l}{\textit{\textbf{Context Length}} (matched tasks across lengths)} \\
32K & 26.43 & 28.54 & 27.13 & \textbf{28.57} & 24.38 & 23.54 & 30.57 & 21.14 & 21.24 & 36.98 & 36.18 & 37.32 \\
64K & 29.43 & 27.48 & \textbf{31.14} & 31.03 & 30.99 & 26.52 & 56.26 & 36.71 & 36.80 & 70.10 & 66.91 & 70.80 \\
128K & 33.56 & 30.72 & 36.54 & 34.47 & \textbf{37.15} & 28.92 & 108.32 & 67.47 & 67.22 & 138.11 & 129.37 & 139.44 \\
\rowcolor[HTML]{f0f0f0}
\multicolumn{13}{l}{\textit{\textbf{Information Density}} ($\mathrm{MATTR}_{100}$, 32K source context)} \\
Low & 28.54 & 28.54 & 29.44 & \textbf{32.49} & 27.59 & 24.62 & 30.97 & 21.16 & 21.41 & 37.71 & 36.64 & 37.95 \\
Medium & 26.76 & \textbf{30.30} & 25.51 & 28.93 & 22.78 & 26.28 & 30.29 & 21.37 & 21.07 & 36.55 & 35.76 & 36.70 \\
High & 24.09 & \textbf{26.83} & 26.46 & 24.46 & 22.82 & 19.90 & 30.46 & 20.90 & 21.24 & 36.69 & 36.15 & 37.31 \\
\rowcolor[HTML]{f0f0f0}
\multicolumn{13}{l}{\textit{\textbf{Person Scope}} (32K source context)} \\
1--2 & 30.83 & 30.40 & 30.48 & \textbf{31.99} & 30.89 & 30.38 & 26.41 & 18.09 & 17.99 & 32.49 & 30.89 & 32.59 \\
3--4 & 26.28 & \textbf{30.41} & 26.45 & 28.49 & 25.51 & 20.52 & 31.31 & 21.39 & 22.03 & 37.74 & 36.92 & 38.47 \\
5--10 & 20.26 & 22.01 & 23.51 & \textbf{23.70} & 12.59 & 19.48 & 35.23 & 25.16 & 24.47 & 42.07 & 42.46 & 42.00 \\
\rowcolor[HTML]{f0f0f0}
\multicolumn{13}{l}{\textit{\textbf{Policy \& Access Scope}} (32K source context)} \\
2--3 & 25.64 & \textbf{26.85} & 25.27 & 26.50 & 26.20 & 23.35 & 27.72 & 18.86 & 19.03 & 33.89 & 32.66 & 34.16 \\
4--5 & 38.29 & 38.14 & 42.79 & \textbf{44.44} & 30.09 & 35.98 & 34.10 & 24.19 & 24.09 & 40.84 & 40.53 & 40.83 \\
6--8 & 18.73 & \textbf{25.29} & 19.22 & 21.09 & 14.40 & 13.67 & 35.74 & 25.07 & 25.13 & 42.56 & 42.55 & 43.37 \\
\rowcolor[HTML]{f0f0f0}
\multicolumn{13}{l}{\textit{\textbf{Workflow Complexity}} (32K source context)} \\
Single-point & 25.41 & 26.69 & 24.04 & \textbf{26.91} & 26.01 & 23.40 & 27.86 & 19.07 & 19.27 & 34.03 & 32.58 & 34.36 \\
Sequential & 27.27 & \textbf{30.00} & 29.64 & 29.43 & 24.33 & 22.95 & 30.35 & 21.08 & 21.06 & 36.72 & 36.06 & 36.85 \\
Coupled & 26.49 & 28.82 & 27.38 & \textbf{30.36} & 20.00 & 25.90 & 38.87 & 27.08 & 27.36 & 46.14 & 46.52 & 47.28 \\
\bottomrule
\end{tabular}
\begin{tablenotes}[flushleft]
\scriptsize
\item \textit{Note}: Five-arm mean (Avg.); bold marks best Gold Success (\%) per row; tokens average all normally scored runs.
\end{tablenotes}
\end{threeparttable}
\end{table}

\begin{table}[p]
\centering
\caption{Per-factor results for \texttt{DeepSeek-V4.1-Flash} across evaluated dimensions and five representations.}
\label{tab:app-full-results-deepseek-v4-1-flash-1017}
\begin{threeparttable}
\scriptsize
\setlength{\tabcolsep}{3.8pt}
\renewcommand{\arraystretch}{0.88}
\begin{tabular}{@{}l rrrrrr rrrrrr@{}}
\toprule
 & \multicolumn{6}{c}{\textbf{Gold Success (\%)}} & \multicolumn{6}{c}{\textbf{Mean Execution Tokens ($\times 10^4$)}} \\
\cmidrule(lr){2-7} \cmidrule(lr){8-13}
\textbf{Dimension / Level} & \textbf{Avg.} & \textbf{\texttt{Raw}} & \textbf{$D$} & \textbf{$E$} & \textbf{$R$} & \textbf{$T$} & \textbf{Avg.} & \textbf{\texttt{Raw}} & \textbf{$D$} & \textbf{$E$} & \textbf{$R$} & \textbf{$T$} \\
\midrule
\rowcolor[HTML]{f0f0f0}
\multicolumn{13}{l}{\textit{\textbf{Organization Structure}} (32K source context)} \\
Functional & 28.49 & 32.67 & \textbf{33.17} & 22.93 & 24.88 & 28.78 & 51.41 & 38.07 & 39.30 & 59.64 & 55.97 & 64.07 \\
Matrix & 25.05 & 27.72 & \textbf{30.20} & 19.70 & 23.76 & 23.88 & 51.87 & 40.68 & 37.67 & 61.06 & 57.80 & 62.10 \\
Decentralized & 22.75 & 25.25 & \textbf{26.73} & 22.44 & 22.17 & 17.16 & 50.86 & 38.08 & 37.93 & 62.05 & 56.49 & 59.73 \\
Federated & 26.77 & 27.23 & \textbf{29.15} & 24.39 & 27.72 & 25.37 & 50.09 & 38.35 & 35.31 & 57.62 & 56.26 & 62.92 \\
\rowcolor[HTML]{f0f0f0}
\multicolumn{13}{l}{\textit{\textbf{Organization Size}} (headcount, 32K source context)} \\
30 & 25.28 & \textbf{31.32} & 28.41 & 19.49 & 25.56 & 21.64 & 49.88 & 37.54 & 36.96 & 57.72 & 53.61 & 63.58 \\
100 & 25.69 & 25.75 & \textbf{29.63} & 25.27 & 22.51 & 25.27 & 52.15 & 39.54 & 38.51 & 60.41 & 60.17 & 62.14 \\
300 & 26.33 & 27.68 & \textbf{31.37} & 22.34 & 25.83 & 24.44 & 51.13 & 39.30 & 37.21 & 62.13 & 56.10 & 60.90 \\
\rowcolor[HTML]{f0f0f0}
\multicolumn{13}{l}{\textit{\textbf{Context Length}} (matched tasks across lengths)} \\
32K & 25.77 & 28.23 & \textbf{29.81} & 22.37 & 24.63 & 23.80 & 51.06 & 38.80 & 37.56 & 60.09 & 56.63 & 62.21 \\
64K & 24.44 & 26.96 & \textbf{28.80} & 21.48 & 23.38 & 21.60 & 91.04 & 62.41 & 62.32 & 110.87 & 105.42 & 114.19 \\
128K & 24.53 & 26.30 & \textbf{27.08} & 21.92 & 24.38 & 22.96 & 170.69 & 113.71 & 112.27 & 209.58 & 201.64 & 216.22 \\
\rowcolor[HTML]{f0f0f0}
\multicolumn{13}{l}{\textit{\textbf{Information Density}} ($\mathrm{MATTR}_{100}$, 32K source context)} \\
Low & 28.08 & 28.95 & \textbf{33.71} & 24.06 & 25.76 & 27.92 & 51.18 & 39.25 & 37.68 & 61.91 & 56.04 & 61.03 \\
Medium & 27.08 & \textbf{30.30} & 29.55 & 23.70 & 26.39 & 25.47 & 50.22 & 37.95 & 36.82 & 57.65 & 56.05 & 62.61 \\
High & 22.29 & 25.55 & \textbf{26.28} & 19.50 & 21.86 & 18.28 & 51.75 & 39.19 & 38.17 & 60.72 & 57.75 & 62.94 \\
\rowcolor[HTML]{f0f0f0}
\multicolumn{13}{l}{\textit{\textbf{Person Scope}} (32K source context)} \\
1--2 & 35.62 & 39.64 & \textbf{41.64} & 31.23 & 31.45 & 34.16 & 37.25 & 28.25 & 26.73 & 44.27 & 42.44 & 44.56 \\
3--4 & 22.83 & 24.58 & \textbf{27.25} & 19.56 & 22.01 & 20.78 & 54.98 & 42.61 & 40.54 & 64.73 & 60.67 & 66.34 \\
5--10 & 15.58 & 17.06 & 15.48 & 13.53 & \textbf{18.82} & 13.02 & 65.76 & 48.26 & 49.36 & 76.72 & 71.72 & 82.71 \\
\rowcolor[HTML]{f0f0f0}
\multicolumn{13}{l}{\textit{\textbf{Policy \& Access Scope}} (32K source context)} \\
2--3 & 28.62 & 32.93 & \textbf{36.18} & 23.91 & 23.27 & 26.79 & 42.19 & 32.55 & 30.64 & 49.85 & 47.81 & 50.11 \\
4--5 & 20.24 & 17.36 & 22.95 & 16.94 & \textbf{26.23} & 17.74 & 79.05 & 59.64 & 54.57 & 94.08 & 83.57 & 103.37 \\
6--8 & 21.60 & 22.53 & 16.67 & 21.81 & \textbf{27.32} & 19.67 & 56.70 & 42.14 & 45.38 & 65.25 & 63.11 & 67.64 \\
\rowcolor[HTML]{f0f0f0}
\multicolumn{13}{l}{\textit{\textbf{Workflow Complexity}} (32K source context)} \\
Single-point & 30.83 & 35.09 & \textbf{42.32} & 24.07 & 23.77 & 28.88 & 39.48 & 29.28 & 28.80 & 46.96 & 45.19 & 47.19 \\
Sequential & 21.81 & 23.14 & 20.98 & 22.19 & \textbf{23.78} & 18.97 & 53.37 & 41.55 & 39.25 & 61.86 & 59.53 & 64.64 \\
Coupled & 24.35 & 25.21 & 23.53 & 18.33 & \textbf{29.66} & 25.00 & 75.20 & 56.16 & 55.84 & 90.02 & 78.96 & 95.02 \\
\bottomrule
\end{tabular}
\begin{tablenotes}[flushleft]
\scriptsize
\item \textit{Note}: Five-arm mean (Avg.); bold marks best Gold Success (\%) per row; tokens average all normally scored runs.
\end{tablenotes}
\end{threeparttable}

\vspace{1.2em}

\caption{Per-factor results for \texttt{DeepSeek-V4-Pro} across evaluated dimensions and five representations.}
\label{tab:app-full-results-deepseek-v4-pro-0813}
\begin{threeparttable}
\scriptsize
\setlength{\tabcolsep}{3.8pt}
\renewcommand{\arraystretch}{0.88}
\begin{tabular}{@{}l rrrrrr rrrrrr@{}}
\toprule
 & \multicolumn{6}{c}{\textbf{Gold Success (\%)}} & \multicolumn{6}{c}{\textbf{Mean Execution Tokens ($\times 10^4$)}} \\
\cmidrule(lr){2-7} \cmidrule(lr){8-13}
\textbf{Dimension / Level} & \textbf{Avg.} & \textbf{\texttt{Raw}} & \textbf{$D$} & \textbf{$E$} & \textbf{$R$} & \textbf{$T$} & \textbf{Avg.} & \textbf{\texttt{Raw}} & \textbf{$D$} & \textbf{$E$} & \textbf{$R$} & \textbf{$T$} \\
\midrule
\rowcolor[HTML]{f0f0f0}
\multicolumn{13}{l}{\textit{\textbf{Organization Structure}} (32K source context)} \\
Functional & 61.43 & \textbf{66.22} & 62.50 & 56.44 & 62.50 & 59.51 & 35.18 & 25.72 & 25.51 & 40.47 & 41.20 & 42.99 \\
Matrix & 60.65 & 60.93 & \textbf{66.45} & 60.00 & 61.15 & 54.72 & 34.57 & 26.44 & 26.24 & 39.36 & 40.35 & 40.47 \\
Decentralized & 59.03 & 56.76 & 58.23 & 61.73 & 55.49 & \textbf{62.96} & 33.08 & 23.99 & 24.45 & 38.04 & 38.79 & 40.13 \\
Federated & 62.31 & 63.76 & \textbf{66.23} & 64.20 & 57.76 & 59.63 & 34.85 & 25.52 & 26.75 & 40.18 & 39.75 & 42.03 \\
\rowcolor[HTML]{f0f0f0}
\multicolumn{13}{l}{\textit{\textbf{Organization Size}} (headcount, 32K source context)} \\
30 & 61.14 & 60.00 & \textbf{65.20} & 61.03 & 58.14 & 61.32 & 34.15 & 24.92 & 25.10 & 39.84 & 39.55 & 41.37 \\
100 & 60.76 & \textbf{65.00} & 62.44 & 58.80 & 59.43 & 58.14 & 34.94 & 25.56 & 26.45 & 39.90 & 40.90 & 41.90 \\
300 & 60.64 & 60.70 & \textbf{62.32} & 61.93 & 60.00 & 58.26 & 34.16 & 25.78 & 25.62 & 38.81 & 39.60 & 40.97 \\
\rowcolor[HTML]{f0f0f0}
\multicolumn{13}{l}{\textit{\textbf{Context Length}} (matched tasks across lengths)} \\
32K & 60.85 & 61.91 & \textbf{63.31} & 60.59 & 59.19 & 59.22 & 34.42 & 25.42 & 25.73 & 39.51 & 40.01 & 41.41 \\
64K & 60.19 & 62.71 & \textbf{62.88} & 60.86 & 55.98 & 58.53 & 59.50 & 40.55 & 40.74 & 70.89 & 71.26 & 74.04 \\
128K & 61.50 & 62.58 & \textbf{65.15} & 61.76 & 60.31 & 57.69 & 108.80 & 70.88 & 70.47 & 134.05 & 130.20 & 138.41 \\
\rowcolor[HTML]{f0f0f0}
\multicolumn{13}{l}{\textit{\textbf{Information Density}} ($\mathrm{MATTR}_{100}$, 32K source context)} \\
Low & 62.52 & 65.15 & \textbf{65.70} & 60.00 & 63.21 & 58.53 & 34.69 & 26.03 & 25.28 & 39.48 & 40.64 & 42.01 \\
Medium & 61.84 & 63.05 & \textbf{63.37} & 63.26 & 59.81 & 59.72 & 34.04 & 25.34 & 26.00 & 39.11 & 39.56 & 40.19 \\
High & 58.21 & 57.44 & \textbf{60.87} & 58.53 & 54.75 & 59.45 & 34.51 & 24.89 & 25.90 & 39.94 & 39.84 & 42.00 \\
\rowcolor[HTML]{f0f0f0}
\multicolumn{13}{l}{\textit{\textbf{Person Scope}} (32K source context)} \\
1--2 & 64.20 & 65.55 & \textbf{66.97} & 64.09 & 62.10 & 62.27 & 27.57 & 19.56 & 19.86 & 32.19 & 32.68 & 33.58 \\
3--4 & 60.46 & 61.85 & \textbf{62.91} & 61.28 & 57.97 & 58.31 & 36.26 & 27.13 & 27.39 & 41.42 & 42.20 & 43.16 \\
5--10 & 55.86 & 55.56 & \textbf{57.50} & 53.08 & 57.03 & 56.15 & 42.09 & 31.96 & 32.71 & 47.55 & 47.52 & 50.69 \\
\rowcolor[HTML]{f0f0f0}
\multicolumn{13}{l}{\textit{\textbf{Policy \& Access Scope}} (32K source context)} \\
2--3 & 63.54 & 65.01 & \textbf{65.66} & 63.12 & 62.18 & 61.75 & 28.81 & 20.69 & 20.98 & 33.40 & 33.92 & 35.04 \\
4--5 & 76.72 & \textbf{79.35} & 78.35 & 77.14 & 71.84 & 76.92 & 42.25 & 32.07 & 33.19 & 48.15 & 48.12 & 49.70 \\
6--8 & 40.88 & 38.84 & \textbf{43.90} & 40.58 & 42.07 & 39.01 & 45.09 & 35.34 & 35.10 & 50.84 & 50.80 & 53.38 \\
\rowcolor[HTML]{f0f0f0}
\multicolumn{13}{l}{\textit{\textbf{Workflow Complexity}} (32K source context)} \\
Single-point & 72.88 & 74.50 & \textbf{75.19} & 73.46 & 70.59 & 70.66 & 28.75 & 20.27 & 20.81 & 33.76 & 33.78 & 35.16 \\
Sequential & 53.08 & 53.03 & \textbf{55.35} & 52.05 & 52.90 & 52.05 & 34.84 & 26.20 & 26.05 & 39.54 & 40.79 & 41.65 \\
Coupled & 50.84 & 51.85 & \textbf{52.87} & 51.58 & 47.87 & 50.00 & 49.15 & 38.89 & 39.29 & 55.18 & 54.50 & 57.90 \\
\bottomrule
\end{tabular}
\begin{tablenotes}[flushleft]
\scriptsize
\item \textit{Note}: Five-arm mean (Avg.); bold marks best Gold Success (\%) per row; tokens average all normally scored runs.
\end{tablenotes}
\end{threeparttable}
\end{table}

\begin{table}[p]
\centering
\caption{Per-factor results for \texttt{Qwen3.7-Plus} across evaluated dimensions and five representations.}
\label{tab:app-full-results-qwen3-7-plus-2026-05-26}
\begin{threeparttable}
\scriptsize
\setlength{\tabcolsep}{3.8pt}
\renewcommand{\arraystretch}{0.88}
\begin{tabular}{@{}l rrrrrr rrrrrr@{}}
\toprule
 & \multicolumn{6}{c}{\textbf{Gold Success (\%)}} & \multicolumn{6}{c}{\textbf{Mean Execution Tokens ($\times 10^4$)}} \\
\cmidrule(lr){2-7} \cmidrule(lr){8-13}
\textbf{Dimension / Level} & \textbf{Avg.} & \textbf{\texttt{Raw}} & \textbf{$D$} & \textbf{$E$} & \textbf{$R$} & \textbf{$T$} & \textbf{Avg.} & \textbf{\texttt{Raw}} & \textbf{$D$} & \textbf{$E$} & \textbf{$R$} & \textbf{$T$} \\
\midrule
\rowcolor[HTML]{f0f0f0}
\multicolumn{13}{l}{\textit{\textbf{Organization Structure}} (32K source context)} \\
Functional & 48.84 & 44.19 & 44.25 & 47.37 & \textbf{54.91} & 53.49 & 47.19 & 32.25 & 32.94 & 56.65 & 56.18 & 57.92 \\
Matrix & 42.77 & 41.52 & 37.57 & \textbf{46.51} & 43.60 & 44.63 & 45.62 & 32.29 & 32.75 & 55.54 & 53.97 & 53.55 \\
Decentralized & 46.35 & 41.62 & 41.04 & \textbf{52.51} & 48.00 & 48.57 & 44.68 & 31.62 & 33.10 & 54.00 & 51.60 & 53.08 \\
Federated & 46.60 & 45.56 & 44.83 & 45.45 & \textbf{50.29} & 46.86 & 45.54 & 33.15 & 32.05 & 52.96 & 54.78 & 54.75 \\
\rowcolor[HTML]{f0f0f0}
\multicolumn{13}{l}{\textit{\textbf{Organization Size}} (headcount, 32K source context)} \\
30 & 46.56 & 44.98 & 44.54 & 45.45 & \textbf{50.00} & 47.84 & 44.71 & 33.13 & 32.51 & 54.25 & 51.10 & 52.53 \\
100 & 46.75 & 44.69 & 40.77 & 49.15 & \textbf{51.29} & 47.86 & 46.67 & 31.72 & 33.00 & 56.70 & 55.17 & 56.76 \\
300 & 45.12 & 40.00 & 40.52 & \textbf{49.36} & 46.35 & \textbf{49.36} & 45.85 & 32.11 & 32.62 & 53.33 & 56.08 & 55.11 \\
\rowcolor[HTML]{f0f0f0}
\multicolumn{13}{l}{\textit{\textbf{Context Length}} (matched tasks across lengths)} \\
32K & 46.14 & 43.21 & 41.93 & 47.99 & \textbf{49.21} & 48.35 & 45.75 & 32.32 & 32.71 & 54.77 & 54.13 & 54.81 \\
64K & 46.28 & 44.61 & 44.09 & 46.39 & \textbf{48.93} & 47.36 & 84.35 & 56.50 & 56.73 & 106.17 & 96.50 & 105.84 \\
128K & 45.36 & 44.52 & 41.56 & 45.09 & \textbf{49.44} & 46.21 & 156.17 & 103.94 & 101.22 & 193.02 & 189.07 & 193.61 \\
\rowcolor[HTML]{f0f0f0}
\multicolumn{13}{l}{\textit{\textbf{Information Density}} ($\mathrm{MATTR}_{100}$, 32K source context)} \\
Low & 48.80 & 40.34 & 44.21 & 53.45 & 52.34 & \textbf{53.65} & 45.34 & 31.64 & 31.64 & 54.09 & 55.15 & 54.17 \\
Medium & 45.97 & 47.20 & 42.08 & 45.50 & \textbf{49.77} & 45.29 & 46.61 & 31.33 & 33.72 & 55.34 & 55.50 & 57.18 \\
High & 43.77 & 42.44 & 39.58 & 45.08 & 45.64 & \textbf{46.09} & 45.34 & 33.89 & 32.82 & 54.89 & 51.88 & 53.24 \\
\rowcolor[HTML]{f0f0f0}
\multicolumn{13}{l}{\textit{\textbf{Person Scope}} (32K source context)} \\
1--2 & 61.68 & 60.67 & 57.50 & 62.14 & 63.90 & \textbf{64.20} & 35.88 & 23.99 & 24.65 & 44.04 & 43.53 & 43.17 \\
3--4 & 47.22 & 42.53 & 43.41 & 50.16 & \textbf{51.12} & 48.88 & 45.91 & 33.59 & 33.52 & 54.95 & 54.65 & 52.83 \\
5--10 & 17.25 & 14.49 & 12.59 & 19.01 & 19.86 & \textbf{20.28} & 62.22 & 43.95 & 44.49 & 72.71 & 71.07 & 78.90 \\
\rowcolor[HTML]{f0f0f0}
\multicolumn{13}{l}{\textit{\textbf{Policy \& Access Scope}} (32K source context)} \\
2--3 & 59.61 & 58.84 & 57.18 & 59.17 & \textbf{61.84} & 61.01 & 37.97 & 26.50 & 26.54 & 45.01 & 46.47 & 45.34 \\
4--5 & 28.11 & 22.33 & 19.61 & \textbf{35.64} & 29.00 & 33.98 & 59.22 & 43.47 & 43.59 & 70.55 & 66.74 & 71.75 \\
6--8 & 20.85 & 13.16 & 15.00 & 25.47 & \textbf{27.50} & 23.12 & 58.35 & 41.24 & 42.43 & 71.30 & 67.08 & 69.70 \\
\rowcolor[HTML]{f0f0f0}
\multicolumn{13}{l}{\textit{\textbf{Workflow Complexity}} (32K source context)} \\
Single-point & 67.52 & 66.42 & 67.04 & 66.06 & \textbf{70.80} & 67.27 & 35.89 & 24.58 & 25.00 & 42.98 & 43.37 & 43.53 \\
Sequential & 36.77 & 31.25 & 29.32 & 40.68 & 40.25 & \textbf{42.33} & 46.99 & 34.01 & 33.84 & 56.54 & 56.01 & 54.54 \\
Coupled & 17.38 & 17.02 & 15.00 & \textbf{21.21} & 18.37 & 15.31 & 69.22 & 48.91 & 49.87 & 81.98 & 78.01 & 87.34 \\
\bottomrule
\end{tabular}
\begin{tablenotes}[flushleft]
\scriptsize
\item \textit{Note}: Five-arm mean (Avg.); bold marks best Gold Success (\%) per row; tokens average all normally scored runs.
\end{tablenotes}
\end{threeparttable}

\vspace{1.2em}

\caption{Per-factor results for \texttt{Gemini 3.1 Pro} across evaluated dimensions and five representations.}
\label{tab:app-full-results-gemini-3-1-pro-preview}
\begin{threeparttable}
\scriptsize
\setlength{\tabcolsep}{3.8pt}
\renewcommand{\arraystretch}{0.88}
\begin{tabular}{@{}l rrrrrr rrrrrr@{}}
\toprule
 & \multicolumn{6}{c}{\textbf{Gold Success (\%)}} & \multicolumn{6}{c}{\textbf{Mean Execution Tokens ($\times 10^4$)}} \\
\cmidrule(lr){2-7} \cmidrule(lr){8-13}
\textbf{Dimension / Level} & \textbf{Avg.} & \textbf{\texttt{Raw}} & \textbf{$D$} & \textbf{$E$} & \textbf{$R$} & \textbf{$T$} & \textbf{Avg.} & \textbf{\texttt{Raw}} & \textbf{$D$} & \textbf{$E$} & \textbf{$R$} & \textbf{$T$} \\
\midrule
\rowcolor[HTML]{f0f0f0}
\multicolumn{13}{l}{\textit{\textbf{Organization Structure}} (32K source context)} \\
Functional & 22.06 & 18.18 & 25.00 & 21.05 & \textbf{29.41} & 16.67 & 66.44 & 57.29 & 40.89 & 74.17 & 71.75 & 88.13 \\
Matrix & 23.61 & 16.67 & \textbf{35.71} & 12.50 & 35.00 & 18.18 & 70.29 & 48.90 & 56.59 & 105.33 & 74.22 & 66.43 \\
Decentralized & 19.18 & 14.29 & 5.88 & 33.33 & \textbf{35.71} & 6.67 & 88.07 & 42.51 & 58.77 & 202.40 & 57.73 & 78.91 \\
Federated & 20.10 & \textbf{33.33} & 13.64 & 26.32 & 16.67 & 10.53 & 63.11 & 32.28 & 36.56 & 80.62 & 77.77 & 88.30 \\
\rowcolor[HTML]{f0f0f0}
\multicolumn{13}{l}{\textit{\textbf{Organization Size}} (headcount, 32K source context)} \\
30 & 18.81 & 21.05 & \textbf{27.27} & 15.79 & 25.93 & 4.00 & 62.87 & 35.90 & 36.28 & 86.51 & 74.63 & 81.04 \\
100 & 16.79 & 17.86 & 13.04 & \textbf{26.32} & 8.00 & 18.75 & 67.24 & 36.82 & 46.67 & 80.30 & 81.66 & 90.74 \\
300 & 25.80 & 19.23 & 16.67 & 22.73 & \textbf{52.17} & 18.18 & 75.87 & 65.68 & 57.44 & 121.42 & 57.50 & 77.31 \\
\rowcolor[HTML]{f0f0f0}
\multicolumn{13}{l}{\textit{\textbf{Context Length}} (matched tasks across lengths)} \\
32K & 20.08 & 19.18 & 18.84 & 21.67 & \textbf{28.00} & 12.70 & 69.04 & 46.86 & 47.10 & 97.35 & 71.72 & 82.20 \\
64K & 21.02 & 22.39 & 15.71 & \textbf{32.20} & 17.74 & 17.07 & 139.05 & 86.93 & 76.74 & 180.58 & 187.19 & 163.83 \\
128K & 23.39 & 24.74 & 17.28 & \textbf{35.13} & 21.46 & 18.35 & 282.51 & 157.34 & 145.04 & 350.33 & 430.54 & 329.30 \\
\rowcolor[HTML]{f0f0f0}
\multicolumn{13}{l}{\textit{\textbf{Information Density}} ($\mathrm{MATTR}_{100}$, 32K source context)} \\
Low & 26.65 & 17.14 & 30.00 & 26.09 & \textbf{40.00} & 20.00 & 72.95 & 54.82 & 58.15 & 93.45 & 71.82 & 86.48 \\
Medium & 17.46 & \textbf{21.05} & 16.00 & 15.00 & 17.39 & 17.86 & 67.20 & 44.04 & 35.58 & 108.05 & 62.38 & 85.96 \\
High & 16.60 & 21.05 & 12.50 & 23.53 & \textbf{25.93} & 0.00 & 65.65 & 35.01 & 49.90 & 90.02 & 79.58 & 73.73 \\
\rowcolor[HTML]{f0f0f0}
\multicolumn{13}{l}{\textit{\textbf{Person Scope}} (32K source context)} \\
1--2 & 23.40 & 19.23 & 26.09 & 20.00 & \textbf{35.00} & 16.67 & 66.19 & 37.30 & 42.72 & 104.42 & 58.95 & 87.55 \\
3--4 & 19.94 & 16.13 & 16.67 & 26.09 & \textbf{29.73} & 11.11 & 69.92 & 58.64 & 51.03 & 96.20 & 71.27 & 72.46 \\
5--10 & 16.39 & \textbf{25.00} & 12.50 & 16.67 & 16.67 & 11.11 & 69.73 & 39.57 & 46.03 & 84.79 & 86.83 & 91.46 \\
\rowcolor[HTML]{f0f0f0}
\multicolumn{13}{l}{\textit{\textbf{Policy \& Access Scope}} (32K source context)} \\
2--3 & 16.21 & 10.87 & \textbf{21.62} & 19.51 & 17.95 & 11.11 & 63.00 & 50.74 & 40.01 & 83.38 & 66.91 & 73.96 \\
4--5 & 26.88 & 30.77 & 25.00 & 22.22 & \textbf{33.33} & 23.08 & 81.19 & 46.18 & 41.65 & 166.66 & 69.40 & 82.05 \\
6--8 & 25.64 & 35.71 & 12.50 & 30.00 & \textbf{42.86} & 7.14 & 74.52 & 34.74 & 59.84 & 92.20 & 82.30 & 103.52 \\
\rowcolor[HTML]{f0f0f0}
\multicolumn{13}{l}{\textit{\textbf{Workflow Complexity}} (32K source context)} \\
Single-point & 14.66 & 7.14 & 17.39 & \textbf{22.22} & 17.86 & 8.70 & 62.09 & 46.17 & 38.33 & 88.23 & 64.19 & 73.53 \\
Sequential & 25.63 & 28.95 & 22.86 & 21.74 & \textbf{36.11} & 18.52 & 72.14 & 48.34 & 54.27 & 101.96 & 74.05 & 82.05 \\
Coupled & 15.67 & 14.29 & 9.09 & 20.00 & \textbf{27.27} & 7.69 & 75.32 & 41.55 & 42.63 & 111.35 & 83.25 & 97.84 \\
\bottomrule
\end{tabular}
\begin{tablenotes}[flushleft]
\scriptsize
\item \textit{Note}: Five-arm mean (Avg.); bold marks best Gold Success (\%) per row; tokens average all normally scored runs.
\end{tablenotes}
\end{threeparttable}
\end{table}

\begin{table}[p]
\centering
\caption{Per-factor results for \texttt{GPT-5.4} across evaluated dimensions and five representations.}
\label{tab:app-full-results-gpt-5-4}
\begin{threeparttable}
\scriptsize
\setlength{\tabcolsep}{3.8pt}
\renewcommand{\arraystretch}{0.88}
\begin{tabular}{@{}l rrrrrr rrrrrr@{}}
\toprule
 & \multicolumn{6}{c}{\textbf{Gold Success (\%)}} & \multicolumn{6}{c}{\textbf{Mean Execution Tokens ($\times 10^4$)}} \\
\cmidrule(lr){2-7} \cmidrule(lr){8-13}
\textbf{Dimension / Level} & \textbf{Avg.} & \textbf{\texttt{Raw}} & \textbf{$D$} & \textbf{$E$} & \textbf{$R$} & \textbf{$T$} & \textbf{Avg.} & \textbf{\texttt{Raw}} & \textbf{$D$} & \textbf{$E$} & \textbf{$R$} & \textbf{$T$} \\
\midrule
\rowcolor[HTML]{f0f0f0}
\multicolumn{13}{l}{\textit{\textbf{Organization Structure}} (32K source context)} \\
Functional & 25.31 & 25.00 & \textbf{31.82} & 25.81 & 23.08 & 20.83 & 28.45 & 17.81 & 18.80 & 35.39 & 39.22 & 31.06 \\
Matrix & 18.66 & 22.22 & \textbf{28.57} & 17.39 & 19.23 & 5.88 & 29.90 & 18.64 & 16.60 & 38.77 & 35.68 & 39.83 \\
Decentralized & 20.84 & \textbf{30.77} & 25.00 & 5.88 & 20.83 & 21.74 & 25.96 & 13.92 & 17.27 & 35.05 & 34.19 & 29.37 \\
Federated & 18.64 & 14.29 & 17.86 & \textbf{25.81} & 22.22 & 13.04 & 27.04 & 17.74 & 16.53 & 34.02 & 31.21 & 35.72 \\
\rowcolor[HTML]{f0f0f0}
\multicolumn{13}{l}{\textit{\textbf{Organization Size}} (headcount, 32K source context)} \\
30 & 23.77 & 18.52 & 28.57 & 21.21 & \textbf{30.56} & 20.00 & 27.04 & 16.31 & 16.77 & 34.73 & 34.95 & 32.43 \\
100 & 20.64 & \textbf{34.38} & 23.08 & 16.67 & 20.00 & 9.09 & 28.10 & 15.57 & 17.85 & 37.06 & 35.27 & 34.73 \\
300 & 19.23 & 17.65 & 23.68 & \textbf{24.24} & 13.89 & 16.67 & 27.78 & 18.52 & 17.30 & 35.12 & 33.95 & 34.01 \\
\rowcolor[HTML]{f0f0f0}
\multicolumn{13}{l}{\textit{\textbf{Context Length}} (matched tasks across lengths)} \\
32K & 21.40 & 23.66 & \textbf{25.25} & 20.59 & 21.43 & 16.09 & 27.62 & 16.87 & 17.26 & 35.68 & 34.74 & 33.56 \\
64K & 17.97 & 21.78 & \textbf{22.45} & 18.68 & 18.95 & 8.00 & 55.69 & 30.17 & 31.74 & 70.95 & 67.11 & 78.48 \\
128K & 22.14 & 25.56 & \textbf{28.16} & 19.79 & 21.11 & 16.09 & 104.41 & 61.76 & 63.65 & 134.29 & 131.79 & 130.55 \\
\rowcolor[HTML]{f0f0f0}
\multicolumn{13}{l}{\textit{\textbf{Information Density}} ($\mathrm{MATTR}_{100}$, 32K source context)} \\
Low & 18.25 & \textbf{26.83} & 24.14 & 15.79 & 15.38 & 9.09 & 29.45 & 17.42 & 18.88 & 39.23 & 36.52 & 35.19 \\
Medium & 23.09 & 16.67 & 29.03 & \textbf{29.73} & 19.44 & 20.59 & 26.93 & 17.46 & 16.41 & 32.65 & 34.57 & 33.56 \\
High & 21.75 & 25.00 & 23.08 & 14.81 & \textbf{29.73} & 16.13 & 26.51 & 15.55 & 16.72 & 34.82 & 33.04 & 32.41 \\
\rowcolor[HTML]{f0f0f0}
\multicolumn{13}{l}{\textit{\textbf{Person Scope}} (32K source context)} \\
1--2 & 45.44 & 35.48 & 48.57 & 41.67 & \textbf{53.85} & 47.62 & 23.08 & 14.47 & 14.80 & 30.87 & 25.04 & 30.21 \\
3--4 & 14.83 & \textbf{23.81} & 17.07 & 12.82 & 10.91 & 9.52 & 27.13 & 16.54 & 17.09 & 36.04 & 33.51 & 32.48 \\
5--10 & 5.19 & 5.00 & 4.35 & 3.70 & \textbf{12.90} & 0.00 & 33.52 & 21.27 & 21.30 & 41.57 & 45.07 & 38.38 \\
\rowcolor[HTML]{f0f0f0}
\multicolumn{13}{l}{\textit{\textbf{Policy \& Access Scope}} (32K source context)} \\
2--3 & 30.02 & 28.57 & \textbf{35.59} & 28.36 & 31.03 & 26.53 & 25.21 & 15.41 & 15.73 & 33.30 & 30.90 & 30.70 \\
4--5 & 9.69 & 7.14 & 0.00 & 13.33 & \textbf{22.73} & 5.26 & 29.50 & 20.59 & 17.79 & 35.71 & 35.75 & 37.67 \\
6--8 & 7.34 & \textbf{18.75} & 14.81 & 0.00 & 3.12 & 0.00 & 32.22 & 19.32 & 20.36 & 43.61 & 41.01 & 36.81 \\
\rowcolor[HTML]{f0f0f0}
\multicolumn{13}{l}{\textit{\textbf{Workflow Complexity}} (32K source context)} \\
Single-point & 35.02 & 34.29 & \textbf{41.67} & 31.11 & 35.90 & 32.14 & 22.53 & 15.11 & 13.60 & 31.33 & 27.03 & 25.58 \\
Sequential & 16.06 & \textbf{20.00} & 18.37 & 14.63 & 14.81 & 12.50 & 29.63 & 17.16 & 18.82 & 39.08 & 37.26 & 35.86 \\
Coupled & 4.78 & 0.00 & 7.14 & 6.25 & \textbf{10.53} & 0.00 & 33.40 & 22.69 & 21.21 & 39.19 & 43.42 & 40.47 \\
\bottomrule
\end{tabular}
\begin{tablenotes}[flushleft]
\scriptsize
\item \textit{Note}: Five-arm mean (Avg.); bold marks best Gold Success (\%) per row; tokens average all normally scored runs.
\end{tablenotes}
\end{threeparttable}

\vspace{1.2em}

\caption{Per-factor results for \texttt{Gemini 3 Flash} across evaluated dimensions and five representations.}
\label{tab:app-full-results-gemini-3-flash-preview}
\begin{threeparttable}
\scriptsize
\setlength{\tabcolsep}{3.8pt}
\renewcommand{\arraystretch}{0.88}
\begin{tabular}{@{}l rrrrrr rrrrrr@{}}
\toprule
 & \multicolumn{6}{c}{\textbf{Gold Success (\%)}} & \multicolumn{6}{c}{\textbf{Mean Execution Tokens ($\times 10^4$)}} \\
\cmidrule(lr){2-7} \cmidrule(lr){8-13}
\textbf{Dimension / Level} & \textbf{Avg.} & \textbf{\texttt{Raw}} & \textbf{$D$} & \textbf{$E$} & \textbf{$R$} & \textbf{$T$} & \textbf{Avg.} & \textbf{\texttt{Raw}} & \textbf{$D$} & \textbf{$E$} & \textbf{$R$} & \textbf{$T$} \\
\midrule
\rowcolor[HTML]{f0f0f0}
\multicolumn{13}{l}{\textit{\textbf{Organization Structure}} (32K source context)} \\
Functional & 3.65 & 0.00 & 0.00 & 0.00 & \textbf{14.81} & 3.45 & 61.25 & 36.66 & 37.11 & 85.03 & 79.36 & 68.10 \\
Matrix & 4.21 & 4.17 & 0.00 & 6.90 & \textbf{10.00} & 0.00 & 58.07 & 36.65 & 38.54 & 68.76 & 74.62 & 71.76 \\
Decentralized & 9.77 & 6.25 & 0.00 & 5.00 & 14.29 & \textbf{23.33} & 58.13 & 38.25 & 41.33 & 78.80 & 65.73 & 66.53 \\
Federated & 3.56 & 0.00 & \textbf{7.14} & 3.03 & 2.63 & 5.00 & 53.48 & 36.23 & 33.55 & 57.93 & 67.62 & 72.05 \\
\rowcolor[HTML]{f0f0f0}
\multicolumn{13}{l}{\textit{\textbf{Organization Size}} (headcount, 32K source context)} \\
30 & 5.00 & 3.12 & 2.13 & 2.50 & 4.76 & \textbf{12.50} & 52.75 & 35.21 & 38.06 & 64.46 & 70.96 & 55.08 \\
100 & 3.73 & 2.50 & 5.00 & 0.00 & \textbf{7.14} & 4.00 & 61.79 & 38.76 & 38.68 & 82.79 & 73.77 & 74.96 \\
300 & 7.31 & 2.17 & 0.00 & 7.32 & \textbf{17.95} & 9.09 & 58.84 & 36.69 & 35.19 & 70.99 & 69.56 & 81.75 \\
\rowcolor[HTML]{f0f0f0}
\multicolumn{13}{l}{\textit{\textbf{Context Length}} (matched tasks across lengths)} \\
32K & 5.42 & 2.54 & 2.33 & 3.28 & \textbf{9.76} & 9.18 & 57.55 & 36.99 & 37.32 & 72.81 & 71.48 & 69.13 \\
64K & 8.30 & 0.83 & 5.13 & 14.29 & \textbf{15.00} & 6.25 & 123.24 & 67.50 & 70.42 & 169.48 & 157.93 & 150.86 \\
128K & 12.15 & 12.50 & 9.73 & 11.00 & \textbf{17.35} & 10.19 & 248.06 & 123.96 & 188.70 & 293.90 & 333.68 & 300.03 \\
\rowcolor[HTML]{f0f0f0}
\multicolumn{13}{l}{\textit{\textbf{Information Density}} ($\mathrm{MATTR}_{100}$, 32K source context)} \\
Low & 5.07 & 0.00 & 0.00 & 6.52 & \textbf{15.00} & 3.85 & 64.18 & 36.25 & 42.30 & 78.77 & 78.96 & 84.62 \\
Medium & 5.23 & 5.88 & 4.88 & 0.00 & 7.50 & \textbf{7.89} & 57.58 & 41.49 & 29.67 & 78.00 & 70.96 & 67.77 \\
High & 5.95 & 3.12 & 1.92 & 3.03 & 6.98 & \textbf{14.71} & 50.98 & 33.42 & 39.90 & 57.74 & 64.99 & 58.82 \\
\rowcolor[HTML]{f0f0f0}
\multicolumn{13}{l}{\textit{\textbf{Person Scope}} (32K source context)} \\
1--2 & 6.20 & 0.00 & 2.33 & 2.22 & 6.45 & \textbf{20.00} & 49.09 & 37.89 & 30.46 & 59.79 & 57.41 & 59.88 \\
3--4 & 7.63 & 5.66 & 3.45 & 4.65 & \textbf{15.52} & 8.89 & 58.42 & 36.66 & 41.57 & 79.76 & 67.59 & 66.53 \\
5--10 & 1.18 & 0.00 & 0.00 & \textbf{2.94} & \textbf{2.94} & 0.00 & 65.86 & 36.49 & 39.05 & 81.26 & 90.93 & 81.59 \\
\rowcolor[HTML]{f0f0f0}
\multicolumn{13}{l}{\textit{\textbf{Policy \& Access Scope}} (32K source context)} \\
2--3 & 6.53 & 4.00 & 3.85 & 3.80 & 7.81 & \textbf{13.21} & 53.41 & 35.13 & 37.04 & 64.67 & 67.09 & 63.14 \\
4--5 & 6.28 & 0.00 & 0.00 & 0.00 & \textbf{23.08} & 8.33 & 63.06 & 41.98 & 32.41 & 89.44 & 70.35 & 81.12 \\
6--8 & 1.35 & 0.00 & 0.00 & \textbf{3.70} & 3.03 & 0.00 & 63.43 & 38.71 & 40.19 & 86.78 & 80.88 & 70.58 \\
\rowcolor[HTML]{f0f0f0}
\multicolumn{13}{l}{\textit{\textbf{Workflow Complexity}} (32K source context)} \\
Single-point & 8.16 & 4.44 & 2.22 & 5.45 & 9.30 & \textbf{19.35} & 49.73 & 37.29 & 32.18 & 59.03 & 62.49 & 57.66 \\
Sequential & 4.66 & 1.72 & 2.99 & 0.00 & \textbf{12.07} & 6.52 & 58.08 & 33.74 & 37.89 & 81.22 & 70.92 & 66.61 \\
Coupled & 1.82 & 0.00 & 0.00 & \textbf{4.55} & \textbf{4.55} & 0.00 & 73.91 & 48.69 & 48.66 & 90.07 & 90.51 & 91.62 \\
\bottomrule
\end{tabular}
\begin{tablenotes}[flushleft]
\scriptsize
\item \textit{Note}: Five-arm mean (Avg.); bold marks best Gold Success (\%) per row; tokens average all normally scored runs.
\end{tablenotes}
\end{threeparttable}
\end{table}

\begin{table}[p]
\centering
\caption{Standardized and raw-encoded coefficients for \texttt{GLM-5.3} (refs: Functional, Single-point, \texttt{Raw}; z-scores: $\log_2(L/32768)$ $0.923{\pm}0.822$, $d_P$ $3.530{\pm}1.868$, $d_A$ $3.734{\pm}1.717$).}
\label{tab:app-regression-coefs}
\scriptsize
\setlength{\tabcolsep}{2.4pt}
\renewcommand{\arraystretch}{0.92}

\begin{minipage}[t]{0.49\textwidth}
\centering
\begin{tabular}{@{}l rrrr@{}}
\toprule
 & \multicolumn{2}{c}{\textbf{Success (Logit)}} & \multicolumn{2}{c}{\textbf{Cost (log $10^6$)}} \\
\cmidrule(lr){2-3} \cmidrule(lr){4-5}
\textbf{Term} & \textbf{Std.} & \textbf{Raw} & \textbf{Std.} & \textbf{Raw} \\
\midrule
\rowcolor[HTML]{f0f0f0}
\multicolumn{5}{l}{\textit{\textbf{Baseline Main Effects}}} \\
Intercept                & $0.665$  & $0.854$  & $-0.971$ & $-1.926$ \\
Log Length               & $0.030$  & $0.036$  & $0.517$  & $0.629$  \\
Person Scope             & $-0.004$ & $-0.002$ & $0.035$  & $0.019$  \\
Policy \& Access         & $-0.099$ & $-0.058$ & $0.142$  & $0.083$  \\
Structure: Matrix        & $-0.187$ & $-0.187$ & $-0.084$ & $-0.084$ \\
Structure: Decentralized & $-0.065$ & $-0.065$ & $-0.035$ & $-0.035$ \\
Structure: Federated     & $-0.022$ & $-0.022$ & $-0.083$ & $-0.083$ \\
Workflow: Sequential     & $-1.081$ & $-1.081$ & $-0.106$ & $-0.106$ \\
Workflow: Coupled        & $-1.230$ & $-1.230$ & $0.012$  & $0.012$  \\
\rowcolor[HTML]{f0f0f0}
\multicolumn{5}{l}{\textit{\textbf{Representation Intercepts (vs.\ \texttt{Raw})}}} \\
Representation $D$       & $0.163$  & $0.070$  & $-0.136$ & $-0.145$ \\
Representation $E$       & $0.217$  & $-0.010$ & $0.509$  & $0.473$  \\
Representation $R$       & $0.016$  & $-0.266$ & $0.650$  & $0.656$  \\
Representation $T$       & $0.142$  & $-0.035$ & $0.598$  & $0.553$  \\
\rowcolor[HTML]{f0f0f0}
\multicolumn{5}{l}{\textit{\textbf{Artifact-Type ($D$) Interactions}}} \\
$D \times \text{Log Length}$      & $0.016$  & $0.020$  & $0.035$  & $0.043$  \\
$D \times \text{Person Scope}$    & $0.049$  & $0.026$  & $0.004$  & $0.002$  \\
$D \times \text{Policy \& Access}$& $-0.008$ & $-0.004$ & $-0.017$ & $-0.010$ \\
$D \times \text{Matrix}$          & $-0.072$ & $-0.072$ & $0.067$  & $0.067$  \\
$D \times \text{Decentralized}$   & $-0.069$ & $-0.069$ & $0.006$  & $0.006$  \\
$D \times \text{Federated}$       & $-0.053$ & $-0.053$ & $0.112$  & $0.112$  \\
$D \times \text{Sequential}$      & $-0.171$ & $-0.171$ & $0.082$  & $0.082$  \\
$D \times \text{Coupled}$         & $-0.150$ & $-0.150$ & $0.095$  & $0.095$  \\
\bottomrule
\end{tabular}
\end{minipage}\hfill
\begin{minipage}[t]{0.49\textwidth}
\centering
\begin{tabular}{@{}l rrrr@{}}
\toprule
 & \multicolumn{2}{c}{\textbf{Success (Logit)}} & \multicolumn{2}{c}{\textbf{Cost (log $10^6$)}} \\
\cmidrule(lr){2-3} \cmidrule(lr){4-5}
\textbf{Term} & \textbf{Std.} & \textbf{Raw} & \textbf{Std.} & \textbf{Raw} \\
\midrule
\rowcolor[HTML]{f0f0f0}
\multicolumn{5}{l}{\textit{\textbf{Entity-Centric ($E$) Interactions}}} \\
$E \times \text{Log Length}$      & $0.053$  & $0.065$  & $0.039$  & $0.048$  \\
$E \times \text{Person Scope}$    & $0.021$  & $0.011$  & $0.017$  & $0.009$  \\
$E \times \text{Policy \& Access}$& $0.059$  & $0.034$  & $-0.019$ & $-0.011$ \\
$E \times \text{Matrix}$          & $0.151$  & $0.151$  & $0.092$  & $0.092$  \\
$E \times \text{Decentralized}$   & $-0.044$ & $-0.044$ & $0.047$  & $0.047$  \\
$E \times \text{Federated}$       & $0.011$  & $0.011$  & $0.088$  & $0.088$  \\
$E \times \text{Sequential}$      & $-0.134$ & $-0.134$ & $0.115$  & $0.115$  \\
$E \times \text{Coupled}$         & $-0.154$ & $-0.154$ & $0.105$  & $0.105$  \\
\rowcolor[HTML]{f0f0f0}
\multicolumn{5}{l}{\textit{\textbf{Relation-Centric ($R$) Interactions}}} \\
$R \times \text{Log Length}$      & $0.058$  & $0.071$  & $0.005$  & $0.006$  \\
$R \times \text{Person Scope}$    & $0.012$  & $0.007$  & $-0.011$ & $-0.006$ \\
$R \times \text{Policy \& Access}$& $0.089$  & $0.052$  & $0.005$  & $0.003$  \\
$R \times \text{Matrix}$          & $0.188$  & $0.188$  & $0.126$  & $0.126$  \\
$R \times \text{Decentralized}$   & $0.180$  & $0.180$  & $-0.067$ & $-0.067$ \\
$R \times \text{Federated}$       & $-0.059$ & $-0.059$ & $0.035$  & $0.035$  \\
$R \times \text{Sequential}$      & $-0.111$ & $-0.111$ & $-0.005$ & $-0.005$ \\
$R \times \text{Coupled}$         & $-0.111$ & $-0.111$ & $-0.031$ & $-0.031$ \\
\rowcolor[HTML]{f0f0f0}
\multicolumn{5}{l}{\textit{\textbf{Temporal ($T$) Interactions}}} \\
$T \times \text{Log Length}$      & $0.022$  & $0.027$  & $0.050$  & $0.061$  \\
$T \times \text{Person Scope}$    & $0.036$  & $0.019$  & $0.001$  & $0.001$  \\
$T \times \text{Policy \& Access}$& $0.039$  & $0.023$  & $-0.006$ & $-0.004$ \\
$T \times \text{Matrix}$          & $-0.043$ & $-0.043$ & $0.089$  & $0.089$  \\
$T \times \text{Decentralized}$   & $0.022$  & $0.022$  & $0.029$  & $0.029$  \\
$T \times \text{Federated}$       & $-0.049$ & $-0.049$ & $0.060$  & $0.060$  \\
$T \times \text{Sequential}$      & $-0.150$ & $-0.150$ & $0.052$  & $0.052$  \\
$T \times \text{Coupled}$         & $-0.158$ & $-0.158$ & $0.016$  & $0.016$  \\
\bottomrule
\end{tabular}
\end{minipage}

\vspace{1.5em}

\caption{Complete held-out selection sweep across $\lambda \in [0.00, 0.10]$ on 12 unseen worlds.}
\label{tab:app-heldout-sweep}
\begin{threeparttable}
\footnotesize
\setlength{\tabcolsep}{4.8pt}
\renewcommand{\arraystretch}{1.02}
\begin{tabular}{@{}c rrrrr r r@{}}
\toprule
\textbf{$\lambda$} & \textbf{\texttt{Raw}} & \textbf{$D$} & \textbf{$E$} & \textbf{$R$} & \textbf{$T$} & \textbf{$\Delta$Success vs.\ \texttt{Raw} (pp, 95\% CI)} & \textbf{Token Saving vs.\ \texttt{Raw} (\%, 95\% CI)} \\
\midrule
0.00 &  67 &  45 & 785 & 209 & 46 & $+2.95$ ($+0.00$, $+5.73$) & $-91.18$ ($-106.04$, $-76.23$) \\
0.01 & 114 & 140 & 681 & 197 & 20 & $+3.47$ ($+1.13$, $+5.90$) & $-83.81$ ($-98.76$, $-70.07$) \\
0.02 & 167 & 259 & 564 & 162 &  0 & $+3.38$ ($+0.95$, $+5.90$) & $-72.08$ ($-88.16$, $-58.86$) \\
0.03 & 246 & 357 & 429 & 120 &  0 & $+3.47$ ($+0.61$, $+6.16$) & $-56.65$ ($-74.36$, $-42.19$) \\
\textbf{0.04} & 320 & 420 & 332 &  80 &  0 & \textbf{+4.34} ($+1.48$, $+6.86$) & $-40.50$ ($-59.42$, $-25.73$) \\
0.05 & 386 & 457 & 243 &  66 &  0 & \underline{$+3.82$} ($+0.78$, $+6.60$) & $-31.10$ ($-48.81$, $-16.70$) \\
0.06 & 444 & 522 & 139 &  47 &  0 & $+3.73$ ($+0.61$, $+6.42$) & $-20.29$ ($-35.72$, $-7.34$) \\
0.07 & 481 & 586 &  51 &  34 &  0 & $+3.04$ ($+0.17$, $+5.21$) & $-9.35$ ($-18.14$, $-1.02$) \\
0.08 & 512 & 598 &  18 &  24 &  0 & $+2.87$ ($+0.09$, $+4.86$) & $-4.05$ ($-10.75$, $+2.98$) \\
0.09 & 530 & 609 &   2 &  11 &  0 & $+2.95$ ($+0.78$, $+4.60$) & \underline{$+0.23$} ($-5.88$, $+6.99$) \\
0.10 & 521 & 627 &   0 &   4 &  0 & $+2.95$ ($+0.95$, $+4.60$) & \textbf{+1.60} ($-3.99$, $+7.92$) \\
\bottomrule
\end{tabular}
\begin{tablenotes}[flushleft]
\scriptsize
\item \textit{Note}: 1,152 unseen blocks (12 worlds), world-clustered 95\% CIs vs.\ \texttt{Raw}; bold/underlined: best/second-best (default $\lambda{=}0.04$); negative saving means higher cost.
\end{tablenotes}
\end{threeparttable}
\end{table}

\clearpage

\clearpage

\begin{table}[p]
\centering
\caption{Complete Logistic--Gamma scaling fits and held-out selection across all six fitted models.}
\label{tab:app-multi-model-summary}
\begin{threeparttable}
\footnotesize
\setlength{\tabcolsep}{4.5pt}
\renewcommand{\arraystretch}{1.05}
\begin{tabular}{@{}l cc c c c c@{}}
\toprule
\textbf{Model} & \textbf{Succ.\ $R^2$} & \textbf{Cost $R^2$} & \textbf{\texttt{Raw}} & \textbf{Best Fixed} & \textbf{\textsc{OrgLaw} ($\lambda=0.04$)} & \textbf{\textsc{OrgLaw} ($\lambda=0.10$)} \\
\midrule
\texttt{GLM-5.3}             & 0.894 & 0.995 & 46.53 / 40.65 & $E$: 49.91 / 82.71 & \textbf{50.87} / 57.12 & 49.48 / \textbf{40.00} \\
\texttt{GLM-5.2}             & 0.933 & 0.997 & 17.44 / 49.60 & $R$: 22.73 / 88.18 & \textbf{23.25} / 68.15 & 21.62 / \textbf{56.09} \\
\texttt{DeepSeek-V4-Pro}     & 0.773 & 0.985 & 59.88 / 46.62 & $D$: 60.62 / 46.52 & \textbf{61.31} / 48.21 & 61.10 / \textbf{46.33} \\
\texttt{DeepSeek-V4.1-Flash} & 0.795 & 0.992 & 28.48 / 73.11 & $D$: 30.73 / \textbf{72.44} & \textbf{32.11} / 82.36 & 31.49 / 73.01 \\
\texttt{Qwen3.8-Max}         & 0.819 & 0.996 & 27.65 / 53.40 & $D$: 28.06 / 53.49 & \textbf{28.74} / 56.10 & 28.52 / \textbf{53.22} \\
\texttt{Kimi K3}             & 0.839 & 0.991 & 29.42 / 41.86 & $D$: 32.16 / \textbf{41.45} & \textbf{33.81} / 51.15 & 32.59 / 41.65 \\
\textbf{6-Model Avg.}        & \textbf{0.842} & \textbf{0.993} & 34.90 / 50.87 & 37.37 / 64.13 & \textbf{38.35} / 60.52 & 37.47 / \textbf{51.72} \\
\bottomrule
\end{tabular}
\begin{tablenotes}[flushleft]
\scriptsize
\item \textit{Note}: Held-out Gold Success (\%) / Tokens ($\times 10^4$); bold marks best accuracy and lowest cost among \textsc{OrgLaw} and each model's best fixed view.
\end{tablenotes}
\end{threeparttable}
\end{table}

\end{document}